\pdfoutput=1
\documentclass[10pt]{njulink}
\usepackage[T1]{fontenc}
\usepackage[utf8]{inputenc}
\usepackage{booktabs,tabularx,longtable,array,multirow}
\usepackage{caption}
\usepackage{xurl}
\usepackage{xr-hyper}
\usepackage{chngcntr}
\usepackage{microtype}
\usepackage{colortbl}
\usepackage{siunitx}
\definecolor{TableInk}{HTML}{243746}
\definecolor{TableHeader}{HTML}{DCE6ED}
\definecolor{TableGroup}{HTML}{F2F2F2}
\definecolor{SpecializedTint}{HTML}{F3F4F5}
\definecolor{MethodTint}{HTML}{E1F3F5}
\definecolor{OverallTint}{HTML}{EEF4F1}
\definecolor{TableBestInk}{HTML}{8B2635}
\definecolor{TableSecondInk}{HTML}{234F79}
\newcommand{\TableBestScore}[1]{\textbf{\textcolor{TableBestInk}{#1}}}
\newcommand{\TableSecondScore}[1]{\underline{\textcolor{TableSecondInk}{#1}}}
\definecolor{TableDivider}{HTML}{000000}
\newcommand{\score}[1]{\tablenum[table-format=2.2]{#1}}
\newcommand{\coverage}[1]{\tablenum[table-format=2.1]{#1}}

\newcommand{\venue}[2]{{\hypersetup{urlcolor=TableInk}\href{#1}{#2}}}
\newcolumntype{N}[1]{>{\raggedleft\arraybackslash}p{#1}}

\newlength{\TableColumnWidth}
\newcommand{\TableHeaderRow}{%
  \rowcolor{TableHeader}[\dimexpr\tabcolsep+.3pt\relax][\dimexpr\tabcolsep+.3pt\relax]}
\newcommand{\TableColumnSeparator}{%
  \kern.3pt{\color{TableDivider}\vrule width \lightrulewidth}\kern.3pt}
\newcommand{\TableHeadFont}{\bfseries}
\newcommand{\TableHead}[2][c]{%
  \begingroup\renewcommand{\arraystretch}{1}%
  \begin{tabular}[c]{@{}>{\TableHeadFont}#1@{}}\strut #2\end{tabular}%
  \endgroup}
\newcommand{\TableHeadGroup}[4]{%
  \begingroup\renewcommand{\arraystretch}{1}%
  \renewcommand{\TableHeadFont}{\normalfont}%
  \begin{tabular}[c]{@{}#1@{}}%
  \multicolumn{#2}{c}{{\renewcommand{\TableHeadFont}{\bfseries}\textbf{#3}}}\\
  \cmidrule(lr){1-#2}
  #4\\
  \end{tabular}%
  \endgroup}

\newcommand{\finding}[2]{%
  \par\smallskip
  \noindent\hbox{%
    {\color{TableInk}\vrule width .4pt}%
    \hspace{6pt}%
    \parbox[t]{\dimexpr\linewidth-6.4pt\relax}{%
      \normalfont\normalsize\textbf{Finding #1.} #2}}%
  \par\smallskip
}


\IfFileExists{latexml.sty}{\usepackage{latexml}}{%
  \ifdefined\iflatexml\else\newif\iflatexml\fi
}
\usepackage{bibunits}
\usepackage{titletoc}
\let\SciOVSOriginalFigure\figure
\let\SciOVSOriginalEndFigure\endfigure
\renewcommand{\figure}[1][]{%
  \SciOVSOriginalFigure[#1]%
  \let\SciOVSOriginalGraphic\includegraphics
  \renewcommand{\includegraphics}[2][]{\SciOVSOriginalGraphic[width=0.64\textwidth]{##2}}}
\renewcommand{\endfigure}{\SciOVSOriginalEndFigure}
\let\SciOVSOriginalTable\table
\let\SciOVSOriginalEndTable\endtable
\renewcommand{\table}[1][]{%
  \SciOVSOriginalTable[#1]%
  \setlength{\columnwidth}{0.80\textwidth}%
  \let\SciOVSOriginalTabularx\tabularx
  \renewcommand{\tabularx}[1]{\SciOVSOriginalTabularx{0.80\textwidth}}}
\renewcommand{\endtable}{\SciOVSOriginalEndTable}
\definecolor{SciOVSTitle}{HTML}{007F89}
\setcitestyle{numbers,sort&compress}
\njulinksetup{type={Technical Report},short-title={SciOVS},logo={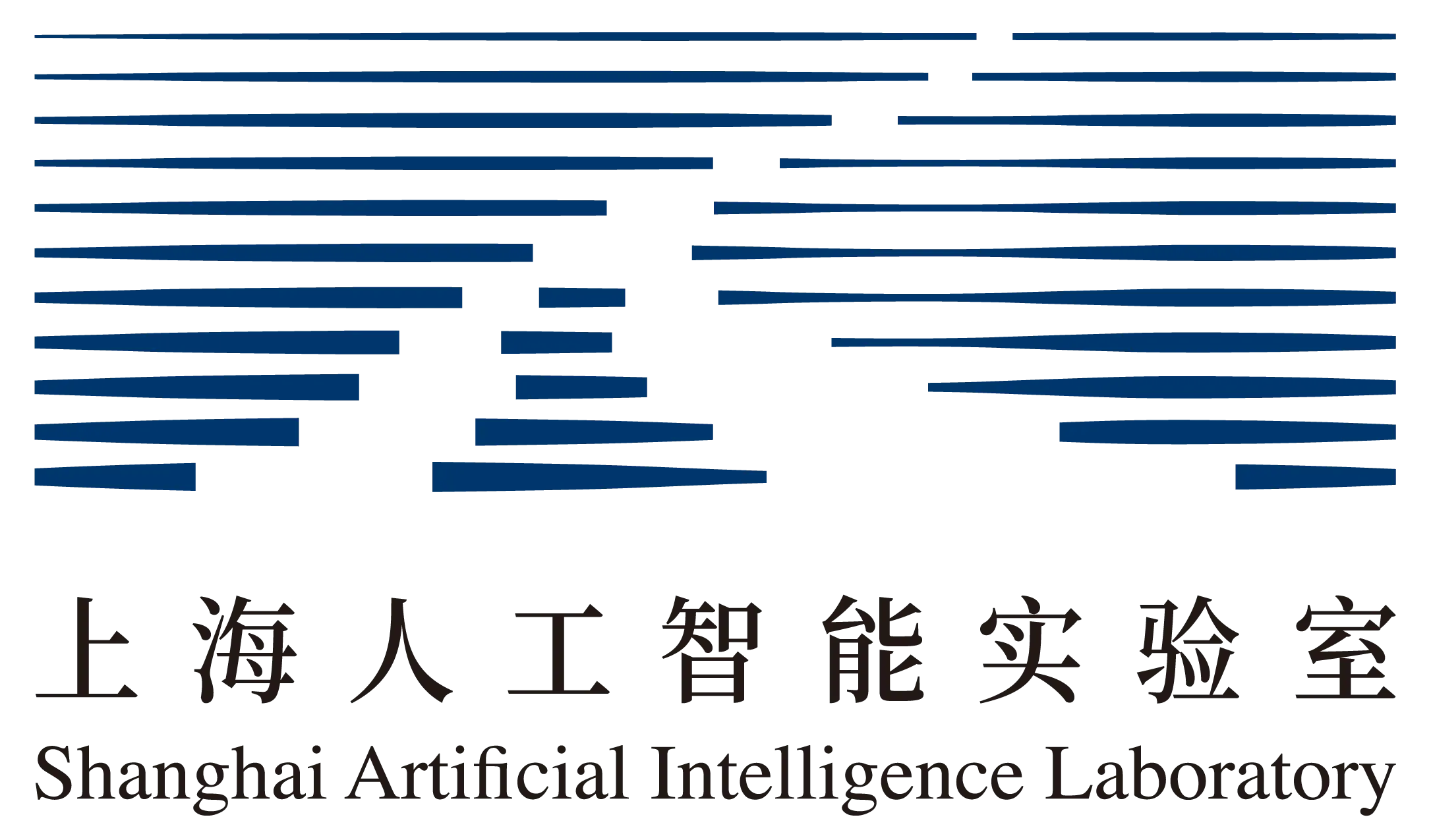},logo-width=48mm}
\title{\texorpdfstring{\textcolor{SciOVSTitle}{SciOVS}}{SciOVS}: Benchmarking Open-Vocabulary Segmentation for Scientific Applications in Earth Observation}
\author[1,2]{Zaiyan Zhang}\author[1]{Yu Wan}\author[3]{Junwei Luo}\author[4]{Ruizhong Liu}\author[5]{Xinyu Tong}\author[6]{Wenke Huang}
\author[7]{Yinxia Cao}\author[2]{Fenghua Ling}\author[2]{Peiqin Zhuang}\author[1]{Jie Li}\author[2,*]{Hao Chen}\author[1,*]{Qiangqiang Yuan}
\affiliation[1]{Wuhan University}\affiliation[2]{Shanghai AI Laboratory}\affiliation[3]{The University of Hong Kong}\affiliation[4]{The Hong Kong University of Science and Technology (Guangzhou)}\affiliation[5]{University of Chinese Academy of Sciences}\affiliation[6]{Nanyang Technological University}\affiliation[7]{IGSNRR, Chinese Academy of Sciences}
\metadata{\textsuperscript{*}Corresponding authors.}
\correspondence{\email{zzaiyan@whu.edu.cn}, \email{chenhao1@pjlab.org.cn}, \email{qqyuan@sgg.whu.edu.cn}}
\metadata{\raisebox{-0.5\height}{\faGithub}\enspace\href{https://github.com/zzaiyan/SciOVS}{\raisebox{-0.5\height}{\texttt{zzaiyan/SciOVS}}}\quad\raisebox{-0.5\height}{\njulinkhficon}\enspace\href{https://huggingface.co/datasets/zzaiyan/SciOVS-Bench}{\raisebox{-0.5\height}{\texttt{zzaiyan/SciOVS-Bench}}}}
\abstract{\begingroup\renewenvironment{abstract}{}{}\begin{abstract}
Scientific applications use Earth observation (EO) imagery to inventory facilities, monitor environments, and assess disasters. Costly expert pixel annotations make open-vocabulary segmentation (OVS) valuable for obtaining target masks from pretrained models through text queries. Existing remote sensing benchmarks expand dataset scale and category diversity, but lack systematic coverage and evaluation for scientific applications. We introduce SciOVS, a benchmark linking zero-shot evaluation, failure diagnosis and few-shot adaptation across six scientific application domains, 24 datasets, 30 tasks and 7,072 queries. Across 30 models, zero-shot mIoU peaks at only 33.97\%, while high positive-query success can accompany substantial target-absent false positives. Broadly pretrained foundation models transfer better than narrow EO specialists. Query formulation tests reveal persistent region confusion, while response tracing identifies a key bottleneck in spatial mask formation: localized target signals often spread into background or fall below the decision threshold. To validate this diagnosis, we propose SciAdapt, which uses target--background criteria from five annotated examples per task to guide target selection before spatial aggregation. Across three compact models, it raises mean mIoU from 27.11\% to 45.72\% and lowers target-absent false-positive rate from 17.34\% to 5.02\%. With the same annotated examples, these models outperform a leading multimodal model in mIoU and process queries 2.4--3.3 times as fast. SciOVS establishes a common basis for assessing and improving OVS for scientific applications.
\end{abstract}
\endgroup}
\begin{document}
\begin{bibunit}[ieeenat_fullname]
\maketitle
\suppressfloats[t]
\iflatexml
\begin{figure*}[t]
\centering
\includegraphics{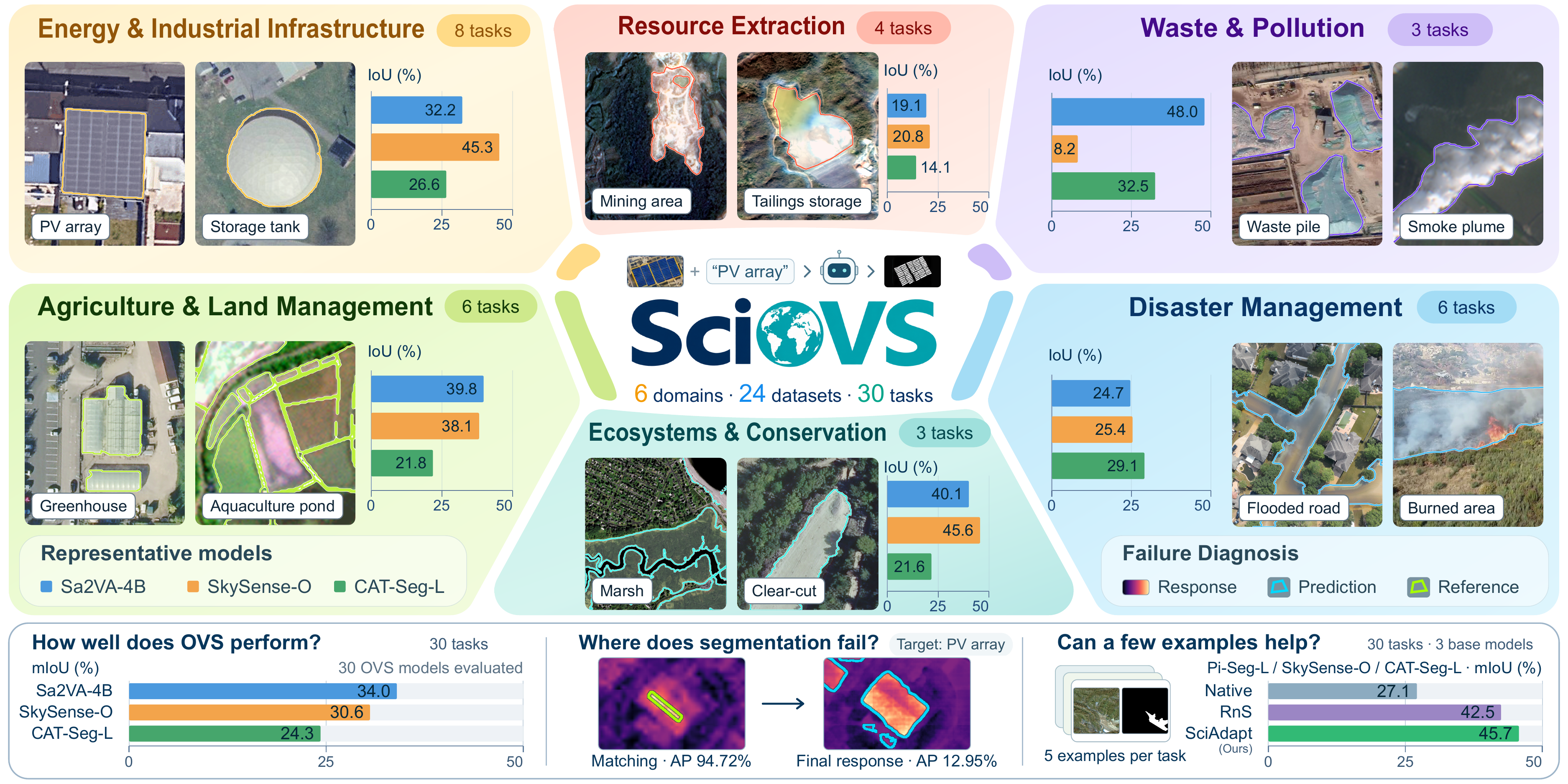}
\caption{SciOVS covers six scientific application domains through zero-shot assessment, failure diagnosis and few-shot adaptation; outlines on the domain examples show source reference masks.}
\label{fig:overview}
\end{figure*}
\else
\begin{figure*}[t]
\input{sections/overview}
\end{figure*}
\fi
\begin{table*}[t]
\centering
\begingroup
\small
\setlength{\tabcolsep}{0.8pt}
\renewcommand{\arraystretch}{1.16}
\caption{Evaluation scale, scientific application coverage and reported evaluations. Evaluation size counts images for GSNet and OVRSISBenchV2 and image--target or image--text records for the other benchmarks. In (a), a checkmark denotes positive samples in the domain. In (b), a checkmark denotes an explicitly reported evaluation and a dash denotes one not separately reported.}\label{tab:application-coverage}
\resizebox{\textwidth}{!}{%
\begin{tabular}{@{}lw{r}{15mm}!{\TableColumnSeparator}*{7}{w{c}{11.5mm}}!{\TableColumnSeparator}*{4}{w{c}{13mm}}@{}}
\toprule
\TableHeaderRow
\TableHead[l]{Benchmark} & \multicolumn{1}{c!{\TableColumnSeparator}}{\TableHead{Evaluation\\size}} & \multicolumn{7}{c!{\TableColumnSeparator}}{\TableHeadGroup{*{7}{w{c}{11.5mm}}}{7}{(a) Application coverage}{\TableHead{Infra.} & \TableHead{Extract.} & \TableHead{Pollution} & \TableHead{Agri.} & \TableHead{Ecology} & \TableHead{Disaster} & \TableHead{Domains\\covered}}} &
\multicolumn{4}{c@{}}{\TableHeadGroup{*{4}{w{c}{13mm}}}{4}{(b) Reported evaluations}{\TableHead{Target\\absence} & \TableHead{Query\\analysis} & \TableHead{Internal\\responses} & \TableHead{Few-shot\\adapt.}}} \\
\midrule
GSNet suite \cite{ye2025towards} & 25,277 & \textemdash & \textemdash & \textemdash & \(\checkmark\) & \(\checkmark\) & \(\checkmark\) & 3/6 & \textemdash & \textemdash & \textemdash & \textemdash \\
OVRSISBenchV2 \cite{li2026realistic} & 75,416 & \(\checkmark\) & \textemdash & \textemdash & \(\checkmark\) & \(\checkmark\) & \textemdash & 3/6 & \textemdash & \textemdash & \(\checkmark\) & \textemdash \\
EarthReason \cite{li2025segearthr1} & 1,928 & \(\checkmark\) & \textemdash & \textemdash & \(\checkmark\) & \textemdash & \textemdash & 2/6 & \textemdash & \textemdash & \textemdash & \textemdash \\
GeoSeg-Bench \cite{ni2026unigeoseg} & 4,137 & \(\checkmark\) & \textemdash & \textemdash & \(\checkmark\) & \(\checkmark\) & \textemdash & 3/6 & \textemdash & \(\checkmark\) & \textemdash & \textemdash \\
LaSeRS \cite{xin2026segearthr2} & 1,337 & \(\checkmark\) & \textemdash & \(\checkmark\) & \textemdash & \textemdash & \textemdash & 2/6 & \textemdash & \(\checkmark\) & \(\checkmark\) & \textemdash \\
OVEarth-Bench \cite{li2026ovearthbench} & 590 & \(\checkmark\) & \(\checkmark\) & \textemdash & \(\checkmark\) & \(\checkmark\) & \textemdash & 4/6 & \(\checkmark\) & \(\checkmark\) & \textemdash & \textemdash \\
\rowcolor{MethodTint}[\dimexpr\tabcolsep+.3pt\relax][\dimexpr\tabcolsep+.3pt\relax]
\textbf{SciOVS (Ours)} & 7,072 & \(\checkmark\) & \(\checkmark\) & \(\checkmark\) & \(\checkmark\) & \(\checkmark\) & \(\checkmark\) & \textbf{6/6} & \(\checkmark\) & \(\checkmark\) & \(\checkmark\) & \(\checkmark\) \\
\bottomrule
\end{tabular}
}

\endgroup
\vspace{-8pt}
\end{table*}

\section{Introduction}
\label{sec:introduction}

Earth observation (EO) supports energy-facility inventories, environmental and ecological monitoring, and disaster assessment, where precise target masks enable quantitative analysis \cite{paganini2018satellite,geo2015strategic}. For example, masks distinguish rooftop photovoltaic arrays from their host roofs and flooded road segments from the broader road network \cite{kasmi2023crowdsourced,rahnemoonfar2021floodnet}. These applications call for specialized segmentation models, but expert pixel-level annotation is costly. Fortunately, open-vocabulary segmentation (OVS) enables training-free segmentation through text queries \cite{radford2021learning,ye2025towards,li2025segearthov}. However, the reliability of pretrained models on these targets remains largely unexplored.

Assessing this reliability requires benchmarks that reflect the targets and regions these applications need. Existing remote sensing benchmarks have expanded dataset scale and category diversity \cite{ye2025towards,ni2026unigeoseg,li2026exploringefficient,li2026realistic}, and OVEarth-Bench further examines query forms and target presence \cite{li2026ovearthbench}. Yet systematic coverage and evaluation for these applications remain lacking (Table~\ref{tab:application-coverage}). These benchmarks focus largely on land-cover and urban categories, leaving limited coverage of application-specific facility footprints, resource-extraction sites, pollution distributions and states such as flooded roads, bare agricultural land and clear-cut forest.

In this work, we introduce \textbf{SciOVS}, an OVS benchmark covering six scientific EO application domains (Figure~\ref{fig:overview}): energy and industrial infrastructure, resource extraction, waste and pollution, agriculture and land management, ecosystems and conservation, and disaster management \cite{paganini2018satellite,geo2015strategic}. It comprises 30 tasks from 24 datasets and 7,072 queries, including target-present and verified target-absent cases. We align source label taxonomies with application-specific targets and manually review image and annotation quality (Figure~\ref{fig:construction}).

Using SciOVS, we evaluate 30 representative models without adaptation. The best reaches only 33.97\% mIoU on these application-specific targets (Table~\ref{tab:transfer}). High success on target-present queries can still accompany substantial false positives when targets are absent. Broadly pretrained foundation models show stronger transfer to scientific targets than narrow EO specialization. Among multimodal large language models (MLLMs), general-purpose models lead, whereas EO-focused models rank near the bottom.

To understand these failures, we first test whether richer query formulations improve region selection. We find that appearance cues help more than definitions, but state and attribute qualifiers leave related-region confusion: a blocked-road query, for example, selects a larger fraction of non-target clear-road pixels than of the blocked-road target. Tracing score maps from image--text matching to final prediction reveals a gap between target localization and mask formation. Localized target responses can yield masks that spread onto host regions, as for photovoltaic panels on a roof, or omit a target whose response remains below the decision threshold, as in the waste example. These mismatches identify spatial mask formation as a key bottleneck.

To validate this diagnosis, we propose \textbf{SciAdapt} to guide correlation features before spatial aggregation using target--background criteria estimated from annotated examples. SciOVS provides 150 spatially independent support patches for this evaluation, five per task. Across three compact models, SciAdapt raises mean mIoU from 27.11\% to 45.72\% and lowers target-absent FPR from 17.34\% to 5.02\%. With the same annotated examples, all three adapted models surpass a leading multimodal model in segmentation quality and process queries 2.4--3.3 times as fast.

Our contributions are threefold:

\begin{itemize}
\item We introduce SciOVS, an OVS benchmark covering 30 tasks across six scientific application domains. We align labels from 24 datasets with application-specific targets, manually review image and annotation quality, and provide spatially independent support patches for few-shot adaptation.
\item We systematically evaluate 30 OVS models and find that the best zero-shot mIoU is only 33.97\%, while broadly pretrained foundation models transfer better than narrow EO specialists. Query comparisons and response tracing diagnose region-selection failures, identifying spatial mask formation as a key bottleneck.
\item We further evaluate the effectiveness of few-shot adaptation. Informed by the failure diagnosis, our proposed SciAdapt uses a few annotated examples to guide target selection before spatial aggregation, raising mean mIoU from 27.11\% to 45.72\% and outperforming a leading MLLM under the same annotation budget.
\end{itemize}

\section{Related Work}
\label{sec:related-work}

\textbf{Open-vocabulary and language-guided segmentation.} Dense methods extend CLIP \cite{radford2021learning} through cost aggregation (CAT-Seg \cite{cho2024catseg}), hierarchical decoding and feature refinement \cite{xie2024sed,yu2023convolutions,lan2024proxyclip,lan2024clearclip}. Beyond dense readouts, segmentation uses grounded detection (Grounding DINO \cite{liu2024groundingdino} with SAM 2 \cite{ravi2025sam2}), concept prompting (SAM 3 \cite{carion2026sam3}), or Sa2VA \cite{yuan2026sa2va} and related multimodal decoders \cite{liu2025unipixel,zhou2026samtok,wang2026xsam,wang2026x2sam}. EO adaptations span large-scale pretraining (SkySense-O \cite{zhu2025skysenseo}), feature refinement (SegEarth-OV \cite{li2025segearthov,li2025annotationfree,li2025segearthov3}), image--text alignment (Pi-Seg \cite{li2026realistic}, RemoteSAM \cite{yao2025remotesam}), specialist transfer \cite{ye2025towards,li2026exploringefficient}, geospatial MLLMs \cite{li2025segearthr1,shabbir2025geopixel,ni2026unigeoseg} and student--teacher aerial detection \cite{li2024castdet,li2026castdetoriented}. SciOVS assesses 30 models on scientific targets.

\textbf{Remote sensing segmentation benchmarks.} Recent suites cover cross-dataset OVS (GSNet \cite{ye2025towards}, OVRSISBench \cite{li2026exploringefficient} and OVRSISBenchV2 \cite{li2026realistic}), referring and reasoning segmentation (EarthReason \cite{li2025segearthr1}, GeoSeg-Bench \cite{ni2026unigeoseg}, LaSeRS \cite{xin2026segearthr2}), query and presence tests (OVEarth-Bench \cite{li2026ovearthbench}), and Earth-system understanding (OmniEarth-Bench \cite{wang2026omniearthbench}). Scientific applications require facility extents, extraction and pollution regions, and states such as bare agricultural land and clear-cut forest, extending beyond conventional farmland and woodland masks (Table~\ref{tab:application-coverage}). Existing query and internal-response analyses \cite{ni2026unigeoseg,xin2026segearthr2,li2026ovearthbench,li2026realistic} provide complementary diagnostics. SciOVS links zero-shot evaluation, controlled query/state and response diagnosis, and few-shot improvement on the same tasks, reference masks and valid pixels; verified target-absent queries complement target extraction with false-positive measurements.

\textbf{Few-shot adaptation for segmentation.} Few-shot methods calibrate features or classifiers using residuals (CLIP-Adapter \cite{gao2024clipadapter}), class statistics (GDA \cite{wang2024hard}), prototypes or kernels \cite{silvarodriguez2024closer,bendou2025proker}. Segmentation methods use support matching (Matcher \cite{liu2024matcher} and channel-selective variants \cite{zhuo2025tfm2}), retrieval (RnS \cite{aravanis2026retrieve}), or prompt and alignment adaptation \cite{li2026underwater,heo2026fewshot}. Related approaches explore test-time multi-prompt adaptation \cite{yang2026testtime} and in-context multimodal prompting \cite{wu2026skysensevita}. Whereas readout calibration and post-hoc mask matching act on outputs, SciAdapt injects support-derived target--background discriminant scores before spatial aggregation, outperforming the compared baselines under a five-support budget (Section~\ref{sec:fewshot-evaluation}).

\section{SciOVS Benchmark}
\label{sec:benchmark}

SciOVS provides application-specific segmentation tasks and independent support examples for studying pretrained models and their adaptation. The complete source--target inventory, evaluation conditions and support-pool specifications are provided in Appendices~\ref{sec:app-a}--\ref{sec:app-b}.

\subsection{Task Definition and Benchmark Comparison}
\label{sec:task-definition}

SciOVS evaluates OVS for objects or phenomena whose identity and required spatial extent are specified by scientific applications. Each task pairs a source dataset with a specified target; each evaluation query is an image--target pair. Given a remotely sensed RGB image $I$ and target text $q_t$, a model predicts a binary mask $\hat{Y}=f(I,q_t)$ for the requested target. Source annotations provide the reference mask $Y$ and valid-pixel region $\Omega$, within which predictions are evaluated. When no target is present in $\Omega$, the correct prediction has no foreground pixels.

SciOVS spans six scientific application domains, with 30 tasks from 24 datasets and 7,072 queries over 6,933 satellite, aerial and UAV images (Figure~\ref{fig:overview}). This includes 972 verified target-absent queries across 22 tasks. The GSNet and OVRSISBenchV2 subsets in Table~\ref{tab:application-coverage} emphasize farmland and woody vegetation in agriculture and ecosystems; SciOVS includes production systems, marsh habitat, forest disturbance and disaster states. It also supplies 1,503 resource-extraction and 1,920 waste/pollution positive image--mask pairs.

\subsection{Dataset Construction}
\label{sec:dataset-construction}

\begin{figure*}[t]
    \centering
    \includegraphics[width=\linewidth,height=0.77\textheight,keepaspectratio]{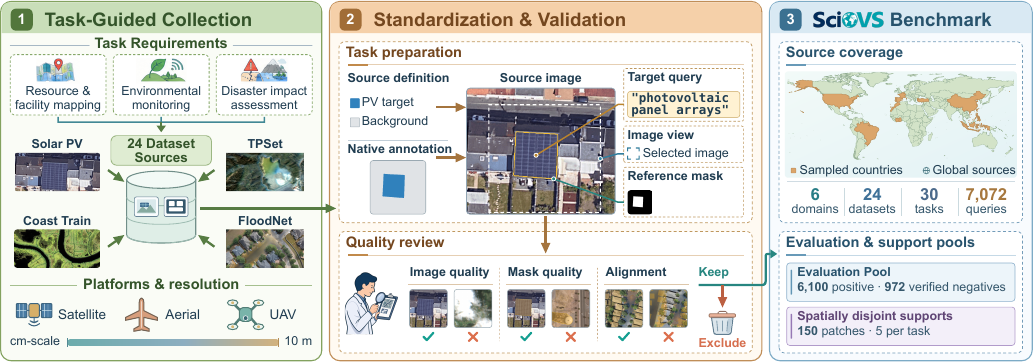}
    \caption{Constructing SciOVS. Task requirements guide source collection, target-mask standardization and quality review. Accepted samples form evaluation and spatially disjoint support pools.}
    \label{fig:construction}
\vspace{-8pt}
\end{figure*}

\textbf{Task-guided collection.} Guided by facility mapping, environmental monitoring and disaster assessment across six scientific domains, we collect pixel-annotated imagery from 24 datasets identified through EO literature and public repositories (Figure~\ref{fig:construction}). These globally distributed sources span satellite, aerial and UAV platforms at centimetre-scale to 10 m resolution, covering high-value long-tail scientific targets.

\textbf{Standardization and quality review.} Scientific targets include facilities within host regions and states within broader categories. We align source labels with these target identities, states and spatial extents by selecting and combining classes while preserving source mask geometry. For example, rooftop photovoltaic arrays are separated from host roofs (Figure~\ref{fig:construction}), while RescueNet's blocked-road mask~\cite{rahnemoonfar2023rescuenet} covers the affected road segment rather than only visible debris. We distinguish bare agricultural land and clear-cut forest in FLAIR~\cite{garioud2022flair}, and treat FloodNet's flooded buildings and roads~\cite{rahnemoonfar2021floodnet} as separate tasks. For reliable scoring, the valid region $\Omega$ includes known target and known non-target pixels, excluding unknown, missing, conflicting and source-ignored pixels. We combine automated screening with manual review to verify image readability, mask quality and spatial--semantic alignment (Appendix~\ref{sec:app-a2}).

\textbf{Evaluation and disjoint support pools.} Validated samples form an evaluation pool of 7,072 queries across 30 tasks: 6,100 target-present queries and 972 verified target-absent queries from the 22 tasks where known non-target annotations establish absence throughout $\Omega$. For few-shot adaptation, we construct a separate pool of 150 manually verified, spatially independent RGB patches with pixel annotations, five per task. We separate support patches from evaluation queries using distinct parent scenes, non-overlapping spatial footprints with buffer zones, or different acquisition years (Appendix~\ref{sec:app-a3}).

\subsection{Evaluation Protocol}
\label{sec:evaluation-protocol}

We evaluate zero-shot capability, diagnose failures and test few-shot improvement on the same tasks and reference masks, using a common scoring rule. All models use the same task-specific inference windows; predictions are mapped back to the original annotation grid and scored over $\Omega$.

\textbf{Shared scoring.} For each source--target task, we pool TP, FP and FN over all positive and negative queries within $\Omega$. False foreground on verified negatives contributes FP and lowers task IoU. We average task IoUs within domains and then weight the six domains equally to obtain mIoU, preventing source sample counts or domain size from determining overall weights. S@50 measures query-level success as the fraction of positive queries with complete-mask IoU $\geq0.5$. Positive-pixel recall measures target recovery, while negative pixel FPR, $\operatorname{FP}/(\operatorname{FP}+\operatorname{TN})$, measures false positives over valid pixels of verified negative queries. S@50, recall, FPR and response scores use the same task/domain hierarchy over their supported data.

\textbf{Zero-shot evaluation.} We ask whether released OVS models can directly segment scientific targets without task adaptation. Thirty models use standard target names and publicly released weights, retaining their default text templates, visual preprocessing and mask prediction rules. Native (zero-shot) denotes these unadapted model outputs.

\textbf{Failure diagnosis.} We examine how query wording and model score maps relate to region-selection failures. \emph{Query formulation.} Across all 30 models and tasks, we compare the standard name (Name), the name with a conceptual definition (Definition), and the name with visible cues (Appearance), keeping the target and reference mask fixed. Segmentation metrics test whether richer wording helps models select the requested regions.

\emph{State and attribute selection.} We ask whether a qualifier selects the requested state while excluding other states of the same class. For example, ``road segments'' (Base) includes blocked and clear roads, whereas ``blocked road segments'' (+State) should retain the former and exclude the latter. Both requests use the same images; coverage is measured separately on the same target and other-state pixels. This distinguishes selective exclusion from losing target coverage.

\emph{Response tracing.} We test whether score maps distinguish target from background when the unadapted mask IoU is below 0.5. Dense models provide image--text matching scores before spatial aggregation (Pre-agg.) and scores used for mask prediction (Final); MLLM Final maps record the fraction of overlapping window masks that mark each pixel as foreground. Pixel average precision (AP) and ROC-AUC are computed per failed query to measure ranking independently of the mask threshold. Their no-discrimination references are the target-pixel fraction for AP (all pixels tied) and 50\% for ROC-AUC.

\textbf{Few-shot adaptation.} We test whether a few annotated examples can improve scientific target segmentation. The main comparison uses five fixed support patches per task. Adaptation methods use the same support patches and frozen features within each of Pi-Seg-L, SkySense-O and CAT-Seg-L, and results average these three base models over the complete query set. Nested budgets of one, two and three patches test how gains depend on annotation effort (Appendix~\ref{sec:app-d}).

\section{Results and Analysis}
\label{sec:experiments}

We assess zero-shot capability, diagnose region-selection failures and evaluate few-shot ways to improve them. Appendices~\ref{sec:app-c}--\ref{sec:app-d} provide detailed results, diagnostic conditions, adaptation details and extended visual evidence.

\subsection{Zero-Shot Evaluation}
\label{sec:evaluation-setup}

\begin{table*}[t]
\centering
\begingroup
\fontsize{8.6}{9.5}\selectfont
\setlength{\tabcolsep}{1pt}
\renewcommand{\arraystretch}{1.10}
\caption{Model Performance on SciOVS. Scores (\%) on 30 tasks/7,072 queries; FPR uses 22 tasks/972 target-absent queries. Parentheses in domain headers indicate task counts. \TableBestScore{Bold}/\TableSecondScore{underlined}: best/second-best IoU and S@50 across all models.}
\label{tab:transfer}
\setlength{\TableColumnWidth}{\dimexpr(\textwidth-65mm-24\tabcolsep-2\lightrulewidth-1.2pt)/9\relax}
\begin{tabular}{@{}>{\raggedright\arraybackslash}p{10mm}>{\raggedright\arraybackslash}p{30mm}>{\centering\arraybackslash}p{15mm}>{\centering\arraybackslash}p{10mm}!{\TableColumnSeparator}*{6}{w{c}{\TableColumnWidth}}!{\TableColumnSeparator}>{\columncolor{OverallTint}[\dimexpr\tabcolsep+.3pt\relax][\tabcolsep]}w{c}{\TableColumnWidth}*{2}{w{c}{\TableColumnWidth}}@{}}
\toprule
\TableHeaderRow
\multicolumn{1}{@{}l}{\TableHead[l]{Global\\rank}} & \multicolumn{1}{l}{\TableHead[l]{Model}} & \multicolumn{1}{c}{\TableHead{Venue}} & \multicolumn{1}{c!{\TableColumnSeparator}}{\TableHead{Family}} &
\multicolumn{6}{c!{\TableColumnSeparator}}{\TableHeadGroup{*{6}{w{c}{\TableColumnWidth}}}{6}{Domain IoU (\%) \(\uparrow\)}{\TableHead{Infra.\\(8)} & \TableHead{Extract.\\(4)} & \TableHead{Pollution\\(3)} & \TableHead{Agri.\\(6)} & \TableHead{Ecology\\(3)} & \TableHead{Disaster\\(6)}}} &
\multicolumn{3}{c@{}}{\TableHeadGroup{*{2}{w{c}{\TableColumnWidth}}w{c}{\TableColumnWidth}}{3}{Overall (\%)}{\TableHead{mIoU\\\(\uparrow\)} & \TableHead{S@50\\\(\uparrow\)} & \TableHead{FPR\\\(\downarrow\)}}} \\
\midrule
\rowcolor{TableGroup}
\multicolumn{13}{@{}l@{}}{\textbf{General-purpose models (18)}} \\*
\textcolor[gray]{0.45}{1} & Sa2VA-4B~\cite{yuan2026sa2va} & \venue{https://doi.org/10.1109/TPAMI.2026.3720379}{TPAMI'26} & MLLM & \score{32.19} & \score{19.12} & \TableBestScore{\score{47.97}} & \score{39.76} & \TableSecondScore{\score{40.08}} & \score{24.70} & \TableBestScore{\score{33.97}} & \TableBestScore{\score{36.37}} & \score{22.68} \\
\textcolor[gray]{0.45}{2} & X2SAM-4B~\cite{wang2026x2sam} & \venue{https://doi.org/10.1007/978-3-032-37152-2_6}{ECCV'26} & MLLM & \TableSecondScore{\score{39.31}} & \TableSecondScore{\score{19.87}} & \score{39.24} & \score{28.39} & \score{37.84} & \score{27.88} & \TableSecondScore{\score{32.09}} & \score{27.81} & \score{13.24} \\
\textcolor[gray]{0.45}{3} & UniPixel-7B~\cite{liu2025unipixel} & \venue{https://doi.org/10.52202/085713-4203}{NeurIPS'25} & MLLM & \score{23.90} & \score{15.24} & \score{36.44} & \TableBestScore{\score{42.67}} & \score{37.24} & \score{31.19} & \score{31.11} & \TableSecondScore{\score{36.35}} & \score{42.99} \\
\textcolor[gray]{0.45}{5} & Sa2VA-2B~\cite{yuan2026sa2va} & \venue{https://doi.org/10.1109/TPAMI.2026.3720379}{TPAMI'26} & MLLM & \score{30.17} & \score{16.24} & \TableSecondScore{\score{42.62}} & \score{36.80} & \score{33.08} & \score{22.43} & \score{30.22} & \score{29.26} & \score{24.35} \\
\textcolor[gray]{0.45}{6} & SAMTok-Qwen~\cite{zhou2026samtok} & \venue{https://openaccess.thecvf.com/content/CVPR2026/html/Zhou_SAMTok_Representing_Any_Mask_with_Two_Words_CVPR_2026_paper.html}{CVPR'26} & MLLM & \score{22.43} & \score{13.37} & \score{33.65} & \score{40.34} & \score{36.93} & \score{26.44} & \score{28.86} & \score{32.51} & \score{55.95} \\
\textcolor[gray]{0.45}{7} & UniPixel-3B~\cite{liu2025unipixel} & \venue{https://doi.org/10.52202/085713-4203}{NeurIPS'25} & MLLM & \score{23.24} & \score{13.97} & \score{27.36} & \TableSecondScore{\score{41.56}} & \score{31.85} & \score{27.26} & \score{27.54} & \score{31.30} & \score{46.37} \\
\textcolor[gray]{0.45}{9} & X-SAM~\cite{wang2026xsam} & \venue{https://doi.org/10.1609/aaai.v40i31.39822}{AAAI'26} & MLLM & \score{23.61} & \score{19.75} & \score{28.18} & \score{26.03} & \score{27.55} & \score{29.62} & \score{25.79} & \score{21.52} & \score{11.00} \\
\textcolor[gray]{0.45}{10} & SAMTok-PLM~\cite{zhou2026samtok} & \venue{https://openaccess.thecvf.com/content/CVPR2026/html/Zhou_SAMTok_Representing_Any_Mask_with_Two_Words_CVPR_2026_paper.html}{CVPR'26} & MLLM & \score{13.77} & \score{11.76} & \score{26.19} & \score{38.67} & \score{30.90} & \score{26.84} & \score{24.69} & \score{29.89} & \score{54.35} \\
\textcolor[gray]{0.45}{11} & CAT-Seg-L~\cite{cho2024catseg} & \venue{https://openaccess.thecvf.com/content/CVPR2024/html/Cho_CAT-Seg_Cost_Aggregation_for_Open-Vocabulary_Semantic_Segmentation_CVPR_2024_paper.html}{CVPR'24} & Dense & \score{26.55} & \score{14.11} & \score{32.49} & \score{21.83} & \score{21.65} & \score{29.11} & \score{24.29} & \score{18.63} & \score{23.41} \\
\textcolor[gray]{0.45}{13} & ProxyCLIP-B~\cite{lan2024proxyclip} & \venue{https://doi.org/10.1007/978-3-031-73113-6_5}{ECCV'24} & Dense & \score{20.36} & \score{14.34} & \score{29.82} & \score{22.08} & \score{29.17} & \score{29.64} & \score{24.24} & \score{24.24} & \score{24.93} \\
\textcolor[gray]{0.45}{16} & GDINO-B + SAM2\textsuperscript{\(\dagger\)} & \venue{https://doi.org/10.1007/978-3-031-72970-6_3}{ECCV'24} & Mask & \score{11.63} & \score{10.69} & \score{21.34} & \score{34.58} & \score{30.54} & \score{22.15} & \score{21.82} & \score{22.50} & \score{67.21} \\
\textcolor[gray]{0.45}{17} & SED-L~\cite{xie2024sed} & \venue{https://openaccess.thecvf.com/content/CVPR2024/html/Xie_SED_A_Simple_Encoder-Decoder_for_Open-Vocabulary_Semantic_Segmentation_CVPR_2024_paper.html}{CVPR'24} & Dense & \score{9.33} & \score{11.45} & \score{26.21} & \score{29.46} & \score{19.05} & \score{27.64} & \score{20.52} & \score{15.12} & \score{58.12} \\
\textcolor[gray]{0.45}{20} & CAT-Seg-B~\cite{cho2024catseg} & \venue{https://openaccess.thecvf.com/content/CVPR2024/html/Cho_CAT-Seg_Cost_Aggregation_for_Open-Vocabulary_Semantic_Segmentation_CVPR_2024_paper.html}{CVPR'24} & Dense & \score{17.70} & \score{13.25} & \score{26.97} & \score{23.51} & \score{11.16} & \score{25.11} & \score{19.62} & \score{13.48} & \score{44.72} \\
\textcolor[gray]{0.45}{22} & ClearCLIP-B~\cite{lan2024clearclip} & \venue{https://doi.org/10.1007/978-3-031-72970-6_9}{ECCV'24} & Dense & \score{16.73} & \score{4.89} & \score{22.04} & \score{17.02} & \score{20.67} & \score{27.56} & \score{18.15} & \score{13.90} & \score{20.42} \\
\textcolor[gray]{0.45}{23} & FC-CLIP-L~\cite{yu2023convolutions} & \venue{https://doi.org/10.52202/075280-1399}{NeurIPS'23} & Dense & \score{11.20} & \score{12.45} & \score{20.95} & \score{21.26} & \score{14.11} & \score{26.92} & \score{17.82} & \score{12.07} & \score{21.52} \\
\textcolor[gray]{0.45}{24} & SED-B~\cite{xie2024sed} & \venue{https://openaccess.thecvf.com/content/CVPR2024/html/Xie_SED_A_Simple_Encoder-Decoder_for_Open-Vocabulary_Semantic_Segmentation_CVPR_2024_paper.html}{CVPR'24} & Dense & \score{18.32} & \score{6.21} & \score{16.92} & \score{20.80} & \score{10.80} & \score{30.11} & \score{17.20} & \score{10.88} & \score{34.12} \\
\textcolor[gray]{0.45}{26} & CLIP-B~\cite{radford2021learning} & \venue{https://proceedings.mlr.press/v139/radford21a.html}{ICML'21} & Dense & \score{9.10} & \score{6.34} & \score{19.94} & \score{17.24} & \score{21.92} & \score{21.60} & \score{16.02} & \score{10.20} & \score{22.90} \\
\textcolor[gray]{0.45}{29} & SAM 3~\cite{carion2026sam3} & \venue{https://proceedings.iclr.cc/paper_files/paper/2026/hash/e0982cbc81401df3430ee1ff780dc7a2-Abstract-Conference.html}{ICLR'26} & Mask & \score{21.13} & \score{8.53} & \score{26.66} & \score{20.43} & \score{0.00} & \score{11.44} & \score{14.70} & \score{13.59} & \score{1.23} \\
\rowcolor{TableGroup}
\multicolumn{13}{@{}l@{}}{\textbf{Remote sensing models (12)}} \\*
\textcolor[gray]{0.45}{4} & SkySense-O~\cite{zhu2025skysenseo} & \venue{https://openaccess.thecvf.com/content/CVPR2025/html/Zhu_SkySense-O_Towards_Open-World_Remote_Sensing_Interpretation_with_Vision-Centric_Visual-Language_Modeling_CVPR_2025_paper.html}{CVPR'25} & Dense & \TableBestScore{\score{45.30}} & \TableBestScore{\score{20.82}} & \score{8.15} & \score{38.14} & \TableBestScore{\score{45.57}} & \score{25.36} & \score{30.56} & \score{27.94} & \score{4.30} \\
\textcolor[gray]{0.45}{8} & Pi-Seg-L~\cite{li2026realistic} & \venue{https://arxiv.org/abs/2604.15652v1}{arXiv'26} & Dense & \score{31.12} & \score{14.30} & \score{31.84} & \score{25.61} & \score{34.90} & \score{21.13} & \score{26.48} & \score{23.07} & \score{24.29} \\
\textcolor[gray]{0.45}{12} & RSKT-Seg-L~\cite{li2026exploringefficient} & \venue{https://ojs.aaai.org/index.php/AAAI/article/view/37521}{AAAI'26} & Dense & \score{14.44} & \score{17.62} & \score{21.23} & \score{31.31} & \score{36.27} & \score{24.81} & \score{24.28} & \score{16.23} & \score{17.49} \\
\textcolor[gray]{0.45}{14} & Pi-Seg-B~\cite{li2026realistic} & \venue{https://arxiv.org/abs/2604.15652v1}{arXiv'26} & Dense & \score{23.56} & \score{14.44} & \score{21.87} & \score{25.80} & \score{26.23} & \score{26.49} & \score{23.06} & \score{19.54} & \score{8.58} \\
\textcolor[gray]{0.45}{15} & RemoteSAM~\cite{yao2025remotesam} & \venue{https://doi.org/10.1145/3746027.3754950}{MM'25} & Dense & \score{19.99} & \score{11.45} & \score{24.85} & \score{23.29} & \score{26.19} & \score{25.38} & \score{21.86} & \score{19.15} & \score{45.39} \\
\textcolor[gray]{0.45}{18} & SegEarth-OV~\cite{li2025segearthov} & \venue{https://openaccess.thecvf.com/content/CVPR2025/html/Li_SegEarth-OV_Towards_Training-Free_Open-Vocabulary_Segmentation_for_Remote_Sensing_Images_CVPR_2025_paper.html}{CVPR'25} & Dense & \score{20.58} & \score{2.89} & \score{21.95} & \score{22.14} & \score{19.75} & \TableBestScore{\score{32.32}} & \score{19.94} & \score{16.75} & \score{13.16} \\
\textcolor[gray]{0.45}{19} & SegEarth-OV2~\cite{li2025annotationfree} & \venue{https://arxiv.org/abs/2508.18067}{arXiv'25} & Dense & \score{20.57} & \score{2.52} & \score{21.27} & \score{22.26} & \score{19.89} & \TableSecondScore{\score{32.13}} & \score{19.77} & \score{16.73} & \score{13.08} \\
\textcolor[gray]{0.45}{21} & GSNet~\cite{ye2025towards} & \venue{https://doi.org/10.1609/aaai.v39i9.33022}{AAAI'25} & Dense & \score{7.46} & \score{12.29} & \score{19.72} & \score{33.49} & \score{23.10} & \score{19.71} & \score{19.30} & \score{14.62} & \score{85.04} \\
\textcolor[gray]{0.45}{25} & SegEarth-OV3~\cite{li2025segearthov3} & \venue{https://arxiv.org/abs/2512.08730}{arXiv'25} & Mask & \score{23.35} & \score{8.64} & \score{31.13} & \score{20.76} & \score{1.92} & \score{15.54} & \score{16.89} & \score{16.13} & \score{1.91} \\
\textcolor[gray]{0.45}{27} & SegEarth-R1~\cite{li2025segearthr1} & \venue{https://arxiv.org/abs/2504.09644}{arXiv'25} & MLLM & \score{28.40} & \score{14.24} & \score{22.54} & \score{25.47} & \score{1.08} & \score{4.15} & \score{15.98} & \score{15.03} & \score{11.99} \\
\textcolor[gray]{0.45}{28} & GeoPixel~\cite{shabbir2025geopixel} & \venue{https://proceedings.mlr.press/v267/shabbir25a.html}{ICML'25} & MLLM & \score{25.12} & \score{14.67} & \score{20.53} & \score{17.29} & \score{7.82} & \score{4.63} & \score{15.01} & \score{12.93} & \score{4.01} \\
\textcolor[gray]{0.45}{30} & UniGeoSeg~\cite{ni2026unigeoseg} & \venue{https://openaccess.thecvf.com/content/CVPR2026/html/Ni_UniGeoSeg_Towards_Unified_Open-World_Segmentation_for_Geospatial_Scenes_CVPR_2026_paper.html}{CVPR'26} & MLLM & \score{23.72} & \score{3.75} & \score{11.25} & \score{5.58} & \score{1.14} & \score{18.25} & \score{10.61} & \score{10.05} & \score{1.82} \\
\bottomrule
\end{tabular}
\par\smallskip
\begin{minipage}{\textwidth}
\footnotesize
Global rank: mIoU order. Family: MLLM, multimodal large language model; Dense, dense prediction; Mask, mask-based prediction. \(\dagger\)GDINO-B + SAM2 = Grounding DINO-B~\cite{liu2024groundingdino} + SAM2.1-L~\cite{ravi2025sam2}.
\end{minipage}
\endgroup
\vspace{-8pt}
\end{table*}

\textbf{Evaluated models.} We evaluate 30 representative OVS models from 24 methods spanning general-purpose and remote sensing OVS, dense and mask-based decoding, and multimodal segmentation. Table~\ref{tab:transfer} groups rows by design focus (general-purpose or remote sensing); the Family column identifies the inference pathway: multimodal large language model (MLLM), dense prediction (Dense) or mask-based prediction (Mask). Model size variants are listed separately.

\label{sec:specialized-segmentation}

\begin{figure}[tbp]
    \centering
    \includegraphics[width=\linewidth]{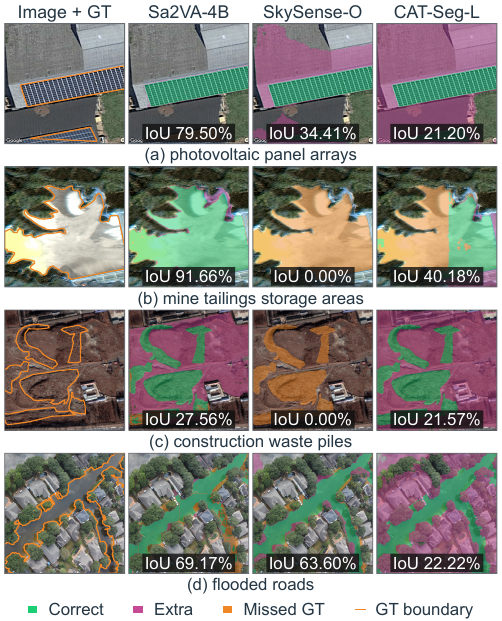}
    \caption{Qualitative comparison of scientific target segmentation. Panels show shared square crops; IoU (\%) is computed over the full valid regions of the source images.}
    \label{fig:native-comparison}
\vspace{-8pt}
\end{figure}

\textbf{Overall zero-shot performance.} mIoU ranges from 10.61\% to 33.97\%, with Sa2VA-4B achieving the highest score (Table~\ref{tab:transfer}). S@50 ranges from 10.05\% to 36.37\%, led by Sa2VA-4B. UniPixel-7B reaches nearly the same S@50 (36.35\%) but has a higher negative FPR (42.99\% versus 22.68\%). SAM 3 and UniGeoSeg combine very low FPR with low S@50. Application leaders differ from the overall ranking: SkySense-O leads three domains, and SegEarth-OV leads disaster management despite ranking 18th overall (Table~\ref{tab:transfer}). Figure~\ref{fig:native-comparison} illustrates how model predictions differ in target extent and background inclusion.

\finding{1}{Scientific target segmentation remains challenging, and high positive-query success can coexist with substantial false positives on target-absent images.}

\textbf{Model capabilities.} Broadly pretrained foundation models provide the strongest transfer to scientific targets. Of the 12 EO-focused models, SkySense-O and Pi-Seg-L rank fourth and eighth overall; the remaining ten occupy ranks 12--30 (Table~\ref{tab:transfer}). EO specialization therefore does not confer an overall advantage. The eight general-purpose MLLMs occupy eight of the overall top ten positions; the EO-focused MLLMs SegEarth-R1, GeoPixel and UniGeoSeg rank 27th, 28th and 30th. Sa2VA and X2SAM combine general multimodal language models with SAM-family mask representations \cite{yuan2026sa2va,wang2026x2sam}. UniPixel links general image and video understanding with pixel-level referring and segmentation \cite{liu2025unipixel}. SkySense-O builds on large-scale self-supervised EO pretraining and vision-centric image--text learning \cite{zhu2025skysenseo}. Together, these results favor broad foundation-model capabilities over specialization on narrower EO data.

\finding{2}{Broadly pretrained foundation models show the strongest transfer to scientific targets; EO-focused models show no clear overall advantage.}

\subsection{Diagnosing Segmentation Failures}
\label{sec:failure-diagnosis}

\begin{table}[t]
    \centering
    \begingroup
    \small
    \setlength{\tabcolsep}{2.5pt}
    \renewcommand{\arraystretch}{1.16}
    \caption{Query and response diagnostics. Panels (a,b) average 30 models. In (b), Base (broad category) and +State (state- or attribute-qualified) queries are paired on 382 image--task pairs across five tasks. Each row in (c) uses its model's own Native failures (mask IoU below 0.5) from 6,100 positive queries. Baseline AP is the target-pixel percentage (all scores tied); Mask IoU is mean query IoU on these failures, averaged by task and domain.}
    \label{tab:diagnosis}
    \par\smallskip\textbf{(a) Query formulations}
    \par\smallskip
    \begin{tabularx}{\linewidth}{@{}>{\raggedright\arraybackslash}X!{\TableColumnSeparator}w{c}{13mm}w{c}{13mm}w{c}{24mm}@{}}
        \toprule
        \TableHeaderRow
        \multicolumn{1}{@{}l!{\TableColumnSeparator}}{\TableHead[l]{Formulation}} & \multicolumn{1}{c}{\TableHead{mIoU\\(\%) \(\uparrow\)}} & \multicolumn{1}{c}{\TableHead{S@50\\(\%) \(\uparrow\)}} & \multicolumn{1}{c@{}}{\TableHead{Negative pixel\\FPR (\%) \(\downarrow\)}} \\
        \midrule
        Name & \score{22.41} & \score{20.25} & \score{27.35} \\
        Definition & \score{21.21} & \score{18.78} & \score{26.90} \\
        Appearance & \score{23.24} & \score{20.53} & \score{28.12} \\
        \bottomrule
    \end{tabularx}
    \par\smallskip\textbf{(b) State and attribute selection}
    \par\smallskip
    \begin{tabularx}{\linewidth}{@{}>{\raggedright\arraybackslash}X!{\TableColumnSeparator}cc!{\TableColumnSeparator}cc@{}}
        \toprule
        \TableHeaderRow
        \multicolumn{1}{@{}l!{\TableColumnSeparator}}{\TableHead[l]{Task}} & \multicolumn{2}{c!{\TableColumnSeparator}}{\TableHeadGroup{cc}{2}{\TableHead{Target\\coverage (\%)}}{\TableHead{Base} & \TableHead{+State $\uparrow$}}} & \multicolumn{2}{c@{}}{\TableHeadGroup{cc}{2}{\TableHead{Other-state\\coverage (\%)}}{\TableHead{Base} & \TableHead{+State $\downarrow$}}} \\
        \midrule
        Flooded buildings & \score{83.95} & \score{60.64} & \score{81.02} & \score{42.53} \\
        Flooded roads & \score{36.39} & \score{72.49} & \score{47.11} & \score{45.74} \\
        Blocked roads & \score{41.13} & \score{32.21} & \score{61.04} & \score{48.41} \\
        Totally destroyed buildings & \score{37.18} & \score{68.32} & \score{73.63} & \score{64.54} \\
        Bare agricultural land & \score{76.57} & \score{83.14} & \score{81.27} & \score{72.62} \\
        \bottomrule
    \end{tabularx}
    \setlength{\arrayrulewidth}{\lightrulewidth}
    \arrayrulecolor{TableDivider}
    \par\smallskip\textbf{(c) Target responses in failed segmentations}
    \par\smallskip
    \begin{tabularx}{\linewidth}{@{}>{\raggedright\arraybackslash}X|*{3}{w{c}{11.5mm}}|w{c}{13mm}@{}}
        \toprule
        \rowcolor{TableHeader}[\tabcolsep][\tabcolsep]
        \multicolumn{1}{@{}l|}{\TableHead[l]{Model}} & \multicolumn{3}{c|}{\TableHeadGroup{*{3}{w{c}{11.5mm}}}{3}{AP (\%)}{\TableHead{Baseline} & \TableHead{Pre-agg.} & \TableHead{Final}}} & \multicolumn{1}{c@{}}{\TableHead{Mask IoU\\(\%)}} \\
        \midrule
        SkySense-O~\cite{zhu2025skysenseo} & \score{16.45} & \score{43.34} & \score{49.53} & \score{11.52} \\
        Pi-Seg-L~\cite{li2026realistic} & \score{18.61} & \score{45.97} & \score{41.66} & \score{17.14} \\
        CAT-Seg-L~\cite{cho2024catseg} & \score{18.02} & \score{44.72} & \score{43.87} & \score{15.49} \\
        SegEarth-OV2~\cite{li2025annotationfree} & \score{19.74} & \score{37.54} & \score{39.07} & \score{12.89} \\
        SED-L~\cite{xie2024sed} & \score{17.09} & \score{36.96} & \score{40.18} & \score{15.36} \\
        RSKT-Seg-L~\cite{li2026exploringefficient} & \score{16.71} & \score{46.14} & \score{23.77} & \score{14.90} \\
        \bottomrule
    \end{tabularx}
    \endgroup
\vspace{-8pt}
\end{table}

\begin{figure}[tbp]
    \centering
    \includegraphics[width=\linewidth]{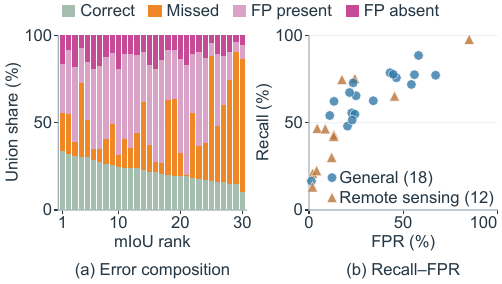}
    \caption{Segmentation error decomposition and recall--false-positive trade-off. (a) Correct, missed-target and target-present/absent FP shares of the prediction--GT union; Correct equals mIoU. (b) Target recall on positive queries versus FPR over valid pixels of verified target-absent queries (22 tasks/972 queries).}
    \label{fig:error-tradeoff}
\vspace{-8pt}
\end{figure}

Strong transfer does not ensure the requested mask. Figure~\ref{fig:error-tradeoff} shows missed target regions alongside background inclusion; high recall can accompany substantial false positives. The following diagnoses examine scientific target discrimination: the ability to distinguish the queried target from other image regions.

\textbf{Query formulation.} Appearance descriptions provide stronger segmentation guidance than conceptual definitions. For photovoltaic arrays, Definition adds ``for converting sunlight into electricity'', whereas Appearance adds ``often showing repeated rows of rectangular panels''. Appearance exceeds Definition by 2.03 percentage points in mIoU on average, with gains in 28 of 30 models (Table~\ref{tab:diagnosis}(a)). Its 0.83-point advantage over Name accompanies a small rise in S@50 and a higher negative FPR: more queries reach the mask-quality threshold, while absent-target queries receive more false positives.

\textbf{State and attribute selection.} Table~\ref{tab:diagnosis}(b) compares the regions retained by broad Base requests and qualified +State requests across 30 models. Both predictions are measured on the same target and other-state pixels, using 182 image--task pairs from four disaster tasks and 200 from bare agricultural land. On the disaster tasks, +State requests still select 50.31\% of other-state pixels on average. For blocked roads, they cover 48.41\% of clear-road pixels but only 32.21\% of blocked-road pixels. In agriculture, adding ``bare'' improves target coverage and reduces coverage of other agricultural land, but the respective 83.14\% and 72.62\% show that much related background remains selected.

\textbf{Response tracing.} A failed mask can conceal useful target--background scores. Pre-agg. and Final AP in Table~\ref{tab:diagnosis}(c) exceed the target-pixel-share baseline, while the corresponding masks achieve only 11.52\%--17.14\% mean query IoU on the same failure sets. Across all eight tested models, mean Final ROC-AUC on these failures is 57.73\%--79.03\%, including 62.76\% for Sa2VA-4B and 62.40\% for X2SAM-4B, above the 50\% no-discrimination reference (full ROC-AUC results in Appendix~\ref{sec:app-c}).

Figure~\ref{fig:dense-response} makes the mismatch visible. Pi-Seg-L localizes photovoltaic panels in pre-aggregation matching (94.72\% AP), but its Final response spreads over the host roof (12.95\% AP). SkySense-O's waste response remains target-aligned, with AP rising from 92.02\% to 99.96\%, yet all Final scores fall at or below the foreground boundary and the mask is empty. Spatial processing can spread the response into background, while the model's decision threshold can leave a localized target unselected.

\begin{figure}[tbp]
    \centering
    \includegraphics[width=\linewidth]{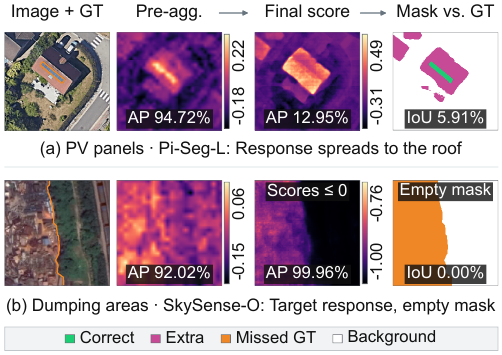}
    \caption{Response-chain analysis of segmentation failures. Photovoltaic-panel responses spread to the host roof; waste retains a localized response but yields an empty mask. Final shows target-minus-background scores, with zero marking the foreground boundary.}
    \label{fig:dense-response}
\vspace{-8pt}
\end{figure}

\finding{3}{Spatial mask formation is a key bottleneck in scientific target discrimination: internal target responses can yield masks that expand into background or select no foreground.}

\subsection{Few-Shot Adaptation Evaluation}
\label{sec:fewshot-evaluation}
\label{sec:method}

The retained target responses in Section~\ref{sec:failure-diagnosis} motivate improving mask formation in compact models. We focus on Pi-Seg-L, SkySense-O and CAT-Seg-L: 0.43B--1.31B cost-volume models whose correlation features can be guided before spatial aggregation. This provides a direct intervention point while retaining efficient query inference (Table~\ref{tab:deployment-cost}). Under the shared protocol (Section~\ref{sec:evaluation-protocol}), we compare SciAdapt with six public few-shot mechanisms (CLIP-Adapter, GDA, CLAP, TFM\textsuperscript{2}, ProKeR and RnS; Table~\ref{tab:fewshot}(a)).

\textbf{Pre-aggregation guidance (SciAdapt).} Local image--text matching yields correlation embeddings $E_0$; frozen spatial aggregation and decoding convert them into Final scores and a binary mask. SciAdapt estimates a fixed Fisher discriminant $D$ \cite{fisher1936use,friedman1989regularized} from target and background pixels in the annotated support patches. Applied to the frozen visual encoder's normalized pixelwise features, $D$ produces a scalar target--background score $g(p)$ at each location $p$. A 128-parameter channel vector $u$, shared across locations, learns how these spatial scores modify the model's image--text correlation embeddings $E_{0,c}(p)$ before spatial aggregation:
\begin{equation}
E'_c(p)=E_{0,c}(p)+\frac{s_c}{2}\,\sigma_E\,u\,g(p).
\label{eq:pre-aggregation-guidance}
\end{equation}
Here $s_1=+1$ for the target and $s_0=-1$ for background; $\sigma_E$ is the support-estimated root-mean-square (RMS) scale of $E_0$. The residual shifts target and background embeddings in opposite directions, while $u$ learns how the frozen model should use the spatial scores. A regularized soft-IoU loss against the support masks trains only $u$; $D$, $\sigma_E$ and the pretrained weights remain fixed. Queries reuse the fitted discriminant and modulator.

\begin{table}[tb]
    \centering
    \begingroup
    \small
    \setlength{\tabcolsep}{3pt}
    \renewcommand{\arraystretch}{1.18}
    \caption{Few-shot adaptation on SciOVS. Adapted methods in (a) use five support patches per task and share frozen features within each base model. Scores are percentages; Mean in (a) and all scores in (b) average the three base models. FPR uses 22 tasks/972 negative queries. In (b), Disc./Mod. denote spatial discriminant scores $g$ and the learned channel modulator $u$; Pos. is Pre/Post aggregation. For ablated variants, ``---'' sets $g=1$ or $u=1$.}
    \label{tab:fewshot}
    \par\smallskip\textbf{(a) Few-shot comparison (mIoU \(\uparrow\))}
    \par\smallskip
    \settowidth{\TableColumnWidth}{\textbf{\score{00.00}}}
    \begin{tabularx}{\columnwidth}{@{}l>{\centering\arraybackslash}X!{\TableColumnSeparator}*{3}{w{c}{\TableColumnWidth}}!{\TableColumnSeparator}>{\columncolor{OverallTint}[\dimexpr\tabcolsep+.3pt\relax][0pt]}c@{}}
        \toprule
        \TableHeaderRow
        \multicolumn{1}{@{}l}{\TableHead[l]{Method}} & \multicolumn{1}{c!{\TableColumnSeparator}}{\TableHead{Venue}} &
        \multicolumn{3}{c!{\TableColumnSeparator}}{\TableHeadGroup{*{3}{w{c}{\TableColumnWidth}}}{3}{Base models}{\TableHead{Pi-\\Seg} & \TableHead{Sky\\Sense} & \TableHead{CAT-\\Seg}}} & \multicolumn{1}{c@{}}{\TableHead{Mean \(\uparrow\)}} \\
        \midrule
        Native (Zero-shot)                                                   & ---                                                                                                                                                                                                         & \score{26.48}                            & \score{30.56}                    & \score{24.29}                    & \score{27.11}                                                       \\
        CLIP-Adapter~\cite{gao2024clipadapter}                                             & \venue{https://doi.org/10.1007/s11263-023-01891-x}{IJCV'24}                                                                                                                       & \score{26.41}                            & \score{30.67}                    & \score{24.31}                    & \score{27.13}                                                       \\
        GDA~\cite{wang2024hard}                                                      & \venue{https://proceedings.iclr.cc/paper_files/paper/2024/hash/7c40c5050bd029a3ea7ff8b01412f735-Abstract-Conference.html}{ICLR'24}                                                      & \score{40.94}                            & \score{42.45}                    & \score{35.31}                    & \score{39.56}                                                       \\
        CLAP~\cite{silvarodriguez2024closer}                                                     & \venue{https://openaccess.thecvf.com/content/CVPR2024/html/Silva-Rodriguez_A_Closer_Look_at_the_Few-Shot_Adaptation_of_Large_Vision-Language_CVPR_2024_paper.html}{CVPR'24} & \score{38.83}                            & \score{34.81}                    & \score{37.09}                    & \score{36.91}                                                       \\
        TFM\textsuperscript{2}~\cite{zhuo2025tfm2}                                   & \venue{https://doi.org/10.1109/WACV61041.2025.00460}{WACV'25}                                                                                                                           & \score{38.38}                            & \score{41.78}                    & \score{35.82}                    & \score{38.66}                                                       \\
        ProKeR~\cite{bendou2025proker}                                                   & \venue{https://openaccess.thecvf.com/content/CVPR2025/html/Bendou_ProKeR_A_Kernel_Perspective_on_Few-Shot_Adaptation_of_Large_Vision-Language_CVPR_2025_paper.html}{CVPR'25}        & \score{32.70}                            & \score{37.78}                    & \score{32.23}                    & \score{34.24}                                                       \\
        RnS~\cite{aravanis2026retrieve}                                                      & \venue{https://openaccess.thecvf.com/content/CVPR2026/html/Aravanis_Retrieve_and_Segment_Are_a_Few_Examples_Enough_to_Bridge_CVPR_2026_paper.html}{CVPR'26}                     & \TableSecondScore{\score{43.39}}                & \TableSecondScore{\score{42.81}}        & \TableSecondScore{\score{41.20}}        & \TableSecondScore{\score{42.47}}                                           \\
        \rowcolor{MethodTint}
        \textbf{SciAdapt}                                        & Ours                                                                                                                                                                                                        & \TableBestScore{\score{45.17}}                   & \TableBestScore{\score{48.25}}           & \TableBestScore{\score{43.74}}           & \TableBestScore{\score{45.72}}                                              \\
        \bottomrule
    \end{tabularx}
    \par\smallskip\textbf{(b) SciAdapt ablations.}
    \par\smallskip
    \setlength{\tabcolsep}{2pt}
    \settowidth{\TableColumnWidth}{\textbf{Disc.}}\edef\TableDiscWidth{\the\TableColumnWidth}
    \settowidth{\TableColumnWidth}{\textbf{Mod.}}\edef\TableModWidth{\the\TableColumnWidth}
    \settowidth{\TableColumnWidth}{\textbf{Post}}\edef\TablePosWidth{\the\TableColumnWidth}
    \begin{tabularx}{\columnwidth}{@{}>{\raggedright\arraybackslash}X!{\TableColumnSeparator}w{c}{\TableDiscWidth}w{c}{\TableModWidth}w{c}{\TablePosWidth}!{\TableColumnSeparator}ccc@{}}
        \toprule
        \TableHeaderRow
        \multicolumn{1}{@{}l!{\TableColumnSeparator}}{\TableHead[l]{Variant}} &
        \multicolumn{3}{c!{\TableColumnSeparator}}{\TableHeadGroup{w{c}{\TableDiscWidth}w{c}{\TableModWidth}w{c}{\TablePosWidth}}{3}{Configuration}{\TableHead{Disc.} & \TableHead{Mod.} & \TableHead{Pos.}}} & \multicolumn{1}{c}{\TableHead{FPR \(\downarrow\)}} & \multicolumn{1}{c}{\TableHead{S@50 \(\uparrow\)}} & \multicolumn{1}{c@{}}{\TableHead{mIoU \(\uparrow\)}} \\
        \midrule
        Native (Zero-shot)                                                    & \multicolumn{3}{c!{\TableColumnSeparator}}{---}                    & \score{17.34}                     & \score{23.21}                     & \score{27.11}                                                                                                                                                                                              \\
        w/o Disc. ($g=1$)                                                 & ---                                        & \(\checkmark\)                    & Pre                               & \score{33.56}                                                     & \score{30.55}                                                    & \score{33.58}                                                       \\
        w/o Mod. ($u=1$)                                                  & \(\checkmark\)                             & ---                               & Pre                               & \score{17.39}                                                     & \score{23.19}                                                    & \score{27.09}                                                       \\
        Post-agg.                                                 & \(\checkmark\)                             & \(\checkmark\)                    & Post                              & \score{5.54}                                                      & \score{43.63}                                                    & \score{42.36}                                                       \\
        \rowcolor{MethodTint}
        \textbf{SciAdapt (Ours)}                                  & \(\checkmark\)                             & \(\checkmark\)                    & \textbf{Pre}                      & \TableBestScore{\score{5.02}}                                             & \TableBestScore{\score{47.01}}                                           & \TableBestScore{\score{45.72}}                                              \\
        \bottomrule
    \end{tabularx}
    \endgroup
\vspace{-8pt}
\end{table}

\textbf{Quality and background rejection.} Under the common five-shot budget, GDA and RnS reach 39.56\% and 42.47\% mean mIoU, while SciAdapt reaches 45.72\%, compared with 27.11\% for Native (Table~\ref{tab:fewshot}(a)). SciAdapt also raises S@50 from 23.21\% to 47.01\% and reduces target-absent pixel FPR from 17.34\% to 5.02\% (Table~\ref{tab:fewshot}(b)).

\textbf{Where the criterion enters.} Selecting an output threshold from the same five support patches raises Native mIoU from 27.11\% to 29.38\%, but increases target-absent pixel FPR from 17.34\% to 28.20\%. Full pre-aggregation guidance reaches 45.72\% mIoU with 5.02\% FPR. Spatial scores and channel learning contribute together: replacing $g$ with a constant or fixing $u=1$ in Eq.~\eqref{eq:pre-aggregation-guidance} removes much of the gain. Moving the intervention after spatial aggregation yields 42.36\% mIoU (Table~\ref{tab:fewshot}(b)), reinforcing the pre-aggregation design.

\textbf{Application costs.} With the same five annotated patches per task, the three independent SciAdapt deployments reach 43.74\%--48.25\% mIoU versus 35.17\% for head-tuned Sa2VA-4B, and process queries 2.4--3.3 times as fast with lower query memory (Table~\ref{tab:deployment-cost}). For Sa2VA-4B, adaptation updates the text-to-mask projection and SAM2 mask decoder with the remaining weights frozen. After one-time support preparation, the SciAdapt models retain near-native query times.

\begin{table}[tbp]
\centering
\begingroup
\small
\setlength{\tabcolsep}{2pt}
\renewcommand{\arraystretch}{1.16}
\caption{Quality and query costs with five support patches per task. mIoU uses all 7,072 queries; query time and peak allocated device memory use 66 fixed queries spanning all 30 tasks in the same environment (batch 1).}
\label{tab:deployment-cost}
\begin{tabularx}{\linewidth}{@{}
>{\hsize=1.32\hsize\linewidth=\hsize\raggedright\arraybackslash}X
>{\hsize=.84\hsize\linewidth=\hsize\centering\arraybackslash}X
>{\hsize=1.32\hsize\linewidth=\hsize\centering\arraybackslash}X!{\TableColumnSeparator}
*{2}{>{\hsize=.78\hsize\linewidth=\hsize\centering\arraybackslash}X}
>{\hsize=.96\hsize\linewidth=\hsize\centering\arraybackslash}X@{}}
\toprule
\TableHeaderRow
\TableHead[l]{Base model} & \TableHead{Params} & \multicolumn{1}{c!{\TableColumnSeparator}}{\TableHead{Adaptation}} & \multicolumn{1}{c}{\TableHead{mIoU\\(\%) $\uparrow$}} & \multicolumn{1}{c}{\TableHead{Time\\(s) $\downarrow$}} & \TableHead{Memory\\(GiB) $\downarrow$} \\
\midrule
Pi-Seg-L & 0.44B & SciAdapt & \TableSecondScore{45.17} & 1.86 & 7.76 \\
SkySense-O & 1.31B & SciAdapt & \TableBestScore{48.25} & \TableBestScore{1.38} & \TableBestScore{5.21} \\
CAT-Seg-L & 0.43B & SciAdapt & 43.74 & \TableSecondScore{1.66} & \TableSecondScore{7.71} \\
Sa2VA-4B & 5.06B & Head tuning & 35.17 & 4.52 & 15.53 \\
\bottomrule
\end{tabularx}
\endgroup
\vspace{-8pt}
\end{table}

\finding{4}{Guiding spatial aggregation with a few annotated examples improves scientific target segmentation at near-native query cost.}

\section{Conclusion}
\label{sec:conclusion}

OVS for scientific applications must delineate the requested target extent and state-specific regions. SciOVS makes this requirement testable by linking capability assessment, failure diagnosis and few-shot adaptation. Broadly pretrained foundation models achieve the strongest transfer to scientific targets, while EO specialization offers no clear overall advantage. Appearance cues help target selection more than conceptual explanations; state and attribute qualifiers change the selected regions but can still mix targets with other regions of the same category. Useful target-related responses persist in failed segmentations, identifying spatial mask formation as a key bottleneck in recovering the requested regions. SciAdapt demonstrates how a few annotated examples can guide region formation. Under the same support budget, the adapted compact models achieve higher mask quality and lower query cost than head-tuned Sa2VA-4B. These findings motivate scientific EO models that combine transferable representations with application-specific target--background criteria and use those criteria during mask formation.

\section*{LLM Usage Statement}
\label{sec:llm-usage}
The authors conceived and supervised this study. OpenAI Codex (GPT-6.1 Sol/6 Astra) assisted in writing code for data processing and the evaluation of pre-trained models; OpenAI ChatGPT (GPT-6 Pro/Image-2.5) aided in the design of illustrations, which were then implemented by the authors; Google Gemini Web provided support for literature retrieval; and Google Gemini CLI (Gemini-4 Argon/Carbon) assisted with manuscript polishing and grammatical review. The authors reviewed the code, experimental results, and final manuscript and take full responsibility for the reported findings and conclusions.

{\small\putbib[references]}
\end{bibunit}
\clearpage
\let\figure\SciOVSOriginalFigure
\let\endfigure\SciOVSOriginalEndFigure
\let\table\SciOVSOriginalTable
\let\endtable\SciOVSOriginalEndTable
\newgeometry{left=17mm,right=17mm,top=23mm,bottom=23mm,headheight=23pt,headsep=7mm,footskip=12mm}
\setlength{\LTcapwidth}{\textwidth}
\renewcommand{\rmdefault}{ptm}\normalfont
\thispagestyle{firstpage}
\noindent{\color{LinkRule}\hrule height 0.6pt}
\vspace{9pt}
{\centering\sffamily\fontsize{17}{22}\selectfont\bfseries
\textcolor{SciOVSTitle}{SciOVS}: Benchmarking Open-Vocabulary Segmentation for Scientific Applications in Earth Observation\par}
\vspace{9pt}
\noindent{\color{LinkRule}\hrule height 0.6pt}
\vspace{10pt}
{\centering\sffamily\fontsize{14}{18}\selectfont\bfseries\color{LinkPurple} Supplementary Material\par}
\vspace{8pt}
\begin{tcolorbox}[enhanced,colback=LinkLavender,colframe=LinkLavender,boxrule=0pt,arc=4pt,left=14pt,right=14pt,top=10pt,bottom=10pt]
This supplement details \hyperref[sec:app-a]{benchmark construction}, \hyperref[sec:app-b]{evaluation protocols}, \hyperref[sec:app-c]{diagnostics} and \hyperref[sec:app-d]{few-shot adaptation}.

\end{tcolorbox}
\appendix
\renewcommand{\thetable}{\thesection\arabic{table}}
\renewcommand{\thefigure}{\thesection\arabic{figure}}
\counterwithin*{table}{section}\counterwithin*{figure}{section}
\startcontents[appendix]
\section*{Contents}
\printcontents[appendix]{}{1}{\setcounter{tocdepth}{2}}
\clearpage
\makeatletter
\let\SciOVSMainNatLinkStart\hyper@natlinkstart
\let\SciOVSMainNatAnchorStart\hyper@natanchorstart
\def\hyper@natlinkstart#1{\SciOVSMainNatLinkStart{supplement.#1}}
\def\hyper@natanchorstart#1{\SciOVSMainNatAnchorStart{supplement.#1}}
\makeatother
\begin{bibunit}[ieeenat_fullname]
\section{Benchmark Specification}
\label{sec:app-a}

\subsection{Scope and Task Inventory}
\label{sec:benchmark-comparison}
\label{sec:app-a1}

\begin{figure}[htbp]
\centering
\includegraphics[width=\linewidth]{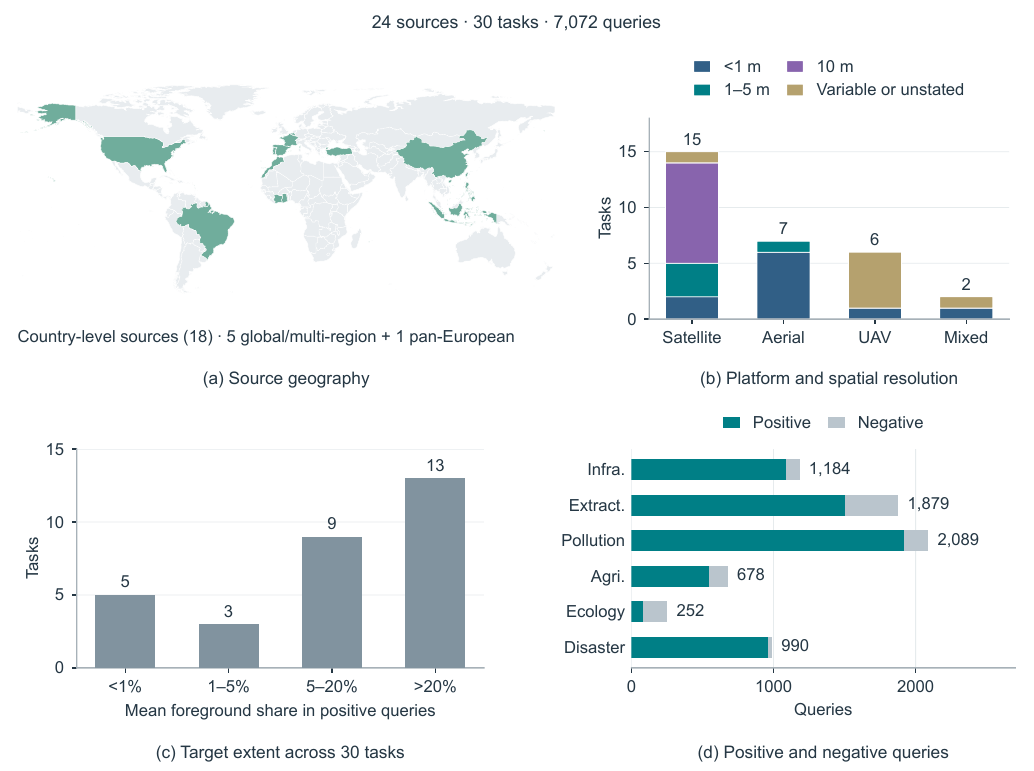}
\caption{Statistical profile of SciOVS. (a) Country-level sampling covers 13 countries across 18 sources; five further sources are global/multi-region and one is pan-European. (b) Task counts by platform and GSD; Mixed denotes satellite/aerial imagery, and Variable or unstated denotes varying scales or unreported GSD. (c) Target extent uses mean target-pixel fractions on positive queries. (d) Positive/negative queries by domain.}
\label{fig:benchmark-profile}
\label{fig:target-vocabulary}
\end{figure}

SciOVS covers 30 application-specific tasks from 24 sources, with 6,100 target-present and 972 verified target-absent queries over 6,933 images. Figure~\ref{fig:benchmark-profile} profiles its geography, platform/resolution groups, target extent and query distribution; Table~\ref{tab:benchmarks} quantifies the coverage and evaluation dimensions compared in Table~\ref{tab:application-coverage}. Across six scientific application domains, SciOVS integrates target-absence evaluation, query and state diagnostics, internal-response analysis and few-shot adaptation.

\begin{table}[!ht]
\centering
\begingroup
\small
\setlength{\tabcolsep}{1.1pt}
\renewcommand{\arraystretch}{1.18}
\caption{Quantitative scientific-application coverage and reported evaluations complementing Table~\ref{tab:application-coverage}.}\label{tab:benchmarks}
\resizebox{\textwidth}{!}{%
\begin{tabular}{@{}lcw{r}{13mm}!{\TableColumnSeparator}*{7}{w{c}{11mm}}!{\TableColumnSeparator}*{4}{w{c}{10mm}}@{}}
\toprule
\TableHeaderRow
\TableHead[l]{Benchmark} & \TableHead{Venue} & \multicolumn{1}{c!{\TableColumnSeparator}}{\TableHead{Evaluation\\size}} &
\multicolumn{7}{c!{\TableColumnSeparator}}{\TableHeadGroup{*{7}{w{c}{11mm}}}{7}{Scientific application coverage}{\TableHead{Infra.} & \TableHead{Extract.} & \TableHead{Pollution} & \TableHead{Agri.} & \TableHead{Ecology} & \TableHead{Disaster} & \TableHead{Domains}}} &
\multicolumn{4}{c@{}}{\TableHeadGroup{*{4}{w{c}{10mm}}}{4}{Reported evaluations}{\TableHead{Abs.} & \TableHead{Query} & \TableHead{Resp.} & \TableHead{Adapt.}}} \\
\midrule
GSNet suite~\cite{ye2025towards} & AAAI'25 & 25,277 & 0 & 0 & 0 & 5,498 & 24,758 & 1,002 & 3/6 & \textemdash & \textemdash & \textemdash & \textemdash \\
OVRSISBenchV2~\cite{li2026realistic} & arXiv'26 & 75,416 & 1,341 & 0 & 0 & 7,856 & 24,874 & 0 & 3/6 & \textemdash & \textemdash & \(\checkmark\) & \textemdash \\
EarthReason~\cite{li2025segearthr1} & arXiv'25 & 1,928 & 272 & 0 & 0 & 60 & 0 & 0 & 2/6 & \textemdash & \textemdash & \textemdash & \textemdash \\
GeoSeg-Bench~\cite{ni2026unigeoseg} & CVPR'26 & 4,137 & 83 & 0 & 0 & 660 & 182 & 0 & 3/6 & \textemdash & \(\checkmark\) & \textemdash & \textemdash \\
LaSeRS~\cite{xin2026segearthr2} & CVPR'26 & 1,337 & 109 & 0 & 8 & 0 & 0 & 0 & 2/6 & \textemdash & \(\checkmark\) & \(\checkmark\) & \textemdash \\
OVEarth-Bench~\cite{li2026ovearthbench} & arXiv'26 & 590 & 45 & 6 & 0 & 31 & 1 & 0 & 4/6 & \(\checkmark\) & \(\checkmark\) & \textemdash & \textemdash \\
\rowcolor{MethodTint}
\textbf{SciOVS (Ours)} & \textit{Ours} & 7,072 & 1,091 & \textbf{1,503} & \textbf{1,920} & 544 & 83 & 959 & \textbf{6/6} & \(\checkmark\) & \(\checkmark\) & \(\checkmark\) & \(\checkmark\) \\
\bottomrule
\end{tabular}}
\par\smallskip\noindent Domains: unique positive image--mask pairs. Size: images (GSNet/OVRSISBenchV2), image--target/text records (others).
\endgroup
\end{table}

Table~\ref{tab:datasets} identifies each source--target task and its image specifications. FLAIR counts once across agriculture and ecosystems; Coast Train Dauphin Island and NAIP count separately despite sharing one publication. Exact query formulations are collected in Table~\ref{tab:query-formulations}.

\begingroup
\small
\setlength{\tabcolsep}{2pt}
\renewcommand{\arraystretch}{1.08}
\begin{longtable}{@{}>{\raggedright\arraybackslash}m{65mm}!{\TableColumnSeparator}>{\centering\arraybackslash}m{17mm}>{\centering\arraybackslash}m{16mm}>{\raggedright\arraybackslash\leftskip=\dimexpr(\linewidth-32mm)/2\relax}m{\dimexpr\linewidth-116mm-10\tabcolsep-\lightrulewidth-.6pt\relax}>{\raggedleft\arraybackslash}m{9mm}>{\raggedleft\arraybackslash}m{9mm}@{}}
\caption{Scientific tasks and source image specifications. P/N count target-present/absent queries within valid regions; PV and ASM denote photovoltaic and artisanal/small-scale mining. GSD is in metres; a dash denotes unreported size or GSD. PCG sizes describe its evaluation region. Exact query texts appear in Table~\ref{tab:query-formulations}.}\label{tab:datasets}\\
\toprule
\TableHeaderRow
\multicolumn{1}{@{}l!{\TableColumnSeparator}}{\textbf{Task / dataset}} & \multicolumn{1}{c}{\textbf{Platform}} & \multicolumn{1}{c}{\textbf{GSD (m)}} & \multicolumn{1}{c}{\textbf{Native size (px)}} & \multicolumn{1}{c}{\textbf{P}} & \multicolumn{1}{c@{}}{\textbf{N}} \\
\midrule
\endfirsthead
\multicolumn{6}{l}{\small Table~\thetable\ (continued)}\\
\toprule
\TableHeaderRow
\multicolumn{1}{@{}l!{\TableColumnSeparator}}{\textbf{Task / dataset}} & \multicolumn{1}{c}{\textbf{Platform}} & \multicolumn{1}{c}{\textbf{GSD (m)}} & \multicolumn{1}{c}{\textbf{Native size (px)}} & \multicolumn{1}{c}{\textbf{P}} & \multicolumn{1}{c@{}}{\textbf{N}} \\
\midrule
\endhead
\midrule
\multicolumn{6}{r}{\small Continued on next page}\\
\endfoot
\bottomrule
\endlastfoot
\rowcolor{TableGroup}
\multicolumn{6}{@{}l@{}}{\textbf{Energy \& Industrial Infrastructure}} \\*
\href{https://www.nature.com/articles/s41597-023-01951-4}{BDAPPV} \cite{kasmi2023crowdsourced} \(\cdot\) PV arrays & Sat./aerial & 0.1/0.2 & 400\(\times\)400 & 354 & 2 \\
\href{https://figshare.com/articles/dataset/Connecticut_Solar_PV_Semantic_Segmentation_Dataset/18982199}{Connecticut Solar PV} \cite{hu2022connecticut} \(\cdot\) PV arrays & Aerial & 0.3 & 2541\(\times\)2541 & 4 & 0 \\
\href{https://huggingface.co/datasets/FederCO23/solar-plants-brazil}{Solar Plants Brazil} \cite{bessi2024solarplantsbrazil} \(\cdot\) Ground-mounted PV & Satellite & 10 & 256\(\times\)256 & 19 & 3 \\
\href{https://arxiv.org/abs/2404.05180}{GloSoFarID} \cite{yang2024glosofarid} \(\cdot\) PV array areas & Satellite & 10 & 256\(\times\)256 & 293 & 63 \\
\href{https://doi.org/10.1109/JSTARS.2026.3684909}{SubstationDataset} \cite{jindgar2026improving} \(\cdot\) Electrical substations & Satellite & 10 & 228\(\times\)228 & 355 & 0 \\
\href{https://openaccess.thecvf.com/content_CVPRW_2019/html/DOAI/Zamir_iSAID_A_Large-scale_Dataset_for_Instance_Segmentation_in_Aerial_Images_CVPRW_2019_paper.html}{iSAID} \cite{zamir2019isaid} \(\cdot\) Storage tanks & Sat./aerial & \textemdash & Large aerial scenes & 5 & 2 \\
\href{https://github.com/SKLSEIIT/RSAPS-ASD}{RSAPS-ASD} \cite{li2025airplane} \(\cdot\) Storage tanks & Satellite & 0.5 & $\sim$4000\(\times\)4000 & 5 & 1 \\
\href{https://www.mdpi.com/2072-4292/10/6/964}{DLRSD} \cite{shao2018performance} \(\cdot\) Storage tanks & Aerial & 0.3 & 256\(\times\)256 & 56 & 22 \\
\rowcolor{TableGroup}
\multicolumn{6}{@{}l@{}}{\textbf{Resource Extraction}} \\*
\href{https://doi.org/10.1080/17538947.2023.2234338}{TPSet} \cite{zhang2023tpset} \(\cdot\) Tailings storage & Satellite & 2 & 512\(\times\)512 & 57 & 22 \\
\href{https://github.com/tist0bsc/EG-UNet}{LCMA} \cite{zhou2023deep} \(\cdot\) Open-pit excavation & Satellite & 2.1 & 256\(\times\)256 & 13 & 5 \\
\href{https://huggingface.co/datasets/ellaampy/SmallMinesDS}{SmallMinesDS Ghana} \cite{oforiampofo2025smallminesds} \(\cdot\) ASM areas & Satellite & 10 & 128\(\times\)128 & 1,094 & 216 \\
\href{https://zenodo.org/records/20747758}{Côte d'Ivoire ASM} \cite{ade2026cotedivoire} \(\cdot\) ASM areas & Satellite & 10 & 128\(\times\)128 & 339 & 133 \\
\rowcolor{TableGroup}
\multicolumn{6}{@{}l@{}}{\textbf{Waste \& Pollution}} \\*
\href{https://www.nature.com/articles/s41597-024-03240-0}{CWLD} \cite{lin2024construction} \(\cdot\) Construction waste piles & Satellite & \textemdash & $\sim$500\(\times\)500 & 377 & 7 \\
\href{https://www.sciencedirect.com/science/article/pii/S1569843226003870}{WasteDump YREB} \cite{shen2026label} \(\cdot\) Waste dumping areas & Satellite & $\sim$0.26 & 256\(\times\)256 & 820 & 162 \\
\href{https://zenodo.org/records/4250706}{Industrial Smoke Plume} \cite{mommert2020characterization} \(\cdot\) Industrial smoke & Satellite & 10 & 120\(\times\)120 & 723 & 0 \\
\rowcolor{TableGroup}
\multicolumn{6}{@{}l@{}}{\textbf{Agriculture \& Land Management}} \\*
\href{https://zenodo.org/records/19487196}{PCG} \cite{aguilar2026greenhouses} \(\cdot\) Plastic greenhouses & Satellite & 10 & 300/301\(\times\)120 (eval.) & 5 & 0 \\
\href{https://zenodo.org/records/19487196}{PCG} \cite{aguilar2026greenhouses} \(\cdot\) Glass greenhouses & Satellite & 10 & 300/301\(\times\)120 (eval.) & 1 & 0 \\
\href{https://arxiv.org/abs/2211.12979}{FLAIR \#1} \cite{garioud2022flair} \(\cdot\) Greenhouses & Aerial & 0.2 & 512\(\times\)512 & 24 & 48 \\
\href{https://arxiv.org/abs/2211.12979}{FLAIR \#1} \cite{garioud2022flair} \(\cdot\) Vineyards & Aerial & 0.2 & 512\(\times\)512 & 150 & 59 \\
\href{https://arxiv.org/abs/2211.12979}{FLAIR \#1} \cite{garioud2022flair} \(\cdot\) Bare agricultural land & Aerial & 0.2 & 512\(\times\)512 & 175 & 25 \\
\href{https://zenodo.org/records/7802444}{Aquafarm} \cite{cortez2023aquafarm} \(\cdot\) Aquaculture ponds & Satellite & $\sim$5 & 128\(\times\)128 & 189 & 2 \\
\rowcolor{TableGroup}
\multicolumn{6}{@{}l@{}}{\textbf{Ecosystems \& Conservation}} \\*
\href{https://www.nature.com/articles/s41597-023-01929-2}{Coast Train Dauphin Island} \cite{buscombe2023coasttrain} \(\cdot\) Marsh vegetation & UAV & 0.05 & 2048\(\times\)2048 & 5 & 0 \\
\href{https://www.nature.com/articles/s41597-023-01929-2}{Coast Train NAIP} \cite{buscombe2023coasttrain} \(\cdot\) Marsh vegetation & Aerial & $\sim$1 & Variable & 66 & 31 \\
\href{https://arxiv.org/abs/2211.12979}{FLAIR \#1} \cite{garioud2022flair} \(\cdot\) Clear-cut forest & Aerial & 0.2 & 512\(\times\)512 & 12 & 138 \\
\rowcolor{TableGroup}
\multicolumn{6}{@{}l@{}}{\textbf{Disaster Management}} \\*
\href{https://www.nature.com/articles/s41597-025-06167-2}{Sen12Landslides} \cite{hoehn2025spatio} \(\cdot\) Landslide areas & Satellite & 10 & 128\(\times\)128 & 779 & 0 \\
\href{https://www.sciencedirect.com/science/article/pii/S0924271623001831}{BurnedAreaUAV} \cite{ribeiro2023burned} \(\cdot\) Burned ground & UAV & \textemdash & 1280\(\times\)720 & 29 & 0 \\
\href{https://doi.org/10.1109/ACCESS.2021.3090981}{FloodNet} \cite{rahnemoonfar2021floodnet} \(\cdot\) Flooded buildings & UAV & \textemdash & \textemdash & 27 & 5 \\
\href{https://doi.org/10.1109/ACCESS.2021.3090981}{FloodNet} \cite{rahnemoonfar2021floodnet} \(\cdot\) Flooded roads & UAV & \textemdash & \textemdash & 24 & 9 \\
\href{https://www.nature.com/articles/s41597-023-02799-4}{RescueNet} \cite{rahnemoonfar2023rescuenet} \(\cdot\) Totally destroyed buildings & UAV & \textemdash & \textemdash & 26 & 4 \\
\href{https://www.nature.com/articles/s41597-023-02799-4}{RescueNet} \cite{rahnemoonfar2023rescuenet} \(\cdot\) Blocked roads & UAV & \textemdash & \textemdash & 74 & 13 \\
\end{longtable}
\endgroup

Figure~\ref{fig:task-diversity} pairs RGB images from all 30 tasks with their ground-truth overlays, illustrating target appearance and annotated extent across the six application domains.

\newcommand{\taskexample}[3]{%
\begin{minipage}[t]{0.315\linewidth}\centering\small
\textbf{#1}\\\strut #2\\[2pt]
\includegraphics[width=\linewidth,trim={#3},clip]{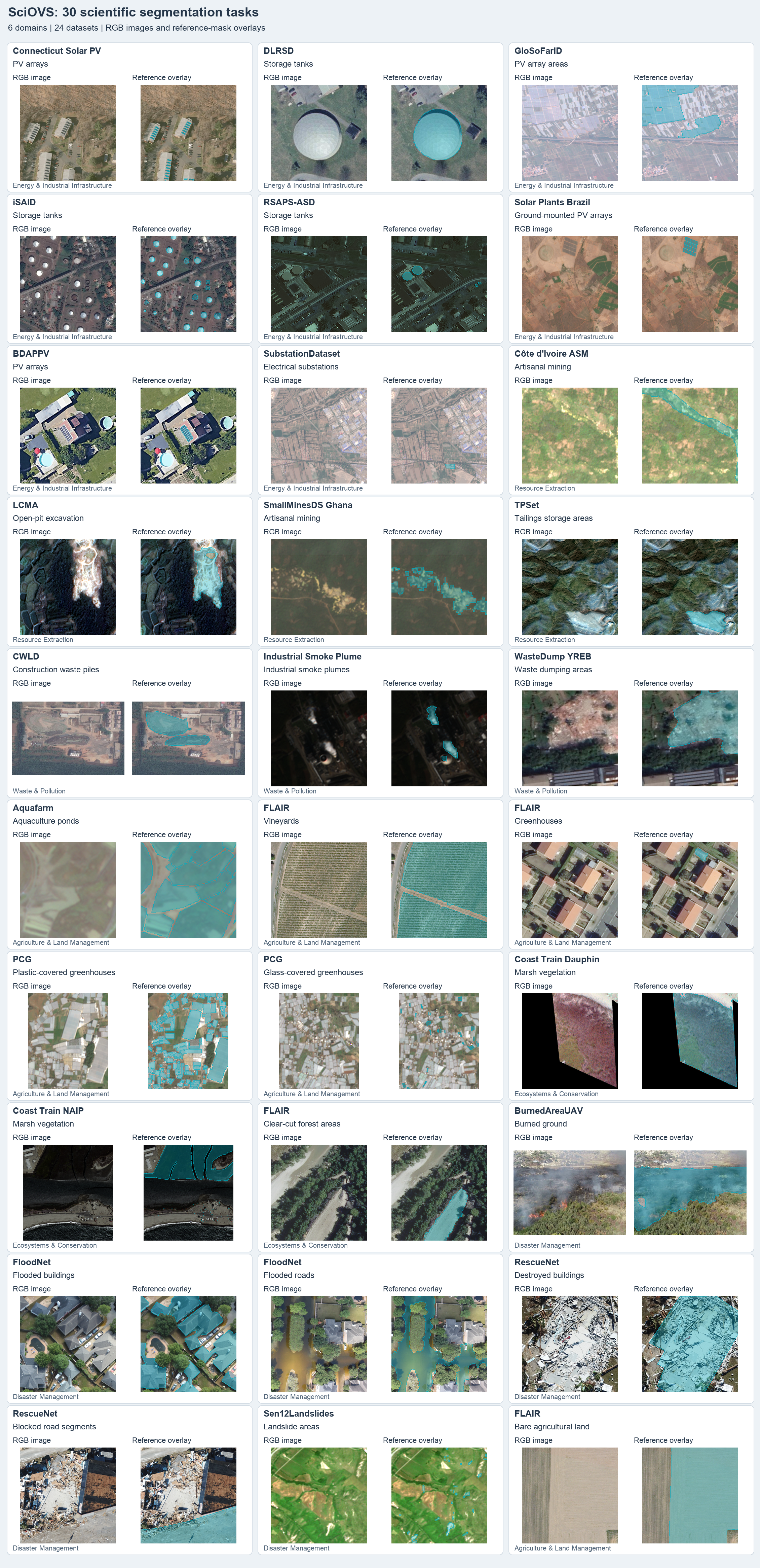}%
\end{minipage}}
\noindent\begin{minipage}{\linewidth}
\centering
\captionsetup{type=figure,hypcap=false}
\par\smallskip\noindent\textbf{(a) Energy and Industrial Infrastructure}\par\smallskip
\noindent\taskexample{BDAPPV}{PV arrays}{35bp 3223bp 1532bp 1152bp}\hspace{0.02\linewidth}%
\taskexample{Connecticut Solar PV}{PV arrays}{35bp 4123bp 1532bp 252bp}\hspace{0.02\linewidth}%
\taskexample{Solar Plants Brazil}{Ground-mounted PV arrays}{1527bp 3673bp 40bp 702bp}\par\smallskip
\noindent\taskexample{GloSoFarID}{PV array areas}{1527bp 4123bp 40bp 252bp}\hspace{0.02\linewidth}%
\taskexample{SubstationDataset}{Electrical substations}{781bp 3223bp 786bp 1152bp}\hspace{0.02\linewidth}%
\taskexample{iSAID}{Storage tanks}{35bp 3673bp 1532bp 702bp}\par\smallskip
\noindent\taskexample{RSAPS-ASD}{Storage tanks}{781bp 3673bp 786bp 702bp}\hspace{0.02\linewidth}%
\taskexample{DLRSD}{Storage tanks}{781bp 4123bp 786bp 252bp}\par\smallskip
\caption{Visual inventory of all 30 tasks across six application domains. Each pair shows RGB (left) and its ground-truth overlay (right).}
\label{fig:task-diversity}
\end{minipage}\par\medskip

\noindent\begin{minipage}{\linewidth}
\centering
\captionsetup{type=figure,hypcap=false}
\noindent\textbf{(b) Resource Extraction}\par\smallskip
\noindent\taskexample{TPSet}{Tailings storage areas}{1527bp 2773bp 40bp 1602bp}\hspace{0.02\linewidth}%
\taskexample{LCMA}{Open-pit excavation}{35bp 2773bp 1532bp 1602bp}\hspace{0.02\linewidth}%
\taskexample{SmallMinesDS Ghana}{Artisanal mining}{781bp 2773bp 786bp 1602bp}\par\smallskip
\noindent\taskexample{Côte d'Ivoire ASM}{Artisanal mining}{1527bp 3223bp 40bp 1152bp}\par\smallskip
\end{minipage}\par\medskip

\noindent\begin{minipage}{\linewidth}
\centering
\captionsetup{type=figure,hypcap=false}
\ContinuedFloat
\noindent\textbf{Figure~\ref{fig:task-diversity} (continued)}\par
\par\smallskip\noindent\textbf{(c) Waste and Pollution}\par\smallskip
\noindent\taskexample{CWLD}{Construction waste piles}{35bp 2323bp 1532bp 2052bp}\hspace{0.02\linewidth}%
\taskexample{WasteDump YREB}{Waste dumping areas}{1527bp 2323bp 40bp 2052bp}\hspace{0.02\linewidth}%
\taskexample{Industrial Smoke Plume}{Industrial smoke plumes}{781bp 2323bp 786bp 2052bp}\par\smallskip
\end{minipage}\par\medskip

\noindent\begin{minipage}{\linewidth}
\centering
\captionsetup{type=figure,hypcap=false}
\noindent\textbf{(d) Agriculture and Land Management}\par\smallskip
\noindent\taskexample{PCG}{Plastic-covered greenhouses}{35bp 1423bp 1532bp 2952bp}\hspace{0.02\linewidth}%
\taskexample{PCG}{Glass-covered greenhouses}{781bp 1423bp 786bp 2952bp}\hspace{0.02\linewidth}%
\taskexample{FLAIR}{Greenhouses}{1527bp 1873bp 40bp 2502bp}\par\smallskip
\noindent\taskexample{FLAIR}{Vineyards}{781bp 1873bp 786bp 2502bp}\hspace{0.02\linewidth}%
\taskexample{Aquafarm}{Aquaculture ponds}{35bp 1873bp 1532bp 2502bp}\hspace{0.02\linewidth}%
\taskexample{FLAIR}{Bare agricultural land}{1527bp 73bp 40bp 4302bp}\par\smallskip
\end{minipage}\par\medskip

\noindent\begin{minipage}{\linewidth}
\centering
\captionsetup{type=figure,hypcap=false}
\noindent\textbf{(e) Ecosystems and Conservation}\par\smallskip
\noindent\taskexample{Coast Train Dauphin}{Marsh vegetation}{1527bp 1423bp 40bp 2952bp}\hspace{0.02\linewidth}%
\taskexample{Coast Train NAIP}{Marsh vegetation}{35bp 973bp 1532bp 3402bp}\hspace{0.02\linewidth}%
\taskexample{FLAIR}{Clear-cut forest areas}{781bp 973bp 786bp 3402bp}\par\smallskip
\end{minipage}\par\medskip

\noindent\begin{minipage}{\linewidth}
\centering
\captionsetup{type=figure,hypcap=false}
\ContinuedFloat
\noindent\textbf{(f) Disaster Management}\par\smallskip
\noindent\taskexample{Sen12Landslides}{Landslide areas}{781bp 73bp 786bp 4302bp}\hspace{0.02\linewidth}%
\taskexample{BurnedAreaUAV}{Burned ground}{1527bp 973bp 40bp 3402bp}\hspace{0.02\linewidth}%
\taskexample{FloodNet}{Flooded buildings}{35bp 523bp 1532bp 3852bp}\par\smallskip
\noindent\taskexample{FloodNet}{Flooded roads}{781bp 523bp 786bp 3852bp}\hspace{0.02\linewidth}%
\taskexample{RescueNet}{Destroyed buildings}{1527bp 523bp 40bp 3852bp}\hspace{0.02\linewidth}%
\taskexample{RescueNet}{Blocked road segments}{35bp 73bp 1532bp 4302bp}\par\smallskip
\caption[]{Visual task inventory (continued).}
\end{minipage}\par\medskip

\subsection{Annotation Semantics and Quality Control}
\label{sec:app-a2}

Source labels are selected or merged for scientific target extents while preserving boundary geometry. Binary sources use target ID 1; iSAID storage-tank instances are merged into one mask. At 10 m, solar masks delineate array regions. Known target/non-target labels define valid pixels; unknown, missing, conflicting and source-ignored labels are excluded. Negative queries require known non-target annotation throughout the valid region; whole-image presence requires complete target annotation.

\textbf{Facilities and extraction.} RSAPS-ASD uses tank ID 3 and ignores 0/11. DLRSD uses tank ID 14 with palette checks and removes ambiguous or overbroad annotations. LCMA selects excavation ID 0, ignores 255 and removes duplicate footprints; its target excludes processing areas, dumps and pit ponds. CWLD selects deposited-pile ID 3, treating vacant ground (1) and facilities (2) as non-target, using original image pairs.

\textbf{Production states and habitats.} PCG selects plastic/glass greenhouse IDs 2/3 from human reference polygons, ignores 0 and uses glass labels only in Antalya. FLAIR retains its 19-class taxonomy: IDs 18/9/15/12 select greenhouses/vineyards/clear-cut forest/bare agricultural land, with 0/19 ignored. The first three tasks use nine official-test ROIs; bare land follows plowed-land class 12, and clear-cuts may retain residual trees. Aquafarm merges abandoned/extensive/intensive pond IDs 1/2/3, including dry ponds, ignores 4 and checks clouds and image--mask alignment.

\textbf{Disaster states.} FloodNet independently evaluates flooded buildings/roads (IDs 1/3), ignores 0 and checks RGB orientation and affected object extents. RescueNet selects totally destroyed buildings (5) and blocked roads (8), with clear roads (7) and vehicles (6) distinct and 0 ignored; blocked-road masks include the affected surface beyond visible debris.

\textbf{Quality review.} Automated metadata/label checks, manual inspection of every retained sample and expert semantic review verify readability, conflict-free labels and target--mask agreement. Coast Train uses marsh ID 4, ignoring 6/7/8/255 for Dauphin and 8/9/10/255 for NAIP. Dense masks are checked against human scribbles and original RGB; unsupported marsh traces and non-unique/conflicting labels are excluded, and fixed annotator IDs resolve duplicates. Of 323 records, 120 are eligible and 203 excluded; ten eligible Dauphin records supply five 2019 evaluation images. Sen12Landslides uses post-event RGB with cloud/snow and target-visibility checks, narrowing 6,739 patches to 1,706 optical candidates and 779 queries. FLAIR bare-land review examines 240 of 1,676 candidates and retains 175 positive/25 negative queries.

Table~\ref{tab:source-provenance} records provenance, evaluation/support separation and data terms for all 24 sources.

\begingroup
\small
\setlength{\tabcolsep}{3pt}
\renewcommand{\arraystretch}{1.14}
\begin{longtable}{@{}>{\raggedright\arraybackslash}p{32mm}>{\raggedright\arraybackslash}p{43mm}>{\raggedright\arraybackslash}p{47mm}>{\raggedright\arraybackslash}p{\dimexpr\linewidth-122mm-6\tabcolsep\relax}@{}}
\caption{Provenance, evaluation/support separation and data terms for the 24 sources.}\label{tab:source-quality}\label{tab:source-provenance}\label{tab:support-sources}\label{tab:source-groups}\label{tab:source-access}\\
\toprule
\TableHeaderRow
\multicolumn{1}{@{}l}{\textbf{Source}} & \multicolumn{1}{c}{\textbf{Region \& Period}} & \multicolumn{1}{c}{\textbf{Eval / Support Isolation}} & \multicolumn{1}{c@{}}{\textbf{License / Terms}} \\
\midrule
\endfirsthead
\multicolumn{4}{l}{\small Table~\thetable\ (continued)}\\
\toprule
\TableHeaderRow
\multicolumn{1}{@{}l}{\textbf{Source}} & \multicolumn{1}{c}{\textbf{Region \& Period}} & \multicolumn{1}{c}{\textbf{Eval / Support Isolation}} & \multicolumn{1}{c@{}}{\textbf{License / Terms}} \\
\midrule
\endhead
\midrule
\multicolumn{4}{r}{\small Continued on next page}\\
\endfoot
\bottomrule
\endlastfoot
\rowcolor{TableGroup}
\multicolumn{4}{@{}l@{}}{\textbf{Energy \& Industrial Infrastructure}} \\*
\href{https://zenodo.org/records/7059985}{BDAPPV} \cite{kasmi2023crowdsourced} & France; Belgium & \textbf{Eval:} no fixed split.\newline\textbf{Support:} distinct train images. & Imagery: IGN Etalab Open Licence 2.0; Google terms.\newline Labels: CC BY 4.0. \\
\addlinespace[3pt]
\href{https://figshare.com/articles/dataset/Connecticut_Solar_PV_Semantic_Segmentation_Dataset/18982199/5}{Connecticut Solar PV} \cite{hu2022connecticut} & Connecticut, USA & \textbf{Eval:} validation.\newline\textbf{Support:} distinct train images. & Imagery: CT ECO public domain; CC BY 4.0 release.\newline Labels: CC BY 4.0. \\
\addlinespace[3pt]
\href{https://huggingface.co/datasets/FederCO23/solar-plants-brazil}{Solar Plants Brazil} \cite{bessi2024solarplantsbrazil} & Brazil & \textbf{Eval:} test.\newline\textbf{Support:} distinct train images. & CC BY-NC 4.0. \\
\addlinespace[3pt]
\href{https://zenodo.org/records/10939100}{GloSoFarID} \cite{yang2024glosofarid} & Global; USA; 2021--2023 & \textbf{Eval:} no fixed split.\newline\textbf{Support:} held-out images. & CC BY 4.0; Sentinel imagery. \\
\addlinespace[3pt]
\href{https://huggingface.co/datasets/neurograce/SubstationDataset}{SubstationDataset} \cite{jindgar2026improving} & Global & \textbf{Eval:} test.\newline\textbf{Support:} separate train image footprints. & CC BY 4.0; Apache-2.0 also listed. Sentinel imagery; OSM label provenance. \\
\addlinespace[3pt]
\href{https://captain-whu.github.io/iSAID/dataset.html}{iSAID} \cite{zamir2019isaid} & Multiple DOTA regions and sensors & \textbf{Eval:} validation.\newline\textbf{Support:} separate train images. & Academic use only.\newline Imagery: Google Earth terms. \\
\addlinespace[3pt]
\href{https://github.com/SKLSEIIT/RSAPS-ASD}{RSAPS-ASD} \cite{li2025airplane} & Global civil-airport scenes & \textbf{Eval:} validation.\newline\textbf{Support:} separate train images. & \textemdash \\
\addlinespace[3pt]
\href{https://sites.google.com/view/zhouwx/dataset}{DLRSD} \cite{shao2018performance} & USA; UC Merced/USGS imagery & \textbf{Eval:} no fixed split.\newline\textbf{Support:} held-out images. & \textemdash \\
\addlinespace[3pt]
\rowcolor{TableGroup}
\multicolumn{4}{@{}l@{}}{\textbf{Resource Extraction}} \\*
\href{https://geodata.pku.edu.cn/index.php?a=show&c=content&id=1945}{TPSet} \cite{zhang2023tpset} & Hebei, China & \textbf{Eval:} test.\newline\textbf{Support:} distinct train/validation images. & Academic research only; source acknowledgement. \\
\addlinespace[3pt]
\href{https://zenodo.org/records/18782249}{LCMA} \cite{zhou2023deep} & Jiangxia, Wuhan, China; 2012-06-20 & \textbf{Eval:} test.\newline\textbf{Support:} train images from the same survey acquisition. & CC BY 4.0. \\
\addlinespace[3pt]
\href{https://huggingface.co/datasets/ellaampy/SmallMinesDS}{SmallMinesDS Ghana} \cite{oforiampofo2025smallminesds} & Southwestern Ghana; January 2016/2022 & \textbf{Eval:} no fixed split.\newline\textbf{Support:} spatially separate train locations. & CC BY-SA 4.0; Sentinel imagery. \\
\addlinespace[3pt]
\href{https://zenodo.org/records/20747758}{Côte d'Ivoire ASM} \cite{ade2026cotedivoire} & Western, central and eastern Côte d'Ivoire & \textbf{Eval:} no fixed split.\newline\textbf{Support:} spatially separate train locations. & CC BY 4.0; Sentinel imagery. \\
\addlinespace[3pt]
\rowcolor{TableGroup}
\multicolumn{4}{@{}l@{}}{\textbf{Waste \& Pollution}} \\*
\href{https://zenodo.org/records/8333888}{CWLD} \cite{lin2024construction} & Changping and Daxing, Beijing, China & \textbf{Eval:} source pool.\newline\textbf{Support:} distinct held-out images. & CC BY 4.0. \\
\addlinespace[3pt]
\href{https://zenodo.org/records/20287542}{WasteDump YREB} \cite{shen2026label} & Yangtze River Economic Belt, China & \textbf{Eval:} test.\newline\textbf{Support:} distinct train parent images. & CC BY 4.0. \\
\addlinespace[3pt]
\href{https://zenodo.org/records/4250706}{Industrial Smoke Plume} \cite{mommert2020characterization} & European E-PRTR industrial sites & \textbf{Eval:} no fixed split.\newline\textbf{Support:} separate acquisitions. & CC BY 4.0; modified Copernicus Sentinel 2019 imagery. \\
\addlinespace[3pt]
\rowcolor{TableGroup}
\multicolumn{4}{@{}l@{}}{\textbf{Agriculture \& Land Management}} \\*
\href{https://zenodo.org/records/19487196}{PCG} \cite{aguilar2026greenhouses} & Agadir, Almería, Antalya, Nantong, Weifang; 2019--2021 & \textbf{Eval:} $x<120$.\newline\textbf{Support:} $x\geq180$; 60 px buffer; $60\times60$ patches. & CC BY 4.0; Sentinel imagery. \\
\addlinespace[3pt]
\href{https://ignf.github.io/FLAIR/FLAIR1/flair_1.html}{FLAIR \#1} \cite{garioud2022flair} & Metropolitan France; 2019-08-14 to 2021-11-11 & \textbf{Eval:} test.\newline\textbf{Support:} train images in separate departments. & Etalab Open Licence 2.0. \\
\addlinespace[3pt]
\href{https://zenodo.org/records/7802444}{Aquafarm} \cite{cortez2023aquafarm} & Philippines; Indonesia & \textbf{Eval:} no fixed split.\newline\textbf{Support:} distinct held-out tiles. & Imagery: Planet NICFI Participant License Agreement.\newline Labels: CC BY 4.0 deposit; NICFI package terms. \\
\addlinespace[3pt]
\rowcolor{TableGroup}
\multicolumn{4}{@{}l@{}}{\textbf{Ecosystems \& Conservation}} \\*
\href{https://doi.org/10.5066/P91NP87I}{Coast Train Dauphin Island} \cite{buscombe2023coasttrain} & Pelican and Little Dauphin Islands, USA; September/December 2018 and March 2019 & \textbf{Eval:} March 2019 images.\newline\textbf{Support:} 2018 orthomosaics; non-overlapping known footprints. & USGS public-domain release. \\
\addlinespace[3pt]
\href{https://doi.org/10.5066/P91NP87I}{Coast Train NAIP} \cite{buscombe2023coasttrain} & US coastal/waterfront imagery; 2010--2019 & \textbf{Eval:} no fixed split.\newline\textbf{Support:} distinct held-out source tiles. & USGS public-domain release. \\
\addlinespace[3pt]
\rowcolor{TableGroup}
\multicolumn{4}{@{}l@{}}{\textbf{Disaster Management}} \\*
\href{https://huggingface.co/datasets/paulhoehn/Sen12Landslides}{Sen12Landslides} \cite{hoehn2025spatio} & Global; events in 2016--2023 & \textbf{Eval:} no fixed split.\newline\textbf{Support:} spatially separate train footprints. & CC BY 4.0; Sentinel imagery. \\
\addlinespace[3pt]
\href{https://zenodo.org/records/7925620}{BurnedAreaUAV} \cite{ribeiro2023burned} & Torre do Pinhão, Portugal; prescribed-fire video & \textbf{Eval:} 29 frames across subsets.\newline\textbf{Support:} 5 disjoint training frames. & CC BY 4.0. \\
\addlinespace[3pt]
\href{https://github.com/BinaLab/FloodNet-Supervised_v1.0}{FloodNet} \cite{rahnemoonfar2021floodnet} & Fort Bend County, Texas, USA; 2017-08-30 to 2017-09-04 (Hurricane Harvey) & \textbf{Eval:} test.\newline\textbf{Support:} distinct held-out test images. & CDLA-Permissive-1.0. \\
\addlinespace[3pt]
\href{https://springernature.figshare.com/collections/RescueNet_A_High_Resolution_UAV_Semantic_Segmentation_Benchmark_Dataset_for_Natural_Disaster_Damage_Assessment/6647354/1}{RescueNet} \cite{rahnemoonfar2023rescuenet} & Mexico Beach, Florida, USA; 2018-10-11 to 2018-10-14 (Hurricane Michael) & \textbf{Eval:} test.\newline\textbf{Support:} validation images from the same event. & Figshare: CC0.\newline README: CC BY-NC-ND 4.0. \\
\addlinespace[3pt]
\end{longtable}
\noindent Terms apply to imagery and labels unless distinguished; a dash denotes unspecified terms. Sentinel imagery retains the \href{https://ewds.climate.copernicus.eu/licences/ec-sentinel}{Copernicus Sentinel data notice}.
\endgroup

\subsection{Support Isolation, Metadata, and Access}
\label{sec:app-supports}
\label{sec:app-a3}
\label{sec:app-a4}
\label{sec:app-d1}

Each SciOVS task provides five manually verified, pixel-annotated support patches that are spatially disjoint from its evaluation regions. Table~\ref{tab:source-provenance} lists the source splits and held-out subsets.

Table~\ref{tab:benchmark-datasheet} summarizes benchmark governance. Task/support manifests, label-standardization scripts and evaluation code accompany the camera-ready release; restricted imagery is obtained from official sources under its original terms.

\begingroup
\small
\setlength{\tabcolsep}{2.5pt}
\renewcommand{\arraystretch}{1.12}
\begin{longtable}{@{}>{\raggedright\arraybackslash}p{26mm}>{\raggedright\arraybackslash}p{\dimexpr\linewidth-26mm-2\tabcolsep\relax}@{}}
\caption{Benchmark datasheet and governance summary.}\label{tab:benchmark-datasheet}\\
\toprule
\TableHeaderRow
\multicolumn{1}{@{}l}{\textbf{Item}} & \multicolumn{1}{c@{}}{\textbf{Specification}} \\
\midrule
\endfirsthead
\multicolumn{2}{l}{\small Table~\thetable\ (continued)}\\
\toprule
\TableHeaderRow
\multicolumn{1}{@{}l}{\textbf{Item}} & \multicolumn{1}{c@{}}{\textbf{Specification}} \\
\midrule
\endhead
\midrule
\multicolumn{2}{r}{\small Continued on next page}\\
\endfoot
\bottomrule
\endlastfoot
Purpose & Measure extraction of application-specific objects, regions and states across six scientific EO domains. \\
\addlinespace[2pt]
Composition & 24 sources; 30 tasks; 6,933 images; 7,072 image--target queries (6,100 positive and 972 verified negative). \\
\addlinespace[2pt]
Annotations & Source-native pixel masks are selected or merged for each target; original boundary geometry and valid-pixel exclusions are retained. \\
\addlinespace[2pt]
Curation & Automated consistency screening, manual review of retained samples, and expert interpretation of target semantics. \\
\addlinespace[2pt]
Adaptation supports & 150 manually verified, spatially independent RGB--mask patches; five fixed patches per task, isolated from evaluation. \\
\addlinespace[2pt]
Evaluation use & Zero-shot evaluation, diagnostics and few-shot adaptation use the benchmark's valid regions, with IoU computed against the reference mask for the requested target. \\
\addlinespace[2pt]
Traceability & Source image, parent scene, coordinates, acquisition metadata and label mapping are retained where supplied by the original source. \\
\addlinespace[2pt]
Release and access & Task/support manifests, standardization scripts and evaluation code accompany the camera-ready release; source imagery is obtained under the original terms. \\
\addlinespace[2pt]
Credit and responsibility & Original dataset citations, access links and declared terms accompany each source in Table~\ref{tab:source-provenance}. \\
\addlinespace[2pt]
\end{longtable}
\endgroup

\section{Evaluation Setup}
\label{sec:app-b}

\textbf{Unified evaluation scope.} Task definitions, reference masks and valid regions $\Omega$ connect zero-shot assessment, controlled diagnosis and few-shot adaptation. All 30 models use the benchmark tasks and three query formulations; state/attribute comparisons cover five tasks with request-specific masks, and response tracing covers eight models. Matched-budget method comparisons use 150 spatially independent support patches, complemented by 1/2/3/5-shot budget studies and a separate five-selection study on 11 tasks across six domains.

\subsection{Inference Windows and Macro Scoring}
\label{sec:app-b1}

Official test splits take priority. Validation splits are used when they provide public pixel ground truth, and sources without official splits constitute external evaluation. Split and acquisition metadata accompany each query.

All models receive the same task-specific RGB windows before their published preprocessing, including any model-specific image transformations. Window coordinates map predictions back to the source annotation grid, where overlapping outputs receive equal weight before query-level scoring. The 11,923 distinct RGB windows yield 11,992 window--target requests per model. PCG inputs stay within its physical evaluation region.

\begin{table}[!h]
\centering
\begingroup
\small
\setlength{\tabcolsep}{3pt}
\renewcommand{\arraystretch}{1.18}
\caption{Task-specific inference windows. Dimensions and strides are in original-image pixels. Whole means the complete original image; target-specific rows supersede source-wide rows.}\label{tab:shared-view}
\begin{tabularx}{\linewidth}{@{}>{\raggedright\arraybackslash}p{48mm}>{\raggedright\arraybackslash}X>{\centering\arraybackslash}p{34mm}@{}}
\toprule
\TableHeaderRow
\TableHead[l]{Source or target} & \multicolumn{1}{c}{\TableHead{Field of view}} & \TableHead{Stride} \\
\midrule
PCG & Up to 144\(\times\)144, confined to the 120-pixel-wide evaluation region & 72, with edge coverage \\
Coast Train Dauphin Island & 1024\(\times\)1024 & 768 \\
Coast Train NAIP & Whole if long side \(\leq\)1536 and aspect ratio \(\leq\)2; otherwise windows with sides \(\leq\)1024 and aspect ratio \(\leq\)2 & 50\% per side, with edge coverage \\
Connecticut Solar PV; iSAID; RSAPS-ASD & 512\(\times\)512 & 256 \\
CWLD & Whole if long side \(\leq\)1024 and aspect ratio \(\leq\)2.5; otherwise 1024\(\times\)1024 & 512 \\
FLAIR greenhouses & 256\(\times\)256 & 128 \\
FLAIR vineyards, bare agricultural land and clear-cut areas & Whole & Whole \\
FloodNet flooded buildings & 1536\(\times\)1536 & 768 \\
FloodNet flooded roads & 2048\(\times\)2048 & 1024 \\
RescueNet destroyed buildings & 1024\(\times\)1024 & 512 \\
RescueNet blocked roads & 2048\(\times\)2048 & 1024 \\
BurnedAreaUAV & 960\(\times\)720 & 480 horizontally; 720 vertically \\
All other sources & Whole & Whole \\
\bottomrule
\end{tabularx}
\endgroup
\end{table}

\textbf{Metric definitions.} For task $t$, let $P_t$ and $N_t$ denote target-present and verified-negative queries, with $Q_t=P_t\cup N_t$. The pixel counts $\mathrm{TP}_{ti}$, $\mathrm{FP}_{ti}$, $\mathrm{FN}_{ti}$ and $\mathrm{TN}_{ti}$ are computed within query $i$'s valid region $\Omega_{ti}$. Query and task IoUs are
\begin{equation}
J_{ti}=\frac{\mathrm{TP}_{ti}}{\mathrm{TP}_{ti}+\mathrm{FP}_{ti}+\mathrm{FN}_{ti}},
\qquad
\mathrm{IoU}_t=\frac{\sum_{i\in Q_t}\mathrm{TP}_{ti}}{\sum_{i\in Q_t}(\mathrm{TP}_{ti}+\mathrm{FP}_{ti}+\mathrm{FN}_{ti})}.
\label{eq:query-task-iou}
\end{equation}
Task IoU pools positive and negative queries, so false foreground on negatives contributes FP. Query-IoU+ and S@50 instead give equal weight to each positive query:
\begin{equation}
\operatorname{Query\!\text{-}\!IoU}^{+}_t=\frac{1}{|P_t|}\sum_{i\in P_t}J_{ti},
\qquad
\operatorname{S@50}_t=\frac{1}{|P_t|}\sum_{i\in P_t}\mathbf{1}[J_{ti}\geq0.5].
\label{eq:query-success}
\end{equation}
Precision and recall pool positive-query pixels; FPR pools valid negative-query pixels:
\begin{equation}
\operatorname{Precision}_t=\frac{\sum_{i\in P_t}\mathrm{TP}_{ti}}{\sum_{i\in P_t}(\mathrm{TP}_{ti}+\mathrm{FP}_{ti})},
\quad
\operatorname{Recall}_t=\frac{\sum_{i\in P_t}\mathrm{TP}_{ti}}{\sum_{i\in P_t}(\mathrm{TP}_{ti}+\mathrm{FN}_{ti})},
\quad
\operatorname{FPR}_t=\frac{\sum_{i\in N_t}\mathrm{FP}_{ti}}{\sum_{i\in N_t}(\mathrm{FP}_{ti}+\mathrm{TN}_{ti})}.
\label{eq:pixel-rates}
\end{equation}

Undefined task metrics and empty-union IoUs remain undefined. Precision is defined only where foreground is predicted. For metric $m$, $\mathcal T_{d,m}$ contains the supporting tasks in domain $d$ and $\mathcal D_m$ the supporting domains:

\begin{equation}
\operatorname{Macro}(m)=\frac{1}{|\mathcal D_m|}
\sum_{d\in\mathcal D_m}
\frac{1}{|\mathcal T_{d,m}|}\sum_{t\in\mathcal T_{d,m}}m_t.
\label{eq:macro-metric}
\end{equation}

Ratios are reported as percentages, and mIoU is $\operatorname{Macro}(\mathrm{IoU})$. For adaptation, task/domain aggregation precedes averaging base models and support-pool orderings.

\clearpage
\subsection{Evaluated Models and Native Interfaces}
\label{sec:app-b2}
\label{sec:app-b3}

CAT-Seg and SED use their COCO-Stuff pretrained models; FC-CLIP uses its COCO-panoptic model. Pi-Seg uses the public OVRSISBenchV2 models, including the ViT-L model with Student-t visual and Laplace textual perturbations. Table~\ref{tab:models} lists the backbones and public weight sources.

\par\addvspace{6pt}
\begingroup
\small
\setlength{\tabcolsep}{2pt}
\renewcommand{\arraystretch}{1.08}
\noindent\begin{minipage}{\linewidth}
\captionsetup{hypcap=false,skip=8pt}
\captionof{table}{Model families, backbones and public weight sources for all 30 evaluated configurations. Family labels follow the main leaderboard.}\label{tab:models}
\begin{tabular}{@{}>{\raggedright\arraybackslash}p{37mm}>{\centering\arraybackslash}p{12mm}>{\raggedright\arraybackslash}p{55mm}>{\raggedright\arraybackslash}p{\dimexpr\linewidth-104mm-6\tabcolsep\relax}@{}}
\toprule
\TableHeaderRow
\multicolumn{1}{@{}l}{\textbf{Model variants}} & \multicolumn{1}{c}{\textbf{Family}} & \multicolumn{1}{c}{\textbf{Backbones}} & \multicolumn{1}{c@{}}{\textbf{Weight source}} \\
\midrule
\rowcolor{TableGroup}
\multicolumn{4}{@{}l@{}}{\textbf{General-purpose models (18 configurations)}} \\*
Sa2VA-4B / 2B \cite{yuan2026sa2va} & MLLM & Qwen3-VL-4B/2B + SAM2 & Hugging Face: \href{https://huggingface.co/ByteDance/Sa2VA-Qwen3-VL-4B}{4B} / \href{https://huggingface.co/ByteDance/Sa2VA-Qwen3-VL-2B}{2B} \\
X2SAM-4B \cite{wang2026x2sam} & MLLM & Qwen3-VL-4B + SAM2.1-L & \href{https://huggingface.co/hao9610/X2SAM}{Hugging Face} \\
UniPixel-7B / 3B \cite{liu2025unipixel} & MLLM & Qwen2.5-VL-7B/3B + SAM2.1-B+ & Hugging Face: \href{https://huggingface.co/PolyU-ChenLab/UniPixel-7B}{7B} / \href{https://huggingface.co/PolyU-ChenLab/UniPixel-3B}{3B} \\
SAMTok-Qwen /\newline PLM \cite{zhou2026samtok} & MLLM & Qwen3-VL-4B-co / PLM-1B-co & Hugging Face: \href{https://huggingface.co/zhouyik/Qwen3-VL-4B-SAMTok-co}{Qwen} / \href{https://huggingface.co/zhouyik/PLM-1B-SAMTok-co}{PLM} \\
X-SAM \cite{wang2026xsam} & MLLM & Phi3-mini + SigLIP2 + SAM-L & \href{https://huggingface.co/hao9610/X-SAM}{Hugging Face} \\
CAT-Seg-L / B \cite{cho2024catseg} & Dense & ViT-L/14@336px / ViT-B/16 & \href{https://github.com/cvlab-kaist/CAT-Seg#pretrained-models}{GitHub} \\
ProxyCLIP-B \cite{lan2024proxyclip} & Dense & ViT-B/16 + DINO-B/8 & GitHub: \href{https://github.com/openai/CLIP#api}{CLIP} / \href{https://github.com/facebookresearch/dino#pretrained-models}{DINO} \\
Grounding DINO-B + SAM2.1-L \cite{liu2024groundingdino,ravi2025sam2} & Mask & Swin-B detector + SAM2.1-L & Hugging Face: \href{https://huggingface.co/ShilongLiu/GroundingDINO/blob/main/groundingdino_swinb_cogcoor.pth}{detector}\newline GitHub: \href{https://github.com/facebookresearch/sam2#download-checkpoints}{SAM2} \\
SED-L / B \cite{xie2024sed} & Dense & ConvNeXt-L / B & \href{https://github.com/xb534/SED#results}{GitHub} \\
ClearCLIP-B \cite{lan2024clearclip} & Dense & ViT-B/16 & \href{https://github.com/openai/CLIP#api}{GitHub} \\
FC-CLIP-L \cite{yu2023convolutions} & Dense & ConvNeXt-L & \href{https://github.com/bytedance/fc-clip#model-zoo}{GitHub} \\
CLIP-B \cite{radford2021learning} & Dense & ViT-B/16 & \href{https://github.com/openai/CLIP#api}{GitHub} \\
SAM 3 \cite{carion2026sam3} & Mask & SAM3 & \href{https://huggingface.co/facebook/sam3}{Hugging Face} \\
\rowcolor{TableGroup}
\multicolumn{4}{@{}l@{}}{\textbf{Remote sensing models (12 configurations)}} \\*
SkySense-O \cite{zhu2025skysenseo} & Dense & SwinV2-Huge + hierarchical mask decoder & \href{https://huggingface.co/zqcraft/SkySense-O}{Hugging Face} \\
Pi-Seg-L / B \cite{li2026realistic} & Dense & L: ViT-L/14@336px, Student-t/Laplace\newline B: ViT-B/16, Gaussian/Gaussian & \href{https://huggingface.co/kkk2026/Pi-Seg_for_OVRSISBenchV2}{Hugging Face} \\
\addlinespace[2pt]
RSKT-Seg-L \cite{li2026exploringefficient} & Dense & ViT-L/14@336px\newline + RemoteCLIP ViT-B/32 + RSIB ViT-B/8 & \href{https://github.com/LiBingyu01/RSKT-Seg}{GitHub} \\
\addlinespace[2pt]
RemoteSAM \cite{yao2025remotesam} & Dense & Swin-B + BERT and semantic decoder & \href{https://huggingface.co/1e12Leon/RemoteSAM}{Hugging Face} \\
SegEarth-OV \cite{li2025segearthov} & Dense & ViT-B/16 + SimFeatUp & \href{https://github.com/likyoo/SegEarth-OV#dependencies-and-installation}{GitHub} \\
SegEarth-OV2 \cite{li2025annotationfree} & Dense & ViT-B/16 + SimFeatUp & GitHub: \href{https://github.com/openai/CLIP#api}{CLIP} / \href{https://github.com/earth-insights/SegEarth-OV-2/blob/main/simfeatup_dev/weights/xclip_jbu_one_million_aid.ckpt}{SimFeatUp} \\
GSNet \cite{ye2025towards} & Dense & CLIP ViT-B/16 + DINO ViT-B/8 specialist & \href{https://github.com/yecy749/GSNet#training-and-evaluation}{GitHub} \\
SegEarth-OV3 \cite{li2025segearthov3} & Mask & SAM3 & \href{https://huggingface.co/facebook/sam3}{Hugging Face} \\
SegEarth-R1 \cite{li2025segearthr1} & MLLM & Phi-1.5 + Swin-B & \href{https://huggingface.co/earth-insights/SegEarth-R1-EarthReason}{Hugging Face} \\
GeoPixel \cite{shabbir2025geopixel} & MLLM & InternLM-XComposer2d5 + SAM2-L & \href{https://huggingface.co/MBZUAI/GeoPixel-7B-RES}{Hugging Face} \\
UniGeoSeg \cite{ni2026unigeoseg} & MLLM & Phi + Swin-B & \href{https://huggingface.co/nishuo1999/UniGeoSeg}{Hugging Face} \\
\bottomrule
\end{tabular}
\end{minipage}
\endgroup

SciOVS evaluation images are disjoint from the evaluated checkpoints' documented training imagery. In the zero-shot evaluation, all models use publicly released weights without task-specific fine-tuning.

Table~\ref{tab:native-interfaces} records eleven interfaces grouped by model type. Here $q$ is the requested Name or diagnostic text, and $P(q)$ is ``Please segment all $q$.'' Two-class inputs are \texttt{[background, q]}, with target label 1 and argmax ties assigned to background; empty mask sets yield empty predictions.

Continuous scores are mapped back to the source annotation grid and averaged with equal weight across windows covering each pixel, then converted to the final mask using the interface's native threshold or argmax. Native binary window masks are mapped to the same grid and fused by strict majority vote ($>0.5$).

\begingroup
\small
\setlength{\tabcolsep}{3pt}
\renewcommand{\arraystretch}{1.14}
\begin{longtable}{@{}>{\raggedright\arraybackslash}p{41mm}>{\raggedright\arraybackslash}p{43mm}>{\raggedright\arraybackslash}p{26mm}>{\raggedright\arraybackslash}p{\dimexpr\linewidth-110mm-6\tabcolsep\relax}@{}}
\caption{Released query interfaces, context limits and mask decisions for all 30 model configurations.}\label{tab:native-interfaces}\\
\toprule
\TableHeaderRow
\multicolumn{1}{@{}l}{\textbf{Interface \& Models}} & \multicolumn{1}{c}{\textbf{Query Template}} & \multicolumn{1}{c}{\TableHead{Context or\\Output}} & \multicolumn{1}{c@{}}{\textbf{Mask Decision}} \\
\midrule
\endfirsthead
\multicolumn{4}{l}{\small Table~\thetable\ (continued)}\\
\toprule
\TableHeaderRow
\multicolumn{1}{@{}l}{\textbf{Interface \& Models}} & \multicolumn{1}{c}{\textbf{Query Template}} & \multicolumn{1}{c}{\TableHead{Context or\\Output}} & \multicolumn{1}{c@{}}{\textbf{Mask Decision}} \\
\midrule
\endhead
\midrule
\multicolumn{4}{r}{\small Continued on next page}\\
\endfoot
\bottomrule
\endlastfoot
\rowcolor{TableGroup}
\multicolumn{4}{@{}l@{}}{\textbf{Dense Matching \& Cost-Volume Models}} \\*
\textbf{Dense sigmoid}\newline CAT-Seg-B/L, Pi-Seg-B/L, GSNet, RSKT-Seg-L, SED-B/L, SkySense-O & CAT/Pi/GSNet/RSKT: ``A photo of a \{class\} in the scene''\newline SED's native ImageNet templates (80)\newline SkySense: ``A remote sensing image of a \{class\}.'' & 77 tokens & Two sigmoid channels; target argmax.\newline SED: full decoding. \\
\addlinespace[3pt]
\textbf{ImageNet ensemble}\newline CLIP-B, ClearCLIP-B, ProxyCLIP-B, SegEarth-OV, SegEarth-OV2 & OpenAI ImageNet ensemble (80 templates) & 77 tokens & CLIP/ClearCLIP/OV: $\operatorname{softmax}(50z)$; argmax.\newline ProxyCLIP: scale 40; argmax; probability threshold 0.\newline OV2: fixed background prototype; float16 $\operatorname{softmax}(50z)$; peak $<0.3$ selects background, otherwise argmax. \\
\addlinespace[3pt]
\textbf{Query-mask ensemble}\newline FC-CLIP-L & ViLD prompt ensemble (14) & 77 tokens & Query-mask aggregation; geometric class-score ensemble; target argmax. \\
\addlinespace[3pt]
\textbf{Referring encoder}\newline RemoteSAM & ``$q$ in the image'' & 20-token BERT prefix, including special tokens & Two-class argmax on 896-pixel grid; nearest-grid binary-mask restoration. \\
\addlinespace[3pt]
\rowcolor{TableGroup}
\multicolumn{4}{@{}l@{}}{\textbf{Promptable Mask \& Detector-Mask Pipelines}} \\*
\textbf{Promptable instances}\newline SAM 3, SegEarth-OV3 & $q$ & 32 tokens; long inputs truncated & SAM 3: object/presence confidence $>0.5$; union of instance pixels $>0.5$; max-mask response $>0.5$.\newline OV3: $\max(\max_i p_i s_i,p_{\mathrm{sem}})p_{\mathrm{presence}}\geq0.5$. \\
\addlinespace[3pt]
\textbf{Grounded boxes + masks}\newline GDINO-B + SAM2.1-L & Lowercase $q$ with terminal period & Detector tokenizer & Box/text confidence $>0.3$/$>0.25$; SAM2.1-L mask-logit $>0$ union; continuous response $>0.5$. \\
\addlinespace[3pt]
\rowcolor{TableGroup}
\multicolumn{4}{@{}l@{}}{\textbf{Multimodal Large Language Models}} \\*
\textbf{Chat mask union}\newline Sa2VA-2B/4B & \texttt{\textless{}image\textgreater{}}$P(q)$; native chat processor & Output: 2,048 tokens; greedy decoding & Union of returned masks after $>0.5$ binarization. \\
\addlinespace[3pt]
\textbf{Language--mask decoder}\newline UniPixel-3B/7B, GeoPixel (RES) & $P(q)$; UniPixel native chat template & UniPixel: 512 output tokens.\newline GeoPixel: 16,384 context tokens incl. vision; 300 output tokens. & UniPixel: native binary-mask union.\newline GeoPixel: decoded-mask union at logit $>0$. \\
\addlinespace[3pt]
\textbf{Mask-token decoder}\newline SAMTok-PLM/Qwen & $P(q)$; native chat template & Output: PLM 256 / Qwen 512 tokens & Mask-token repair; VQ-SAM2 decoding; bilinear restoration; $>0.5$ binarization and union. \\
\addlinespace[3pt]
\textbf{Category-list decoder}\newline X-SAM, X2SAM-4B & Category-list prompt\newline Categories: \texttt{background, q} & Model-specific processors and contexts & Mask/class-score weighting; target-label argmax. Lowercase categories; remove \texttt{-merged/-other/-stuff} suffixes and replace hyphens with spaces. \\
\addlinespace[3pt]
\textbf{Instruction--reference decoder}\newline SegEarth-R1, UniGeoSeg & Instruction + \texttt{\textless{}refer\textgreater{}}$q$\newline R1: Referring\newline UniGeoSeg: Reasoning & 2,048 tokens; prompt/reference encoded separately & Highest-score mask; nearest-grid restoration.\newline R1: remove centre padding.\newline UniGeoSeg: referring-prompt mode. \\
\addlinespace[3pt]
\end{longtable}
\noindent\begin{minipage}{\linewidth}
\textbf{Exact long prompts.} X-SAM/X2SAM use ``Can you segment the image based on the following categories: \{categories\}? Please output the segmentation masks.'' SegEarth-R1/UniGeoSeg use the prefix ``This is an image \texttt{\textless{}image\textgreater{}}, Please doing \{mode\} Segmentation according to the following instruction:'' and reference \texttt{\textless{}refer\textgreater{}}$q$, with \{mode\} expanded to Referring/Reasoning, respectively.

\smallskip\noindent In SegEarth-OV3, $p_i$, $s_i$, $p_{\mathrm{sem}}$ and $p_{\mathrm{presence}}$ denote instance probability, processor score, semantic probability and presence probability.
\end{minipage}
\endgroup

\section{Zero-Shot and Diagnostic Analysis}
\label{sec:app-c}

Table~\ref{tab:native-response-raw} reports Final ROC-AUC on failed segmentations for all eight models.

\subsection{Zero-Shot Performance and Predictions}
\label{sec:app-zero-shot}
\label{sec:app-c3}
\label{sec:app-c5}

Table~\ref{tab:transfer-details} complements the main leaderboard with positive-query IoU, precision and recall. Table~\ref{tab:task-matrix} reports the median, interquartile range and best IoU across 30 models for each task. The changing best-model identities and gaps between median and best scores expose target-specific capabilities beyond the overall ranking.

\par\addvspace{6pt}
\begingroup
\small
\setlength{\tabcolsep}{2.5pt}
\renewcommand{\arraystretch}{1.18}
\noindent\begin{minipage}{\linewidth}
\captionsetup{hypcap=false,skip=8pt}
\captionof{table}{Positive-query quality of evaluated models. Scores (\%) cover 30 tasks. Query-IoU+ averages query IoUs within tasks; precision and recall pool positive-query pixels. The task count indicates where precision is defined (out of 30). Panels follow mIoU rank from left to right.}\label{tab:transfer-details}
\begin{minipage}[t]{0.485\linewidth}
\centering
\textbf{(a) Ranks 1--15}\par\smallskip
\begin{tabular}{@{}>{\raggedright\arraybackslash}p{\dimexpr28mm-\lightrulewidth-.6pt\relax}!{\TableColumnSeparator}cccc@{}}
\toprule
\TableHeaderRow
\TableHead[l]{Model} & \TableHead{Query-\\IoU+ $\uparrow$} & \TableHead{Precision\\$\uparrow$} & \TableHead{Tasks with\\precision} & \TableHead{Recall\\$\uparrow$} \\
\midrule
Sa2VA-4B & \TableSecondScore{35.62} & 50.77 & 30/30 & 55.61 \\
X2SAM-4B & 29.89 & 46.30 & 29/30 & 62.23 \\
UniPixel-7B & \TableBestScore{37.56} & 40.32 & 30/30 & 78.58 \\
SkySense-O & 27.79 & 63.45 & 27/30 & 46.79 \\
Sa2VA-2B & 31.41 & 44.52 & 30/30 & 54.90 \\
SAMTok-Qwen & 35.27 & 36.79 & 30/30 & 77.49 \\
UniPixel-3B & 33.46 & 35.62 & 30/30 & 75.72 \\
Pi-Seg-L & 27.84 & 36.29 & 30/30 & 75.30 \\
X-SAM & 24.56 & 38.63 & 30/30 & 54.11 \\
SAMTok-PLM & 31.65 & 33.02 & 30/30 & 71.90 \\
CAT-Seg-L & 24.85 & 35.05 & 30/30 & 72.83 \\
RSKT-Seg-L & 22.99 & 31.14 & 30/30 & 74.74 \\
ProxyCLIP-B & 26.74 & 37.90 & 30/30 & 65.41 \\
Pi-Seg-B & 21.33 & 45.05 & 29/30 & 46.53 \\
RemoteSAM & 24.47 & 34.63 & 30/30 & 65.28 \\
\bottomrule
\end{tabular}
\end{minipage}\hfill%
\begin{minipage}[t]{0.485\linewidth}
\centering
\textbf{(b) Ranks 16--30}\par\smallskip
\begin{tabular}{@{}>{\raggedright\arraybackslash}p{\dimexpr28mm-\lightrulewidth-.6pt\relax}!{\TableColumnSeparator}cccc@{}}
\toprule
\TableHeaderRow
\TableHead[l]{Model} & \TableHead{Query-\\IoU+ $\uparrow$} & \TableHead{Precision\\$\uparrow$} & \TableHead{Tasks with\\precision} & \TableHead{Recall\\$\uparrow$} \\
\midrule
GDINO-B + SAM2 & 26.92 & 28.41 & 30/30 & 77.17 \\
SED-L & 22.49 & 26.87 & 30/30 & \TableSecondScore{88.49} \\
SegEarth-OV & 20.57 & 46.67 & 30/30 & 43.25 \\
SegEarth-OV2 & 20.63 & 46.95 & 30/30 & 42.26 \\
CAT-Seg-B & 20.75 & 29.77 & 30/30 & 77.67 \\
GSNet & 22.78 & 22.96 & 30/30 & \TableBestScore{97.71} \\
ClearCLIP-B & 17.91 & 34.79 & 30/30 & 48.04 \\
FC-CLIP-L & 18.01 & 29.54 & 30/30 & 67.29 \\
SED-B & 17.47 & 29.25 & 30/30 & 62.55 \\
SegEarth-OV3 & 14.37 & 66.49 & 21/30 & 21.01 \\
CLIP-B & 14.55 & 28.94 & 27/30 & 51.57 \\
SegEarth-R1 & 17.47 & 34.86 & 30/30 & 30.21 \\
GeoPixel & 18.24 & 54.45 & 30/30 & 22.62 \\
SAM 3 & 11.80 & 58.84 & 19/30 & 16.59 \\
UniGeoSeg & 10.98 & 57.90 & 29/30 & 13.32 \\
\bottomrule
\end{tabular}
\end{minipage}
\end{minipage}
\endgroup

\begingroup
\small
\setlength{\tabcolsep}{4pt}
\renewcommand{\arraystretch}{1.18}
\begin{longtable}{@{}>{\raggedright\arraybackslash}p{45mm}>{\raggedleft\arraybackslash}p{42mm}>{\centering\arraybackslash}p{18mm}>{\raggedright\arraybackslash\leftskip=\dimexpr(\linewidth-27mm)/2\relax}p{54mm}@{}}
\caption{Task-level IoU (\%) distributions across 30 models. Task order follows Table~\ref{tab:datasets}.}\label{tab:task-matrix}\\
\toprule
\TableHeaderRow
\multicolumn{1}{@{}l}{\textbf{Task}} & \multicolumn{1}{c}{\textbf{Median [Q1, Q3] $\uparrow$}} & \multicolumn{1}{c}{\textbf{Best $\uparrow$}} & \multicolumn{1}{c@{}}{\textbf{Best model}} \\
\midrule
\endfirsthead
\multicolumn{4}{l}{\small Table~\thetable\ (continued)}\\
\toprule
\TableHeaderRow
\multicolumn{1}{@{}l}{\textbf{Task}} & \multicolumn{1}{c}{\textbf{Median [Q1, Q3] $\uparrow$}} & \multicolumn{1}{c}{\textbf{Best $\uparrow$}} & \multicolumn{1}{c@{}}{\textbf{Best model}} \\
\midrule
\endhead
\midrule
\multicolumn{4}{r}{\small Continued on next page}\\
\endfoot
\bottomrule
\endlastfoot
\rowcolor{TableGroup}
\multicolumn{4}{@{}l@{}}{\textbf{Energy \& Industrial Infrastructure}} \\*
BDAPPV · PV & 28.62 [15.87, 48.90] & 69.36 & SegEarth-OV3~\cite{li2025segearthov3} \\
CT Solar · PV & 1.27 [0.24, 2.97] & 15.73 & SegEarth-OV2~\cite{li2025annotationfree} \\
Brazil Solar · PV & 23.69 [13.82, 66.03] & 87.14 & Sa2VA-2B~\cite{yuan2026sa2va} \\
GloSoFarID · PV & 32.09 [25.40, 39.09] & 60.39 & SkySense-O~\cite{zhu2025skysenseo} \\
Substations & 1.80 [0.84, 3.72] & 10.46 & Sa2VA-2B~\cite{yuan2026sa2va} \\
iSAID · tanks & 8.76 [2.03, 23.84] & 62.63 & SkySense-O~\cite{zhu2025skysenseo} \\
RSAPS-ASD · tanks & 0.49 [0.14, 2.68] & 57.40 & SkySense-O~\cite{zhu2025skysenseo} \\
DLRSD · tanks & 42.28 [33.30, 58.88] & 74.97 & Pi-Seg-B~\cite{li2026realistic} \\
\rowcolor{TableGroup}
\multicolumn{4}{@{}l@{}}{\textbf{Resource Extraction}} \\*
TPSet · tailings & 7.36 [5.82, 9.98] & 29.82 & SegEarth-R1~\cite{li2025segearthr1} \\
LCMA · excavation & 15.97 [5.22, 22.13] & 40.79 & X2SAM-4B~\cite{wang2026x2sam} \\
Ghana · ASM & 17.50 [8.13, 20.01] & 51.92 & SkySense-O~\cite{zhu2025skysenseo} \\
Côte d’Ivoire · ASM & 9.58 [7.06, 11.42] & 31.35 & SkySense-O~\cite{zhu2025skysenseo} \\
\rowcolor{TableGroup}
\multicolumn{4}{@{}l@{}}{\textbf{Waste \& Pollution}} \\*
CWLD · piles & 19.49 [16.89, 23.97] & 32.10 & Sa2VA-2B~\cite{yuan2026sa2va} \\
YREB · dumping & 33.10 [16.66, 40.51] & 56.99 & Sa2VA-4B~\cite{yuan2026sa2va} \\
Smoke plumes & 25.15 [14.75, 34.96] & 61.60 & SegEarth-OV3~\cite{li2025segearthov3} \\
\rowcolor{TableGroup}
\multicolumn{4}{@{}l@{}}{\textbf{Agriculture \& Land Management}} \\*
PCG · plastic & 34.99 [9.52, 40.08] & 49.85 & Sa2VA-4B~\cite{yuan2026sa2va} \\
PCG · glass & 2.01 [0.00, 2.26] & 4.21 & Sa2VA-2B~\cite{yuan2026sa2va} \\
FLAIR · greenhouses & 0.47 [0.27, 0.82] & 6.02 & GeoPixel~\cite{shabbir2025geopixel} \\
FLAIR · vineyards & 66.56 [59.10, 72.21] & 84.13 & SkySense-O~\cite{zhu2025skysenseo} \\
FLAIR · bare agri. & 46.36 [35.42, 58.34] & 77.45 & Sa2VA-4B~\cite{yuan2026sa2va} \\
Aquafarm · ponds & 15.09 [1.97, 40.85] & 68.45 & UniPixel-7B~\cite{liu2025unipixel} \\
\rowcolor{TableGroup}
\multicolumn{4}{@{}l@{}}{\textbf{Ecosystems \& Conservation}} \\*
Coast Dauphin · marsh & 40.50 [11.27, 58.31] & 91.96 & SkySense-O~\cite{zhu2025skysenseo} \\
Coast NAIP · marsh & 33.96 [27.05, 38.57] & 45.65 & Pi-Seg-L~\cite{li2026realistic} \\
FLAIR · clear-cut & 1.35 [1.09, 1.80] & 4.41 & SegEarth-OV3~\cite{li2025segearthov3} \\
\rowcolor{TableGroup}
\multicolumn{4}{@{}l@{}}{\textbf{Disaster Management}} \\*
Sen12Landslides & 4.71 [4.56, 4.85] & 6.10 & GeoPixel~\cite{shabbir2025geopixel} \\
BurnedAreaUAV & 33.73 [31.97, 39.45] & 71.93 & Sa2VA-2B~\cite{yuan2026sa2va} \\
FloodNet · buildings & 25.30 [15.03, 31.24] & 71.03 & RemoteSAM~\cite{yao2025remotesam} \\
FloodNet · roads & 29.83 [22.56, 40.47] & 56.61 & SegEarth-OV3~\cite{li2025segearthov3} \\
RescueNet · destroyed & 36.69 [24.99, 41.84] & 52.49 & FC-CLIP-L~\cite{yu2023convolutions} \\
RescueNet · blocked & 18.18 [4.40, 24.99] & 36.77 & SED-L~\cite{xie2024sed} \\
\end{longtable}
\endgroup

\begin{figure}[htbp]
\centering
\includegraphics[width=\linewidth]{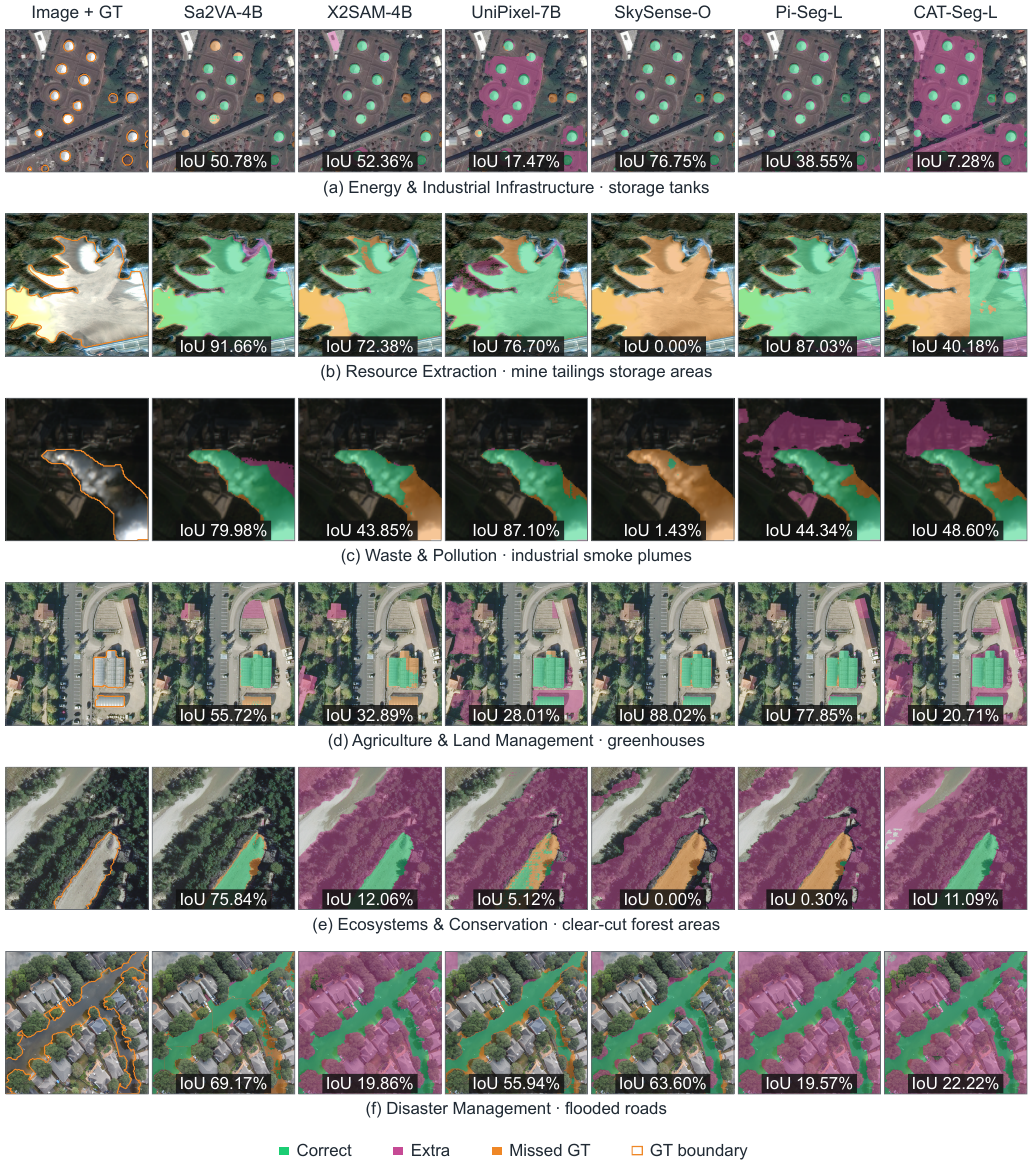}
\caption{Native region selection across six scientific domains. Columns compare the same six models on matching display crops. IoU is measured on the complete valid source image; orange outlines mark reference boundaries, and the error colors distinguish correct, extra and missed target pixels.}
\label{fig:native-comparison-extra}
\end{figure}

Figure~\ref{fig:native-comparison-extra} compares six models on one example from each application domain. The same targets reveal missed structures, background inclusion and different retention of affected regions, including tanks, tailings, smoke, greenhouses, clear-cut forest and flooded roads.

\begin{figure}[htbp]
\centering
\includegraphics[width=\linewidth]{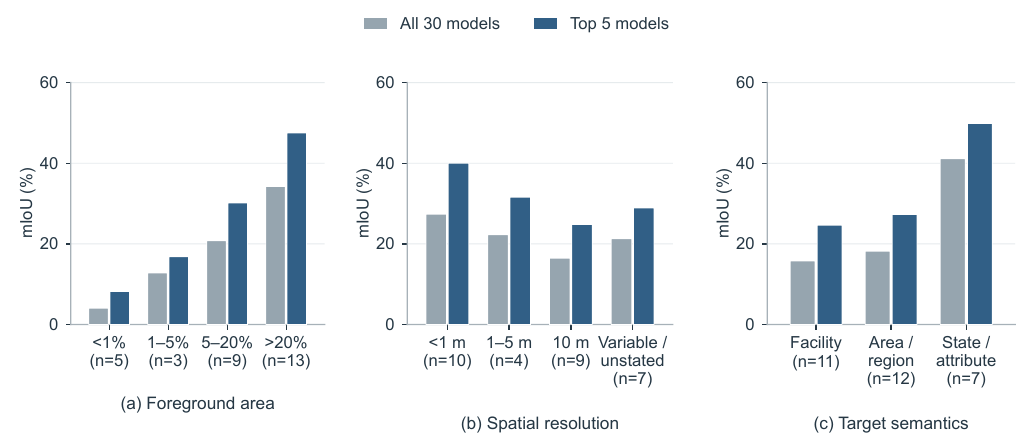}
\caption{Zero-shot performance grouped by (a) target extent, (b) GSD and (c) target semantics. Bars average all 30 models or the five highest-ranked models on the full benchmark; n denotes tasks. Target-extent bins use positive-query means. Variable or unstated denotes varying scales or unreported GSD.}
\label{fig:difficulty-attribution}
\end{figure}

\textbf{Target extent, resolution and semantics.} Figure~\ref{fig:difficulty-attribution} groups tasks by mean target-pixel fraction on positive queries, recorded GSD and target type. Across all 30 models, mean mIoU ranges from 4.04\% for targets below 1\% of valid pixels to 34.25\% for targets above 20\%; the fixed top-five cohort follows the same ordering, from 8.18\% to 47.53\%. Sub-metre imagery averages 27.35\% mIoU versus 16.46\% at 10 m, with corresponding top-five scores of 39.99\% and 24.79\%. Facility and area/region tasks average 15.75\% and 18.18\%, versus 41.13\% for state/attribute tasks. These profiles highlight small targets and coarse-resolution imagery as demanding conditions for zero-shot segmentation. Each group uses its supported task/domain composition and the macro scoring in Appendix~\ref{sec:app-b}.

\begin{figure}[htbp]
\centering
\includegraphics[width=\linewidth]{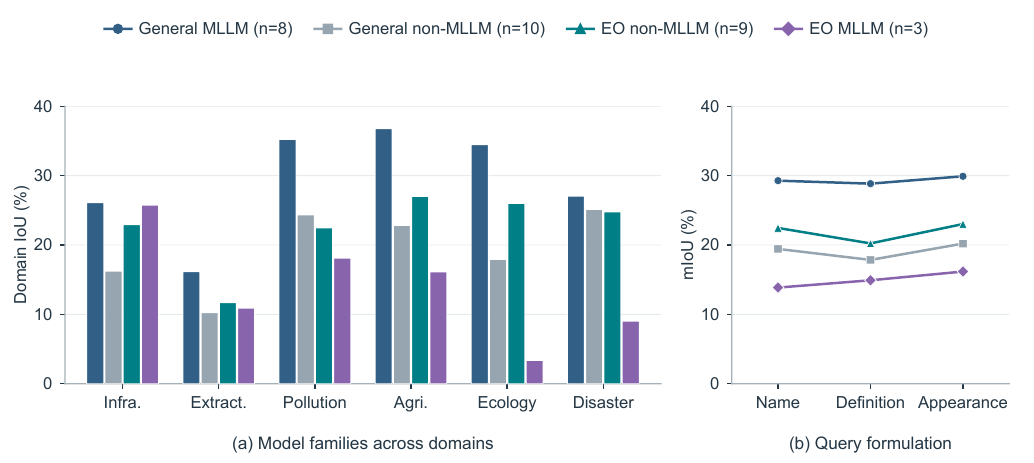}
\caption{Model-family profiles across scientific domains and query formulations. The domain panel uses formal zero-shot results, averaged within each family. The query panel uses matched Name, Definition and Appearance conditions on all 30 tasks; non-MLLM groups include Dense and Mask methods.}
\label{fig:family-analysis}
\end{figure}

\textbf{Model families and query formulations.} Figure~\ref{fig:family-analysis} groups the 30 models as General MLLM (8), General non-MLLM (10), EO non-MLLM (9) and EO MLLM (3). The non-MLLM groups retain both Dense and Mask methods. General MLLMs have the highest family mean in each domain; EO non-MLLMs average 22.46\% mIoU overall, compared with 19.44\% for general non-MLLMs, while EO MLLMs average 13.87\%. In the matched query experiment, Appearance gives the highest family mean in all four groups: EO MLLMs rise from 13.87\% with Name to 16.18\%, and general MLLMs from 29.28\% to 29.91\%.

\clearpage
\subsection{Query and State Diagnostics}
\label{sec:app-query-state}
\label{sec:app-c-controls}
\label{sec:app-state-selection}

The query-formulation comparison uses all 30 models and 7,072 queries with fixed targets, reference masks and model interfaces. Each task has one fixed Definition and one fixed Appearance description appended to Name. Table~\ref{tab:query-formulations} gives all 30 triples in task-inventory order.

\begingroup
\small
\setlength{\tabcolsep}{3pt}
\renewcommand{\arraystretch}{1.12}
\begin{longtable}{@{}>{\raggedright\arraybackslash}p{28mm}>{\raggedright\arraybackslash}p{30mm}>{\raggedright\arraybackslash}p{52mm}>{\raggedright\arraybackslash}p{\dimexpr\linewidth-110mm-6\tabcolsep\relax}@{}}
\caption{Complete query formulations for the 30 tasks, ordered as in Table~\ref{tab:datasets}. Each cell gives the full input text.}\label{tab:query-formulations}\\
\toprule
\TableHeaderRow
\multicolumn{1}{@{}l}{\textbf{Task}} & \multicolumn{1}{c}{\textbf{Name}} & \multicolumn{1}{c}{\textbf{Definition}} & \multicolumn{1}{c@{}}{\textbf{Appearance}} \\
\midrule
\endfirsthead
\multicolumn{4}{l}{\small Table~\thetable\ (continued)}\\
\toprule
\TableHeaderRow
\multicolumn{1}{@{}l}{\textbf{Task}} & \multicolumn{1}{c}{\textbf{Name}} & \multicolumn{1}{c}{\textbf{Definition}} & \multicolumn{1}{c@{}}{\textbf{Appearance}} \\
\midrule
\endhead
\midrule
\multicolumn{4}{r}{\small Continued on next page}\\
\endfoot
\bottomrule
\endlastfoot
\rowcolor{TableGroup}
\multicolumn{4}{@{}l@{}}{\textbf{Energy \& Industrial Infrastructure}} \\*
BDAPPV \(\cdot\) PV & photovoltaic panel arrays & photovoltaic panel arrays for converting sunlight into electricity & photovoltaic panel arrays often showing repeated rows of rectangular panels \\
CT Solar \(\cdot\) PV & photovoltaic panel arrays & photovoltaic panel arrays for converting sunlight into electricity & photovoltaic panel arrays often showing repeated rows of rectangular panels \\
Brazil Solar \(\cdot\) PV & ground-mounted photovoltaic panel arrays & ground-mounted photovoltaic panel arrays for converting sunlight into electricity & ground-mounted photovoltaic panel arrays often forming repeated rectangular blocks \\
GloSoFarID \(\cdot\) PV & solar photovoltaic array areas & solar photovoltaic array areas for converting sunlight into electricity & solar photovoltaic array areas often forming repeated rectangular blocks \\
Substations & electrical substations & electrical substations for transforming voltage and switching power circuits & electrical substations often showing rectangular compounds with mottled interiors \\
iSAID \(\cdot\) tanks & storage tanks & storage tanks for storing liquids or other bulk materials & storage tanks often showing circular tops with offset shadows \\
RSAPS-ASD \(\cdot\) tanks & storage tanks & storage tanks for storing liquids or other bulk materials & storage tanks often showing circular tops with offset shadows \\
DLRSD \(\cdot\) tanks & storage tanks & storage tanks for storing liquids or other bulk materials & storage tanks often showing circular tops with offset shadows \\
\rowcolor{TableGroup}
\multicolumn{4}{@{}l@{}}{\textbf{Resource Extraction}} \\*
TPSet \(\cdot\) tailings & mine tailings storage areas & mine tailings storage areas for containing residues from mineral processing & mine tailings storage areas often forming enclosed sediment or water basins \\
LCMA \(\cdot\) excavation & open-pit excavation areas & open-pit excavation areas formed by surface excavation for mineral extraction & open-pit excavation areas often showing bare depressions and stepped slopes \\
Ghana \(\cdot\) ASM & artisanal and small-scale mining areas & artisanal and small-scale mining areas disturbed by mineral extraction & artisanal and small-scale mining areas often showing irregular bare patches \\
Côte d'Ivoire \(\cdot\) ASM & artisanal and small-scale mining areas & artisanal and small-scale mining areas disturbed by mineral extraction & artisanal and small-scale mining areas often showing irregular bare patches \\
\rowcolor{TableGroup}
\multicolumn{4}{@{}l@{}}{\textbf{Waste \& Pollution}} \\*
CWLD \(\cdot\) piles & construction waste piles & construction waste piles formed by discarding construction and demolition materials & construction waste piles often forming irregular heaps with rough textures \\
YREB \(\cdot\) dumping & construction-waste dumping areas & construction-waste dumping areas used for dumping construction and demolition debris & construction-waste dumping areas often showing rubble heaps across disturbed ground \\
Smoke plumes & industrial smoke plumes & industrial smoke plumes formed from visible emissions of industrial processes & industrial smoke plumes often spreading as diffuse elongated wisps \\
\rowcolor{TableGroup}
\multicolumn{4}{@{}l@{}}{\textbf{Agriculture \& Land Management}} \\*
PCG \(\cdot\) plastic & plastic-covered greenhouses & plastic-covered greenhouses for sheltering crops and regulating growing conditions & plastic-covered greenhouses often appearing as rectangular roof clusters \\
PCG \(\cdot\) glass & glass-covered greenhouses & glass-covered greenhouses for sheltering crops and regulating growing conditions & glass-covered greenhouses often appearing as rectangular roof clusters \\
FLAIR \(\cdot\) greenhouses & greenhouses & greenhouses for sheltering crops and regulating growing conditions & greenhouses often showing parallel elongated rectangular roofs \\
FLAIR \(\cdot\) vineyards & vineyards & vineyards cultivated with grapevines for grape production & vineyards often showing repeated narrow parallel planting rows \\
FLAIR \(\cdot\) bare agri. & bare agricultural land & bare agricultural land used for agriculture without current vegetation cover & bare agricultural land often showing smooth soil patches or parallel furrows \\
Aquafarm \(\cdot\) ponds & aquaculture ponds & aquaculture ponds used or formerly used for aquatic farming & aquaculture ponds often showing geometric water or soil basins \\
\rowcolor{TableGroup}
\multicolumn{4}{@{}l@{}}{\textbf{Ecosystems \& Conservation}} \\*
Coast Dauphin \(\cdot\) marsh & marsh vegetation & marsh vegetation growing in regularly or seasonally flooded wetlands & marsh vegetation often forming dense patches along water channels \\
Coast NAIP \(\cdot\) marsh & marsh vegetation & marsh vegetation growing in regularly or seasonally flooded wetlands & marsh vegetation often forming dense patches along water channels \\
FLAIR \(\cdot\) clear-cut & clear-cut forest areas & clear-cut forest areas formed by extensive tree removal during harvesting & clear-cut forest areas often showing open ground with woody remnants \\
\rowcolor{TableGroup}
\multicolumn{4}{@{}l@{}}{\textbf{Disaster Management}} \\*
Sen12Landslides & landslide areas & landslide areas formed by downslope movement of earth material & landslide areas often showing irregular bare scars amid vegetation \\
BurnedAreaUAV & burned ground areas & burned ground areas formed when fire scorches the ground surface & burned ground areas often showing darkened ground and pale ash \\
FloodNet \(\cdot\) buildings & flooded buildings & flooded buildings with floodwater touching at least one side & flooded buildings often showing angular roofs beside smooth water surfaces \\
FloodNet \(\cdot\) roads & flooded roads & flooded roads with travel surfaces covered by floodwater & flooded roads often appearing as smooth bands connecting exposed road sections \\
RescueNet \(\cdot\) destroyed & totally destroyed buildings & totally destroyed buildings with at least two major structural components collapsed & totally destroyed buildings often showing rubble textures and fragmented rectangular footprints \\
RescueNet \(\cdot\) blocked & blocked road segments & blocked road segments with obstructions preventing normal traffic passage & blocked road segments often showing road surfaces obscured by debris or water \\
\end{longtable}
\endgroup

The state/attribute comparison pairs Base and +State requests on five tasks: flooded buildings (32 image--task pairs), flooded roads (33), blocked roads (87), totally destroyed buildings (30) and bare agricultural land (200). Base covers the broad category; +State selects the requested state or attribute. We measure coverage on the same target pixels and on other-state pixels, which belong to Base but not the qualified request.

FloodNet Base building/road masks use IDs $1\cup2$ and $3\cup4$; RescueNet Base road/building masks use IDs $7\cup8$ and $2\cup3\cup4\cup5$. The corresponding +State IDs are 1, 3, 8 and 5. For agriculture, Base (``agricultural land'') uses FLAIR IDs $9\cup11\cup12$ (184 positive/16 negative queries), and +State (``bare agricultural land'') uses ID 12 (175 positive/25 negative queries). Both use the same 200 images from 75 ROIs and ten department--year groups; target pixels have ID 12 and other-state pixels IDs $9\cup11$.

For a fixed model and request, let $\widehat Y_{ti}(p)\in\{0,1\}$ be the prediction and $R_{ti}\subseteq\Omega_{ti}$ the fixed target or other-state region in image--task pair $i$. Task-level coverage is
\begin{equation}
\operatorname{Coverage}_t(R)=\frac{\sum_i\sum_{p\in R_{ti}}\widehat Y_{ti}(p)}{\sum_i|R_{ti}|}.
\label{eq:region-coverage}
\end{equation}

Table~\ref{tab:state-region-details} reports each request's IoU against its own reference mask and both coverage measures on common target/other-state regions. Coverage is computed for each model and request before averaging the 30 models; the disaster mean weights only the four disaster tasks equally. The 87 agricultural images containing both regions show target coverage increasing from 78.08\% to 83.59\% and other-state coverage decreasing from 82.15\% to 72.91\%.

\par\addvspace{6pt}
\begingroup
\small
\setlength{\tabcolsep}{2pt}
\renewcommand{\arraystretch}{1.2}
\noindent\begin{minipage}{\linewidth}
\captionsetup{hypcap=false,skip=8pt}
\captionof{table}{Request-specific overlap and fixed-region coverage. Scores (\%) average 30 models on five tasks/382 image--task pairs. IoU uses each request's own GT; coverage uses fixed target and other-state regions. Base includes both regions; the disaster mean uses only the four disaster tasks.}\label{tab:state-region-details}
\setlength{\TableColumnWidth}{\dimexpr(\linewidth-40mm-16\tabcolsep-3\lightrulewidth-1.8pt)/8\relax}
\begin{tabular}{@{}>{\raggedright\arraybackslash}p{40mm}*{3}{*{2}{w{c}{\TableColumnWidth}}!{\TableColumnSeparator}}*{2}{w{c}{\TableColumnWidth}}@{}}
\toprule
\TableHeaderRow
\TableHead[l]{Task} &
\multicolumn{2}{c!{\TableColumnSeparator}}{\TableHeadGroup{*{2}{w{c}{\TableColumnWidth}}}{2}{P/N}{\TableHead{Base} & \TableHead{+State}}} &
\multicolumn{2}{c!{\TableColumnSeparator}}{\TableHeadGroup{*{2}{w{c}{\TableColumnWidth}}}{2}{IoU (\%) $\uparrow$}{\TableHead{Base} & \TableHead{+State}}} &
\multicolumn{2}{c!{\TableColumnSeparator}}{\TableHeadGroup{*{2}{w{c}{\TableColumnWidth}}}{2}{\shortstack{Target\\coverage (\%)}}{\TableHead{Base} & \TableHead{+State $\uparrow$}}} &
\multicolumn{2}{c@{}}{\TableHeadGroup{*{2}{w{c}{\TableColumnWidth}}}{2}{\shortstack{Other-state\\coverage (\%)}}{\TableHead{Base} & \TableHead{+State $\downarrow$}}} \\
\midrule
Flooded buildings & 29/3 & 27/5 & \score{50.41} & \score{26.02} & \score{83.95} & \score{60.64} & \score{81.02} & \score{42.53} \\[2pt]
Flooded roads & 26/7 & 24/9 & \score{20.30} & \score{30.97} & \score{36.39} & \score{72.49} & \score{47.11} & \score{45.74} \\[2pt]
Blocked roads & 84/3 & 74/13 & \score{39.11} & \score{16.73} & \score{41.13} & \score{32.21} & \score{61.04} & \score{48.41} \\[2pt]
Totally destroyed buildings & 28/2 & 26/4 & \score{34.71} & \score{31.92} & \score{37.18} & \score{68.32} & \score{73.63} & \score{64.54} \\[2pt]
Bare agricultural land & 184/16 & 175/25 & \score{54.56} & \score{47.68} & \score{76.57} & \score{83.14} & \score{81.27} & \score{72.62} \\[2pt]
\rowcolor{TableGroup}
Disaster mean & \textemdash & \textemdash & \score{36.13} & \score{26.41} & \score{49.66} & \score{58.42} & \score{65.70} & \score{50.31} \\[2pt]
\bottomrule
\end{tabular}
\end{minipage}
\endgroup

\subsection{Internal-Response Analysis}
\label{sec:app-c-failed}

Each of the eight models in Table~\ref{tab:native-response-raw} is evaluated on 6,100 positive queries; its failure set consists of queries with actual mask IoU below 0.5. SkySense-O's failures cover 29 tasks, the other seven cover 30, and all cover six domains. Pre-agg. is the image--text score before spatial aggregation, and Final is the score used for mask prediction. Target share gives constant-score AP. AP and ROC-AUC are computed per failed query and averaged within tasks and equally across supported domains. ROC-AUC counts the probability of a target pixel scoring above a background pixel, with ties worth one half, and uses queries with both valid classes (18 foreground-only model--query cases are excluded).

\textbf{Score formats.} Dense models supply continuous Final scores; Sa2VA-4B and X2SAM-4B supply foreground-vote fractions across overlapping window masks, with binary single-window scores and a strict vote-fraction cutoff above 0.5. The response-chain AP in Figure~\ref{fig:dense-response} uses the original image--text scores and final continuous outputs over the complete valid source image.

\par\addvspace{6pt}
\noindent\begin{minipage}{\linewidth}
\captionsetup{type=table,hypcap=false,skip=8pt}
\centering
\begingroup
\small
\setlength{\tabcolsep}{2.5pt}
\renewcommand{\arraystretch}{1.16}
\caption{Response ranking on failed segmentations (mask IoU < 0.5). Scores (\%) use each model's own failure set among 6,100 positive queries. Baseline AP is the target-pixel percentage (all pixels tied); --- denotes inapplicable matching.}
\label{tab:native-response-raw}
\begin{tabularx}{\linewidth}{@{}>{\raggedright\arraybackslash}Xr!{\TableColumnSeparator}*{3}{w{c}{14mm}}!{\TableColumnSeparator}w{c}{26mm}@{}}
\toprule
\TableHeaderRow
\multicolumn{1}{@{}l}{\TableHead[l]{Model}} & \multicolumn{1}{c!{\TableColumnSeparator}}{\TableHead{Failed masks}} &
\multicolumn{3}{c!{\TableColumnSeparator}}{\TableHeadGroup{*{2}{w{c}{14mm}}w{c}{14mm}}{3}{AP (\%)}{\TableHead{Baseline} & \TableHead{Pre-agg. $\uparrow$} & \TableHead{Final $\uparrow$}}} & \TableHead{Final\\ROC-AUC (\%) $\uparrow$} \\
\midrule
\rowcolor{TableGroup}
\multicolumn{6}{@{}l@{}}{\textbf{Dense models}} \\*
SkySense-O~\cite{zhu2025skysenseo} & 4,747 & \score{16.45} & \score{43.34} & \score{49.53} & \score{79.03} \\
Pi-Seg-L~\cite{li2026realistic} & 4,972 & \score{18.61} & \score{45.97} & \score{41.66} & \score{72.91} \\
CAT-Seg-L~\cite{cho2024catseg} & 5,125 & \score{18.02} & \score{44.72} & \score{43.87} & \score{73.64} \\
SegEarth-OV2~\cite{li2025annotationfree} & 5,385 & \score{19.74} & \score{37.54} & \score{39.07} & \score{71.34} \\
SED-L~\cite{xie2024sed} & 5,347 & \score{17.09} & \score{36.96} & \score{40.18} & \score{73.95} \\
RSKT-Seg-L~\cite{li2026exploringefficient} & 5,468 & \score{16.71} & \score{46.14} & \score{23.77} & \score{57.73} \\
\rowcolor{TableGroup}
\multicolumn{6}{@{}l@{}}{\textbf{Multimodal language models}} \\*
Sa2VA-4B~\cite{yuan2026sa2va} & 3,826 & \score{15.82} & --- & \score{26.73} & \score{62.76} \\
X2SAM-4B~\cite{wang2026x2sam} & 4,633 & \score{16.38} & --- & \score{25.16} & \score{62.40} \\
\bottomrule
\end{tabularx}
\endgroup
\end{minipage}\par\medskip

\begin{figure}[p]
\centering
\includegraphics[width=\linewidth]{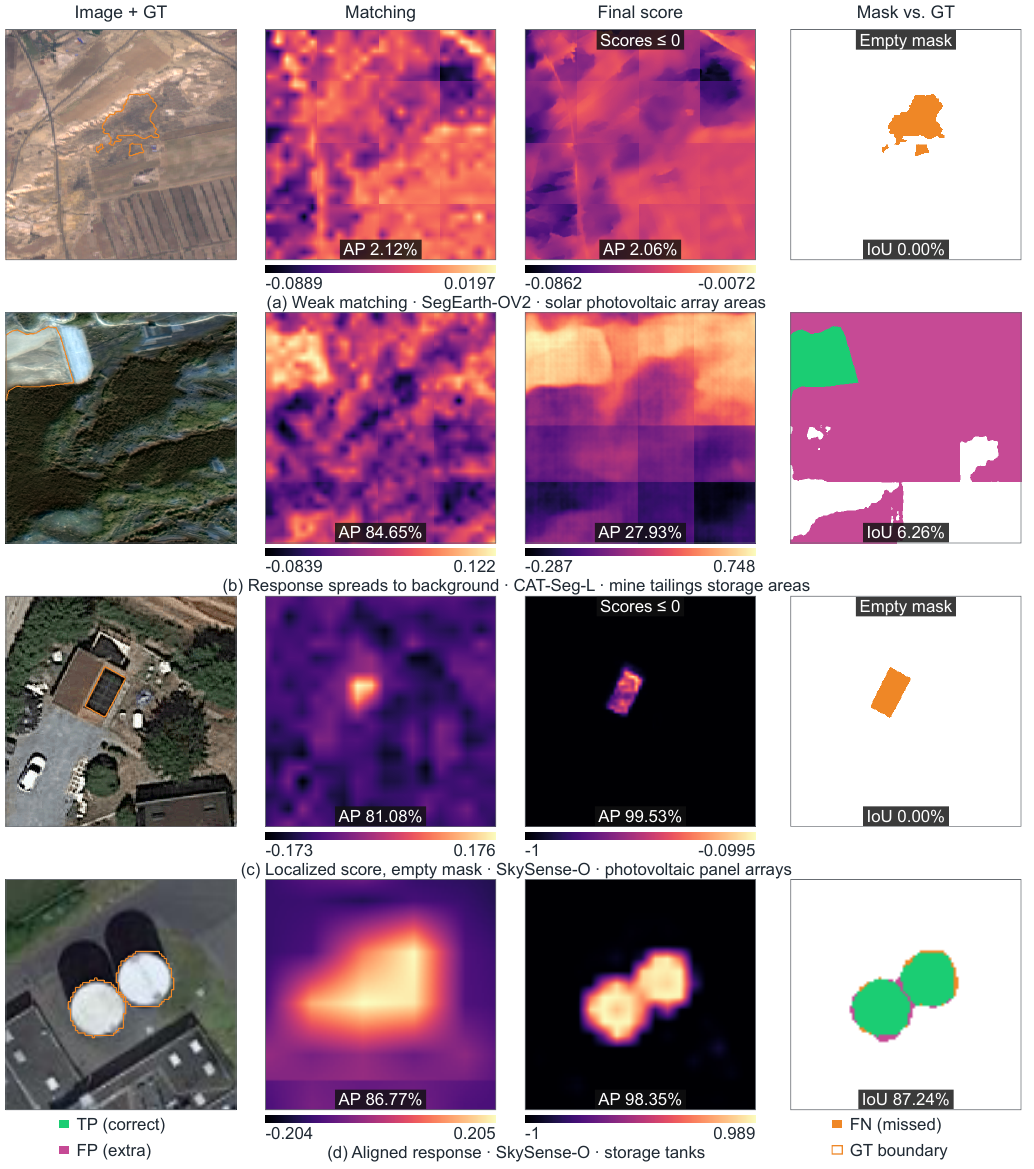}
\caption{Response-chain patterns in scientific target selection. Each stage uses its own heatmap scale; Final shows target-minus-background scores. AP and mask IoU use complete valid source images. The four rows show weak matching, background spread, a localized response with an empty mask, and successful alignment.}
\label{fig:qualitative-responses}
\end{figure}

Figure~\ref{fig:qualitative-responses} separates weak initial matching from errors in mask formation. Tailings responses spread into background; strong Final ranking still yields an empty photovoltaic mask, while the low-contrast array and storage tanks provide weak-matching and successful-selection counterparts.

\clearpage
\section{Few-Shot Adaptation and SciAdapt}
\label{sec:app-d}

\subsection{SciAdapt Formulation and Implementation}
\label{sec:app-formulation}
\label{sec:app-d2}
\label{sec:statistical-adaptation}

\noindent\begin{minipage}{\linewidth}
\centering
\captionsetup{type=figure,hypcap=false}
\centering
\includegraphics[width=\linewidth]{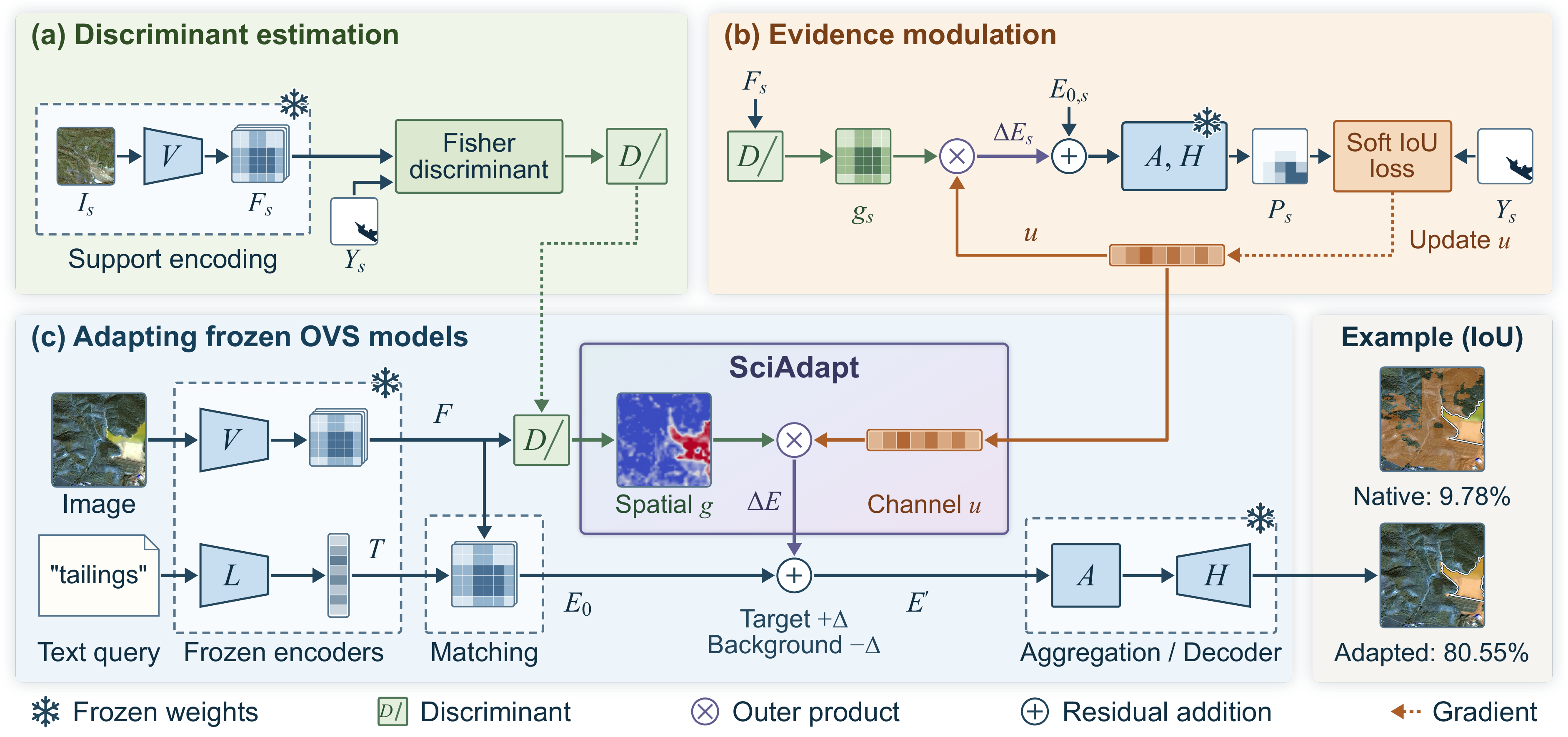}
\caption{SciAdapt for frozen OVS models. Annotated supports estimate the discriminant $D$ and fit the channel modulator $u$. Each query reuses $D$ and $u$, computes spatial scores $g=D(F)$ from its own visual features $F$, and modulates correlation embeddings before aggregation and decoding.}
\label{fig:sciadapt}
\end{minipage}\par\medskip

\textbf{Native inference.} Cost-volume OVS methods turn dense image--text matches into target regions through four stages. Table~\ref{tab:native-adaptation-interfaces} summarizes model-specific feature sources and visual guidance.

\emph{Encoding.} Frozen image/text encoders $V,L$ map an image $I$ and the background/target requests $Q$ to channel-normalized features:
\begin{equation}
F=V(I),\qquad T=L(Q),\qquad
\|F_b(p)\|_2=\|T_{bcm}\|_2=1.
\label{eq:native-encoding}
\end{equation}
Here $b$ indexes native processing branches, $m$ indexes prompt templates, and $c=0,1$ denotes background and target, respectively.

\emph{Dense matching and correlation embedding.} Local image--text similarities form a cost volume, which is embedded as $E_0$ for aggregation:
\begin{equation}
\begin{aligned}
C_{0,bmc}(p)&=\langle F_b(p),T_{bcm}\rangle,\qquad E_0=\operatorname{Embed}(C_0),\\
\bar C_{0,bc}(p)&=\frac{1}{M}\sum_{m=1}^{M}C_{0,bmc}(p),\qquad
m_{\mathrm{Match}}=[\mathcal R_{\mathrm{match}}(\bar C_0)]_1-[\mathcal R_{\mathrm{match}}(\bar C_0)]_0.
\end{aligned}
\label{eq:native-matching}
\end{equation}
Matching reads the template-averaged raw scores; the linear operator $\mathcal R_{\mathrm{match}}$ restores them to source coordinates and combines native branches and overlapping windows.

\emph{Cost aggregation.} Spatial/class aggregation organizes local matches using regional context:
\begin{equation}
E_A=A(E_0).
\label{eq:native-aggregation}
\end{equation}
Original visual/text guidance is retained in $A,H$ and omitted from the notation.

\emph{Decoding and region prediction.} Decoder $H$ and native output processing $\mathcal R_{\mathrm{out}}$ produce the two-channel scores, Final margin and binary mask:
\begin{equation}
Z=H(E_A),\quad S=\mathcal R_{\mathrm{out}}(Z),\quad
m_{\mathrm{Final}}=S_1-S_0,\quad
\widehat Y(p)=\mathbf 1[S_1(p)>S_0(p)].
\label{eq:native-decoding}
\end{equation}
$\mathcal R_{\mathrm{out}}$ preserves each model's order of upsampling, sigmoid, branch/window fusion and source-grid restoration.

\begingroup
\small
\setlength{\tabcolsep}{4pt}
\renewcommand{\arraystretch}{1.12}
\noindent\begin{minipage}{\linewidth}
\captionsetup{hypcap=false,skip=8pt}
\captionof{table}{Matching features and visual guidance in the evaluated cost-volume models. Each uses a $7\times7$ convolution for correlation embedding.}
\label{tab:native-adaptation-interfaces}
\noindent\begin{tabularx}{\linewidth}{@{}>{\raggedright\arraybackslash}p{32mm}*{2}{>{\raggedright\arraybackslash}X}@{}}
\toprule
\TableHeaderRow
\TableHead[l]{Base model} & \TableHead{Matching features $F$} & \TableHead{Native visual guidance} \\
\midrule
Pi-Seg-L~\cite{li2026realistic} & CLIP ViT-L/14 dense features (768-D) & Final-grid and intermediate ViT features \\
SkySense-O~\cite{zhu2025skysenseo} & Projected final-stage SwinV2-Huge features (1024-D) & Hierarchical Swin feature maps \\
CAT-Seg-L~\cite{cho2024catseg} & CLIP ViT-L/14 dense features (768-D) & Final-grid and intermediate ViT features \\
\bottomrule
\end{tabularx}
\end{minipage}
\endgroup\par\smallskip

\textbf{Support-derived discriminant.} SciAdapt estimates a fixed target--background discriminant $D$ from annotated supports (Figure~\ref{fig:sciadapt}). We normalize support features $F_s$ on the model's feature grid and reconstruct source-pixel features $f_i$ using the original image coordinates and overlap averaging. Statistics include observed pixels within the valid support annotations, counting each source pixel once. For class $c$, let $\mathcal S_c$ contain the support patches with that class and $\Omega_{j,c}$ its observed pixels in patch $j$:

\begin{equation}
\mu_c=\frac{1}{|\mathcal S_c|}\sum_{j\in\mathcal S_c}\frac{1}{|\Omega_{j,c}|}\sum_{i\in\Omega_{j,c}}f_i,
\qquad
M_c=\frac{1}{|\mathcal S_c|}\sum_{j\in\mathcal S_c}\frac{1}{|\Omega_{j,c}|}\sum_{i\in\Omega_{j,c}}f_i f_i^\top.
\label{eq:support-prototypes}
\end{equation}

With feature dimension $d$, shared covariance and shrinkage are

\begin{equation}
\Sigma=\tfrac12\sum_{c=0}^1(M_c-\mu_c\mu_c^\top),\qquad
\lambda=\max(\operatorname{tr}(\Sigma)/d,10^{-6}),\qquad
\widehat\Sigma=\tfrac12\Sigma+\tfrac12\lambda I.
\label{eq:support-covariance}
\end{equation}

The regularized Fisher direction maximizes $(v^\top\delta)^2/(v^\top\widehat\Sigma v)$, with $\delta=\mu_1-\mu_0$ \cite{fisher1936use,friedman1989regularized}. Equal target/background priors give the midpoint bias of the shared-covariance Gaussian discriminant \cite{wang2024hard}:

\begin{equation}
\begin{aligned}
w&=\widehat\Sigma^{-1}(\mu_1-\mu_0), & b&=-\tfrac12(\mu_1+\mu_0)^\top w,\\
D(X)&=\frac{w^\top X+b}{r}, & g_s&=D(F_s),\quad g=D(F).
\end{aligned}
\label{eq:criterion}
\end{equation}

Here $r=\max(\operatorname{RMS}_{\mathrm{support}}(w^\top f_i+b),10^{-6})$, with equal patch weights and equal observed-pixel weights within each patch. This RMS uses the uncentered scores; positive $g$ favors the target.

\textbf{Pre-aggregation modulation.} SciAdapt guides region formation by modifying the correlation embeddings before spatial aggregation. These embeddings have shape $E_0\in\mathbb R^{B\times d_E\times2\times H\times W}$, where $B$ indexes the released model's processed image variants and $d_E=128$ for the evaluated base models. Query-specific spatial scores $g=D(F)\in\mathbb R^{B\times H\times W}$ use the query's own visual features and grid. A learned channel vector $u\in\mathbb R^{d_E}$ is shared across locations and shifts the target/background embeddings in opposite directions:

\begin{equation}
\begin{aligned}
\Delta E_c(p)&=\frac{s_c}{2}\,\sigma_E\,u\,g(p),\\
E'_c(p)&=E_{0,c}(p)+\Delta E_c(p),\\
s_1&=+1,\qquad s_0=-1.
\end{aligned}
\label{eq:injection}
\end{equation}

The fixed scale $\sigma_E$ is the RMS of support $E_0$: mean squared entries are computed within each patch over its windows, image variants, classes, channels and grid, then averaged equally across the five patches and square-rooted, with lower bound $10^{-6}$. The frozen $H\circ A$ processes $E'$.

\textbf{Support optimization and query reuse.} Only zero-initialized $u$ is fitted. Reconstructed two-channel support scores are divided by their channel sum to obtain probabilities $P_s$. With support probabilities $p_i(u)$ and binary labels $y_i$, the objective pools valid pixels from all five patches, counting overlap once:

\begin{equation}
\mathcal L(u)=1-\frac{\sum_i p_i(u)y_i}{\max\!\left(\sum_i[p_i(u)+y_i-p_i(u)y_i],10^{-12}\right)}+0.01\,\operatorname{mean}(u^2).
\label{eq:support-objective}
\end{equation}

We retain the final $u$ after 100 Adam updates at learning rate 0.01; each update uses all selected support patches. The discriminant, scales and pretrained encoders, aggregation and decoder remain fixed. Queries reuse the fitted $D$ and $u$ and follow the model's original score-to-mask decision.

\subsection{Comparison Methods and Recipes}
\label{sec:app-comparisons}
\label{sec:app-d3}

Table~\ref{tab:comparison-recipes} summarizes the matched-feature adaptation recipes.

\par\addvspace{6pt}
\begingroup
\small
\setlength{\tabcolsep}{4pt}
\renewcommand{\arraystretch}{1.22}
\noindent\begin{minipage}{\linewidth}
\captionsetup{hypcap=false,skip=8pt}
\captionof{table}{Matched-feature adaptation recipes.}\label{tab:comparison-recipes}
\begin{tabularx}{\linewidth}{@{}>{\raggedright\arraybackslash}p{25mm}>{\raggedright\arraybackslash}p{47mm}>{\raggedright\arraybackslash}X@{}}
\toprule
\TableHeaderRow
\multicolumn{1}{@{}l}{\textbf{Method}} & \multicolumn{1}{c}{\textbf{Adapted object}} & \multicolumn{1}{c@{}}{\textbf{Estimation or optimization}} \\
\midrule
CLIP-Adapter \cite{gao2024clipadapter} & Two-layer bottleneck before matching and aggregation & Reduction 4; residual weight 0.2; 200 SGD updates at $10^{-5}$ \\
GDA \cite{wang2024hard} & Shared-covariance classifier with native text-score fusion & Authors' class-mean and precision estimators; equal priors with class bias; support-source-image leave-one-out fusion \\
CLAP \cite{silvarodriguez2024closer} & Text-initialized class prototypes & Support cross-entropy and prototype constraint; 300 SGD epochs at 0.1 \\
TFM\textsuperscript{2} \cite{zhuo2025tfm2} & Support cache and selected feature channels & Channel fraction 0.5; $\lambda_1=0.7$, $\lambda_2=0.1$; equal fusion with Native \\
ProKeR \cite{bendou2025proker} & Kernel residual over support features & Closed-form solve; kernel scale 1.5 and regularization 0.05 \\
RnS \cite{aravanis2026retrieve} & Retrieved-support linear classifier per query window & Four nearest neighbors; 700 AdamW updates at 0.002, weight decay $5\times10^{-4}$ \\
\bottomrule
\end{tabularx}
\end{minipage}
\endgroup

CLIP-Adapter uses SGD momentum 0.9 and weight decay $5\times10^{-4}$. CLAP uses momentum 0.9, batches of 256, and one warm-up epoch at $10^{-5}$. Both use cosine learning-rate schedules. RnS retrieves and classifies in the base model's native feature space.

GDA pools one normalized feature per support window and present target/background class. Its logits are $100f^\top t_c+\alpha(f^\top w_c+b_c)$. We select $\alpha\in\{10^{-4},10^{-3},10^{-2},10^{-1},1,10,100\}$ by support-source-image leave-one-out: all windows of one image share a fold, and held-out feature-entry accuracy is averaged equally across valid folds. The final estimate uses all support patches; when no valid source-image leave-one-out fold is available, $\alpha=0.1$.

\textbf{Sa2VA head tuning.} We adapt Sa2VA-4B's text-to-mask projection and SAM2 mask decoder, freezing the remaining network. A single-[SEG]-token decoding path produces one target mask per query. Leave-one-support-out validation on the five patches selects between learning rates $4\times10^{-5}$ and $2\times10^{-4}$ and stopping checkpoints, including zero updates. The selected setting is fitted on all five support patches for each pool permutation and reused for queries.

\subsection{Adaptation Results, Ablations, and Visual Analysis}
\label{sec:app-adaptation-results}
\label{sec:app-d4}
\label{sec:app-d5}
\label{sec:app-d6}
\label{sec:app-d7}

\begin{figure}[!tp]
\centering
\includegraphics[width=\linewidth]{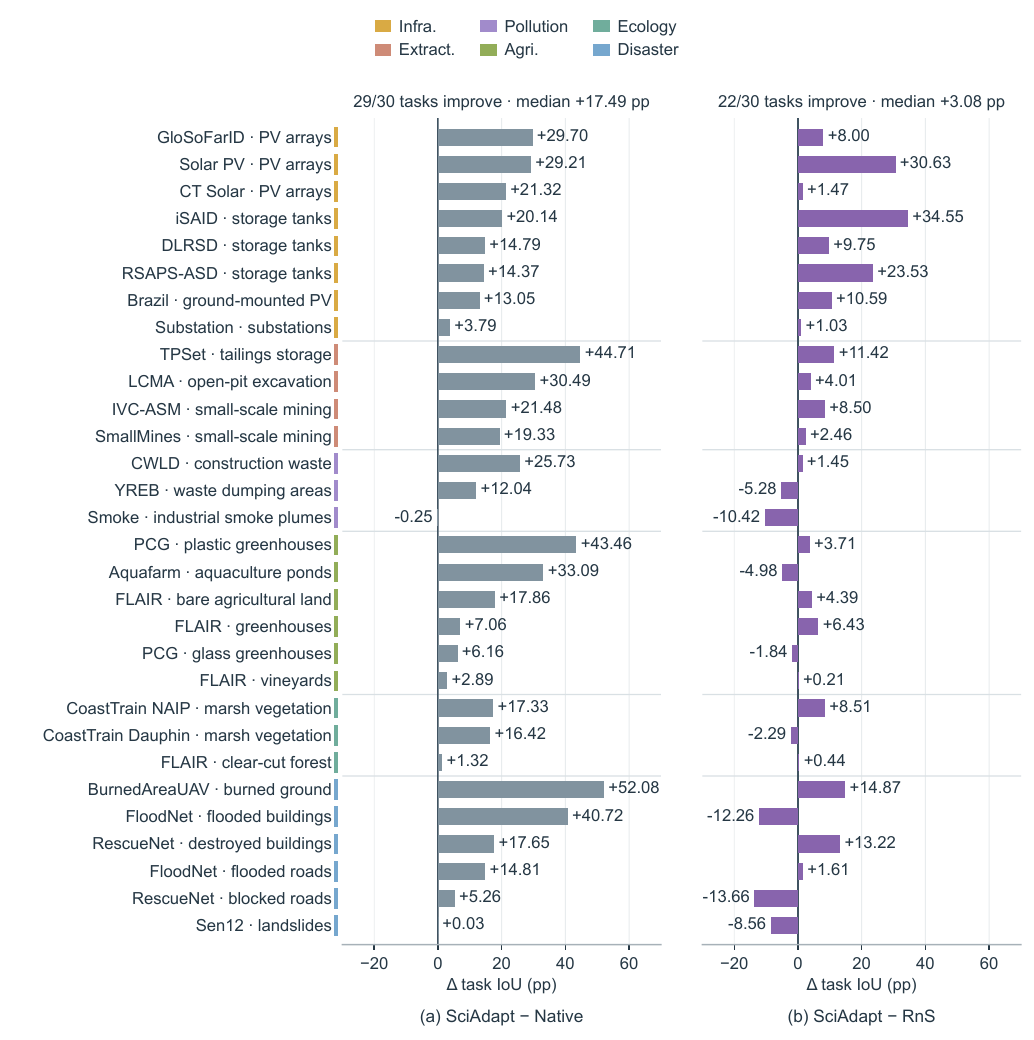}
\caption{Task-wise SciAdapt gains over Native and RnS. Each score averages three base models and three orderings of the same five support patches before taking the method difference. Tasks are grouped by application domain and ordered by gain over Native within each domain; bars retain both positive and negative differences.}
\label{fig:sciadapt-task-gains}
\label{fig:adaptation-domains}
\end{figure}

\textbf{Task-wise gains and selection quality.} Figure~\ref{fig:sciadapt-task-gains} reports task-wise changes after averaging the three base models and three orderings of each fixed five-patch pool. SciAdapt improves over Native on 29/30 tasks and over RnS on 22/30, with median gains of 17.49 and 3.08 percentage points. This complements the domain-balanced main scores with the distribution of gains over individual scientific targets.

\begin{table}[!htbp]
\centering
\par\addvspace{6pt}
\begingroup
\small
\setlength{\tabcolsep}{3pt}
\renewcommand{\arraystretch}{1.2}
\noindent\begin{minipage}{\linewidth}
\captionsetup{hypcap=false,skip=8pt}
\captionof{table}{Few-shot segmentation quality (\%) across the three base models and their mean. AP, Query-IoU+ and S@50 average positive queries within tasks; precision and recall pool positive pixels, with precision averaged over defined tasks within each base. Negative FPR uses 22 tasks/972 queries.}\label{tab:fewshot-details}
\setlength{\TableColumnWidth}{\dimexpr(\linewidth-30mm-14\tabcolsep-3\lightrulewidth-1.8pt)/7\relax}
\begin{tabular}{@{}>{\raggedright\arraybackslash}p{30mm}!{\TableColumnSeparator}w{c}{\TableColumnWidth}!{\TableColumnSeparator}*{5}{w{c}{\TableColumnWidth}}!{\TableColumnSeparator}w{c}{\TableColumnWidth}@{}}
\toprule
\TableHeaderRow
\TableHead[l]{Method} & \TableHead{mIoU $\uparrow$} & \TableHead{AP $\uparrow$} & \TableHead{Query-IoU+ $\uparrow$} & \TableHead{S@50 $\uparrow$} & \TableHead{Precision $\uparrow$} & \TableHead{Recall $\uparrow$} & \TableHead{N FPR $\downarrow$} \\
\midrule
\rowcolor{TableGroup}
\multicolumn{8}{@{}l@{}}{\textbf{(a) Pi-Seg-L~\cite{li2026realistic}}} \\*
Native (0-shot) & \score{26.48} & \score{49.20} & \score{27.84} & \score{23.07} & \score{36.29} & \score{75.30} & \score{24.29} \\
CLIP-Adapter~\cite{gao2024clipadapter} & \score{26.41} & \score{49.26} & \score{27.82} & \score{23.00} & \score{36.19} & \score{75.49} & \score{24.41} \\
GDA~\cite{wang2024hard} & \score{40.94} & \score{64.83} & \score{41.26} & \score{39.31} & \score{49.62} & \TableBestScore{\score{82.99}} & \score{14.91} \\
CLAP~\cite{silvarodriguez2024closer} & \score{38.83} & \TableSecondScore{\score{66.03}} & \score{36.44} & \score{33.64} & \TableBestScore{\score{73.69}} & \score{46.77} & \TableBestScore{\score{3.97}} \\
TFM\textsuperscript{2}~\cite{zhuo2025tfm2} & \score{38.38} & \score{60.99} & \score{38.91} & \score{37.55} & \score{48.10} & \TableSecondScore{\score{78.74}} & \score{16.99} \\
ProKeR~\cite{bendou2025proker} & \score{32.70} & \score{59.26} & \score{32.99} & \score{26.67} & \score{42.45} & \score{76.65} & \score{17.02} \\
RnS~\cite{aravanis2026retrieve} & \TableSecondScore{\score{43.39}} & \score{63.28} & \TableSecondScore{\score{43.46}} & \TableSecondScore{\score{43.62}} & \score{54.29} & \score{77.72} & \score{13.25} \\
\rowcolor{MethodTint}
SciAdapt & \TableBestScore{\score{45.17}} & \TableBestScore{\score{68.39}} & \TableBestScore{\score{43.88}} & \TableBestScore{\score{44.54}} & \TableSecondScore{\score{64.17}} & \score{68.51} & \TableSecondScore{\score{5.30}} \\
\addlinespace[3pt]
\rowcolor{TableGroup}
\multicolumn{8}{@{}l@{}}{\textbf{(b) SkySense-O~\cite{zhu2025skysenseo}}} \\*
Native (0-shot) & \score{30.56} & \score{60.36} & \score{27.79} & \score{27.94} & \score{63.45} & \score{46.79} & \TableSecondScore{\score{4.30}} \\
CLIP-Adapter~\cite{gao2024clipadapter} & \score{30.67} & \score{60.38} & \score{27.96} & \score{28.43} & \score{62.97} & \score{47.26} & \score{4.40} \\
GDA~\cite{wang2024hard} & \score{42.45} & \TableSecondScore{\score{65.24}} & \score{41.07} & \score{40.59} & \score{55.14} & \TableBestScore{\score{76.47}} & \score{9.34} \\
CLAP~\cite{silvarodriguez2024closer} & \score{34.81} & \score{59.77} & \score{33.55} & \score{31.28} & \TableSecondScore{\score{67.59}} & \score{44.72} & \score{4.69} \\
TFM\textsuperscript{2}~\cite{zhuo2025tfm2} & \score{41.78} & \score{63.34} & \score{40.33} & \score{39.55} & \score{61.36} & \score{62.97} & \score{4.80} \\
ProKeR~\cite{bendou2025proker} & \score{37.78} & \score{60.16} & \score{35.96} & \score{32.86} & \score{56.85} & \score{58.76} & \score{4.60} \\
RnS~\cite{aravanis2026retrieve} & \TableSecondScore{\score{42.81}} & \score{64.11} & \TableSecondScore{\score{42.49}} & \TableSecondScore{\score{43.06}} & \score{55.69} & \TableSecondScore{\score{74.58}} & \score{10.29} \\
\rowcolor{MethodTint}
SciAdapt & \TableBestScore{\score{48.25}} & \TableBestScore{\score{72.54}} & \TableBestScore{\score{46.48}} & \TableBestScore{\score{51.82}} & \TableBestScore{\score{77.58}} & \score{64.23} & \TableBestScore{\score{3.04}} \\
\addlinespace[3pt]
\rowcolor{TableGroup}
\multicolumn{8}{@{}l@{}}{\textbf{(c) CAT-Seg-L~\cite{cho2024catseg}}} \\*
Native (0-shot) & \score{24.29} & \score{49.69} & \score{24.85} & \score{18.63} & \score{35.05} & \score{72.83} & \score{23.41} \\
CLIP-Adapter~\cite{gao2024clipadapter} & \score{24.31} & \score{49.72} & \score{24.79} & \score{18.52} & \score{35.10} & \score{72.45} & \score{22.72} \\
GDA~\cite{wang2024hard} & \score{35.31} & \score{62.43} & \score{35.78} & \score{34.63} & \score{47.68} & \TableBestScore{\score{77.33}} & \score{15.99} \\
CLAP~\cite{silvarodriguez2024closer} & \score{37.09} & \TableSecondScore{\score{64.56}} & \score{34.55} & \score{30.42} & \TableBestScore{\score{75.83}} & \score{45.36} & \TableBestScore{\score{4.45}} \\
TFM\textsuperscript{2}~\cite{zhuo2025tfm2} & \score{35.82} & \score{60.81} & \score{36.67} & \score{32.29} & \score{47.75} & \TableSecondScore{\score{75.86}} & \score{19.38} \\
ProKeR~\cite{bendou2025proker} & \score{32.23} & \score{59.29} & \score{32.52} & \score{31.73} & \score{44.99} & \score{74.54} & \score{15.65} \\
RnS~\cite{aravanis2026retrieve} & \TableSecondScore{\score{41.20}} & \score{62.67} & \TableSecondScore{\score{41.52}} & \TableSecondScore{\score{39.33}} & \score{54.55} & \score{73.71} & \score{14.53} \\
\rowcolor{MethodTint}
SciAdapt & \TableBestScore{\score{43.74}} & \TableBestScore{\score{69.67}} & \TableBestScore{\score{42.46}} & \TableBestScore{\score{44.67}} & \TableSecondScore{\score{69.71}} & \score{63.99} & \TableSecondScore{\score{6.72}} \\
\addlinespace[3pt]
\rowcolor{TableGroup}
\multicolumn{8}{@{}l@{}}{\textbf{(d) Mean}} \\*
Native (0-shot) & \score{27.11} & \score{53.08} & \score{26.83} & \score{23.21} & \score{44.93} & \score{64.97} & \score{17.34} \\
CLIP-Adapter~\cite{gao2024clipadapter} & \score{27.13} & \score{53.12} & \score{26.86} & \score{23.32} & \score{44.76} & \score{65.07} & \score{17.17} \\
GDA~\cite{wang2024hard} & \score{39.56} & \TableSecondScore{\score{64.17}} & \score{39.37} & \score{38.18} & \score{50.81} & \TableBestScore{\score{78.93}} & \score{13.41} \\
CLAP~\cite{silvarodriguez2024closer} & \score{36.91} & \score{63.45} & \score{34.85} & \score{31.78} & \TableBestScore{\score{72.37}} & \score{45.61} & \TableBestScore{\score{4.37}} \\
TFM\textsuperscript{2}~\cite{zhuo2025tfm2} & \score{38.66} & \score{61.71} & \score{38.63} & \score{36.46} & \score{52.40} & \score{72.52} & \score{13.72} \\
ProKeR~\cite{bendou2025proker} & \score{34.24} & \score{59.57} & \score{33.82} & \score{30.42} & \score{48.10} & \score{69.98} & \score{12.42} \\
RnS~\cite{aravanis2026retrieve} & \TableSecondScore{\score{42.47}} & \score{63.35} & \TableSecondScore{\score{42.49}} & \TableSecondScore{\score{42.00}} & \score{54.84} & \TableSecondScore{\score{75.34}} & \score{12.69} \\
\rowcolor{MethodTint}
SciAdapt & \TableBestScore{\score{45.72}} & \TableBestScore{\score{70.20}} & \TableBestScore{\score{44.27}} & \TableBestScore{\score{47.01}} & \TableSecondScore{\score{70.49}} & \score{65.58} & \TableSecondScore{\score{5.02}} \\
\bottomrule
\end{tabular}
\end{minipage}
\endgroup

\end{table}

In Table~\ref{tab:fewshot-details}(a)--(c), SciAdapt achieves the highest mIoU, AP, Query-IoU+ and S@50 on each base model. The three-base mean in panel (d) reaches 70.20\% AP, 44.27\% Query-IoU+ and 47.01\% S@50, maintaining target recall (65.58\% versus 64.97\% for Native) while increasing precision from 44.93\% to 70.49\% and reducing negative FPR from 17.34\% to 5.02\%. GDA and RnS pair high recall with precision of 50.81\%/54.84\% and FPR of 13.41\%/12.69\%; CLAP pairs 4.37\% FPR with 45.61\% recall. These results show different balances between recovering target pixels and including unrelated regions.

\textbf{Selectivity and mask formation.} The variants follow Table~\ref{tab:fewshot}(b). Pre injects before the first spatial aggregation; Post injects after $A$ and before $H$, using $\sigma_A=\operatorname{RMS}_{\mathrm{support}}(A(E_0))$ with the same patch weighting and $10^{-6}$ lower bound. Learned variants use the optimization in Appendix~\ref{sec:app-formulation}.

Recall-matched selectivity (BG@R80) uses the valid target and background pixel sets $T_i$ and $B_i$ of positive query $i$. For score map $S_i$, we select the highest GT-defined threshold $\tau_i^{80}$ reaching at least 80\% target recall and include all tied scores, giving $M_i^{80}=\{p\in\Omega_i:S_i(p)\geq\tau_i^{80}\}$. Then
\begin{equation}
\operatorname{BG@R80}_i=\frac{|M_i^{80}\cap B_i|}{|B_i|},
\qquad
\operatorname{Recall}^{80}_i=\frac{|M_i^{80}\cap T_i|}{|T_i|}\geq0.8.
\label{eq:bg-at-r80}
\end{equation}
These ratios follow the task/domain macro average: actual recall uses positive queries, while BG@R80 uses positive queries containing valid background pixels. The evaluation framework covers 30 tasks/6,100 positive queries, with actual mean recall of 80.05\%. Pre and Post reduce background coverage to 15.69\% and 14.58\%, versus 31.11\% for Native and 30.27\% for constant $g=1$ (Table~\ref{tab:adaptation-controls}(d)). At matched target recall, both injection sites roughly halve valid-background coverage relative to Native. For final-mask prediction, Pre achieves higher three-base mean mIoU and lower negative FPR than Post.

For mask prediction, one threshold $t$ per base model, task, support ordering and condition maximizes hard IoU on the same five support patches. We search exact score breakpoints, including zero and the all-foreground/background endpoints; ties favor the threshold nearest zero, then the larger threshold. The chosen $t$ is fixed for all queries, using $S>t$. Table~\ref{tab:adaptation-controls} reports per-base mIoU and mean negative FPR at zero and $t$.

\begin{table}[!htbp]
\centering
\par\addvspace{6pt}
\begingroup
\small
\setlength{\tabcolsep}{2pt}
\renewcommand{\arraystretch}{1.16}
\noindent\begin{minipage}{\linewidth}
\captionsetup{hypcap=false,skip=8pt}
\captionof{table}{Ranking selectivity and mask quality (\%). BG@R80 is background coverage at a per-query GT threshold matching 80\% target recall. mIoU and FPR use the native zero threshold (0) or a threshold selected from five support patches ($t$); FPR covers 972 target-absent queries.}\label{tab:adaptation-controls}
\label{tab:knowledge-controls}\label{tab:support-calibration}\label{tab:aggregation-readouts}
\begin{minipage}[t]{0.485\linewidth}
\centering
\textbf{(a) Pi-Seg-L}\par\smallskip
\begin{tabular}{@{}>{\raggedright\arraybackslash}p{25mm}!{\TableColumnSeparator}w{c}{18mm}!{\TableColumnSeparator}*{2}{w{c}{18mm}}@{}}
\toprule
\TableHeaderRow
\TableHead[l]{Condition} & \TableHead{BG@R80\\$\downarrow$} & \multicolumn{2}{c@{}}{\TableHeadGroup{*{2}{w{c}{18mm}}}{2}{mIoU $\uparrow$}{\TableHead{0} & \TableHead{$t$}}} \\
\midrule
Native & \score{33.62} & \score{26.48} & \score{29.62} \\
Constant $g=1$ & \score{30.53} & \score{33.80} & \score{33.84} \\
Fixed $u=1$ & \score{33.81} & \score{26.48} & \score{29.59} \\
Post & \TableBestScore{\score{12.64}} & \TableBestScore{\score{46.79}} & \TableBestScore{\score{45.35}} \\
\rowcolor{MethodTint}
Pre (SciAdapt) & \TableSecondScore{\score{15.22}} & \TableSecondScore{\score{45.17}} & \TableSecondScore{\score{44.48}} \\
\bottomrule
\end{tabular}
\end{minipage}\hfill%
\begin{minipage}[t]{0.485\linewidth}
\centering
\textbf{(b) SkySense-O}\par\smallskip
\begin{tabular}{@{}>{\raggedright\arraybackslash}p{25mm}!{\TableColumnSeparator}w{c}{18mm}!{\TableColumnSeparator}*{2}{w{c}{18mm}}@{}}
\toprule
\TableHeaderRow
\TableHead[l]{Condition} & \TableHead{BG@R80\\$\downarrow$} & \multicolumn{2}{c@{}}{\TableHeadGroup{*{2}{w{c}{18mm}}}{2}{mIoU $\uparrow$}{\TableHead{0} & \TableHead{$t$}}} \\
\midrule
Native & \score{23.76} & \score{30.56} & \score{34.33} \\
Constant $g=1$ & \score{23.85} & \score{37.08} & \score{38.24} \\
Fixed $u=1$ & \score{23.78} & \score{30.53} & \score{34.30} \\
Post & \TableSecondScore{\score{15.28}} & \TableSecondScore{\score{38.12}} & \TableSecondScore{\score{41.07}} \\
\rowcolor{MethodTint}
Pre (SciAdapt) & \TableBestScore{\score{15.08}} & \TableBestScore{\score{48.25}} & \TableBestScore{\score{48.55}} \\
\bottomrule
\end{tabular}
\end{minipage}\par\medskip
\begin{minipage}[t]{0.485\linewidth}
\centering
\textbf{(c) CAT-Seg-L}\par\smallskip
\begin{tabular}{@{}>{\raggedright\arraybackslash}p{25mm}!{\TableColumnSeparator}w{c}{18mm}!{\TableColumnSeparator}*{2}{w{c}{18mm}}@{}}
\toprule
\TableHeaderRow
\TableHead[l]{Condition} & \TableHead{BG@R80\\$\downarrow$} & \multicolumn{2}{c@{}}{\TableHeadGroup{*{2}{w{c}{18mm}}}{2}{mIoU $\uparrow$}{\TableHead{0} & \TableHead{$t$}}} \\
\midrule
Native & \score{35.96} & \score{24.29} & \score{24.18} \\
Constant $g=1$ & \score{36.44} & \score{29.87} & \score{27.00} \\
Fixed $u=1$ & \score{36.09} & \score{24.25} & \score{24.14} \\
Post & \TableBestScore{\score{15.80}} & \TableSecondScore{\score{42.17}} & \TableSecondScore{\score{42.05}} \\
\rowcolor{MethodTint}
Pre (SciAdapt) & \TableSecondScore{\score{16.79}} & \TableBestScore{\score{43.74}} & \TableBestScore{\score{43.49}} \\
\bottomrule
\end{tabular}
\end{minipage}\hfill%
\begin{minipage}[t]{0.485\linewidth}
\centering
\textbf{(d) Mean}\par\smallskip
\begin{tabular}{@{}>{\raggedright\arraybackslash}p{23.5mm}!{\TableColumnSeparator}>{\columncolor{OverallTint}}w{c}{14mm}!{\TableColumnSeparator}*{2}{>{\columncolor{OverallTint}}w{c}{9.5mm}}!{\TableColumnSeparator}*{2}{>{\columncolor{OverallTint}}w{c}{9.5mm}}@{}}
\toprule
\TableHeaderRow
\TableHead[l]{Condition} & \TableHead{BG@R80\\$\downarrow$} & \multicolumn{2}{c!{\TableColumnSeparator}}{\TableHeadGroup{*{2}{w{c}{9.5mm}}}{2}{mIoU $\uparrow$}{\TableHead{0} & \TableHead{$t$}}} & \multicolumn{2}{c@{}}{\TableHeadGroup{*{2}{w{c}{9.5mm}}}{2}{FPR $\downarrow$}{\TableHead{0} & \TableHead{$t$}}} \\
\midrule
Native & \score{31.11} & \score{27.11} & \score{29.38} & \score{17.34} & \score{28.20} \\
Constant $g=1$ & \score{30.27} & \score{33.58} & \score{33.02} & \score{33.56} & \score{22.09} \\
Fixed $u=1$ & \score{31.22} & \score{27.09} & \score{29.35} & \score{17.39} & \score{28.39} \\
Post & \TableBestScore{\score{14.58}} & \TableSecondScore{\score{42.36}} & \TableSecondScore{\score{42.83}} & \TableSecondScore{\score{5.54}} & \TableSecondScore{\score{7.20}} \\
\rowcolor{MethodTint}
Pre (SciAdapt) & \TableSecondScore{\score{15.69}} & \TableBestScore{\score{45.72}} & \TableBestScore{\score{45.51}} & \TableBestScore{\score{5.02}} & \TableBestScore{\score{4.05}} \\
\bottomrule
\end{tabular}
\end{minipage}
\end{minipage}
\endgroup

\end{table}

Pre delivers higher three-base mean mIoU than Post at both the native zero boundary (45.72\% versus 42.36\%) and the support-calibrated boundary (45.51\% versus 42.83\%). Negative FPR is lower at both boundaries: 5.02\% versus 5.54\% at zero and 4.05\% versus 7.20\% after calibration. Pre improves mIoU over Post by 10.13 percentage points on SkySense-O (48.25\% versus 38.12\%) and 1.57 points on CAT-Seg-L (43.74\% versus 42.17\%), supporting target--background guidance before frozen spatial aggregation.

mIoU remains stable across the three orderings of each fixed five-patch support pool.

\textbf{Support selection.} SciAdapt outperforms Native and RnS on each of the three base models in all five 5-shot support selections. The three-base six-domain mean reaches $38.29\pm1.20$\% mIoU versus $31.09\pm0.80$\% for RnS, with a paired advantage of $7.20\pm1.57$ percentage points (Table~\ref{tab:support-selections}). On the nine tasks with target-absent queries, mean FPR falls from 20.32\% for Native to 5.30\% for SciAdapt, compared with 12.74\% for RnS. All five selections use the same 4,355 queries across 11 tasks and six domains: BDAPPV and Connecticut solar arrays, TPSet, SmallMinesDS Ghana, CWLD, WasteDump YREB, FLAIR vineyards/greenhouses/clear-cut forest, Sen12Landslides and RescueNet totally destroyed buildings. The selections use different combinations of five distinct eligible original images per task, drawn from 25-image candidate pools for eight tasks and task-specific eligible pools for vineyards, greenhouses and destroyed buildings.

\begin{table}[!htbp]
\centering
\par\addvspace{6pt}
\begingroup
\small
\setlength{\tabcolsep}{4pt}
\renewcommand{\arraystretch}{1.12}
\noindent\makebox[\linewidth][c]{%
\begin{minipage}{0.8\linewidth}
\captionsetup{hypcap=false,skip=8pt}
\captionof{table}{Five 5-shot selections on 11 tasks/4,355 queries across six domains. Values are domain-balanced mIoU (\%) $\pm$ sample SD over five selections. Mean averages base models within each selection; gains are paired with RnS.}\label{tab:support-selections}
\centering
\begin{tabularx}{\linewidth}{@{}>{\raggedright\arraybackslash}p{30mm}!{\TableColumnSeparator}*{3}{>{\centering\arraybackslash}X}!{\TableColumnSeparator}>{\centering\arraybackslash}X@{}}
\toprule
\TableHeaderRow
\TableHead[l]{Base model} & \TableHead{Native $\uparrow$\\(0-shot)} & \TableHead{RnS~\cite{aravanis2026retrieve} $\uparrow$} & \TableHead{SciAdapt $\uparrow$} & \TableHead{Gain over RnS\\(pp) $\uparrow$} \\
\midrule
Pi-Seg-L~\cite{li2026realistic} & 19.60 & \TableSecondScore{30.31}$\pm$0.57 & \TableBestScore{34.90}$\pm$1.03 & +4.59$\pm$1.17 \\
SkySense-O~\cite{zhu2025skysenseo} & 21.25 & \TableSecondScore{31.04}$\pm$0.66 & \TableBestScore{42.90}$\pm$1.60 & +11.86$\pm$1.70 \\
CAT-Seg-L~\cite{cho2024catseg} & 20.42 & \TableSecondScore{31.91}$\pm$1.40 & \TableBestScore{37.06}$\pm$1.22 & +5.15$\pm$2.28 \\
\rowcolor{MethodTint}
Mean & 20.42 & \TableSecondScore{31.09}$\pm$0.80 & \TableBestScore{38.29}$\pm$1.20 & +7.20$\pm$1.57 \\
\bottomrule
\end{tabularx}
\end{minipage}}
\endgroup

\end{table}

With tasks weighted equally, Native, RnS and SciAdapt give 22.18\%, $33.75\pm0.89$\% and $41.53\pm1.30$\%, respectively, with a paired gain of $7.79\pm1.73$ points over RnS.

\begin{figure}[!htbp]
\centering
\includegraphics[width=\linewidth]{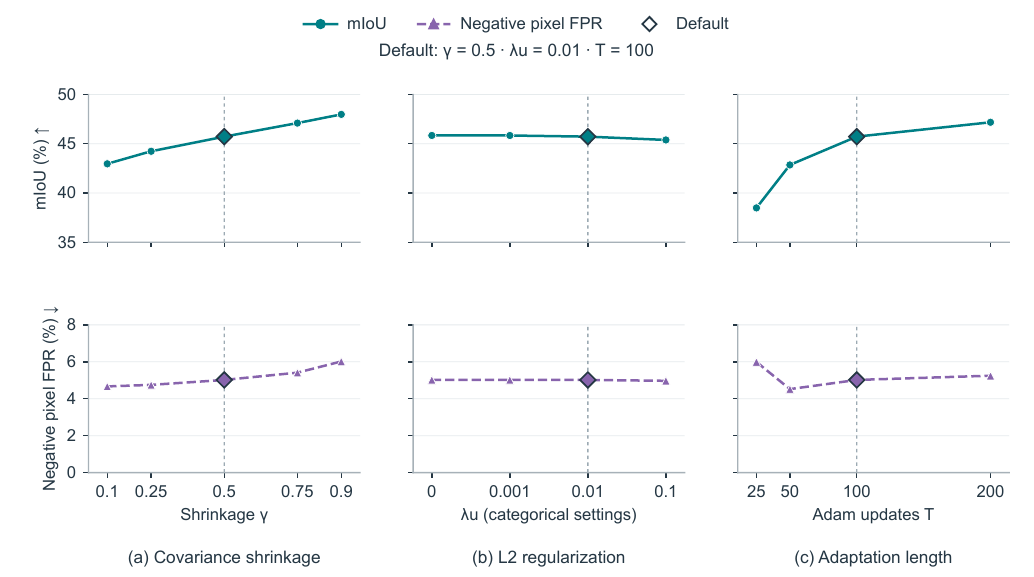}
\caption{Sensitivity to covariance shrinkage $\gamma$, support regularization $\lambda_u$ and Adam update count $T$. Each sweep changes one parameter around $(0.5,0.01,100)$ with a fixed support ordering. Curves average three base models; mIoU covers 30 tasks/7,072 queries and target-absent FPR covers 22 tasks/972 queries. Diamonds mark the reference setting; $\lambda_u$ uses categorical positions including zero.}
\label{fig:hyperparam-sensitivity}
\end{figure}

\textbf{Hyperparameter sensitivity.} Across all 11 single-variable settings, SciAdapt reaches 38.48\%--47.98\% mIoU with target-absent FPR confined to 4.52\%--6.02\%, below Native (17.34\%) and RnS (12.69\%) in Table~\ref{tab:fewshot-details}(d). Varying $\lambda_u$ from 0 to 0.1 gives a narrow mIoU range of 45.39\%--45.84\%. Stronger covariance shrinkage ($\gamma=0.9$) and longer optimization ($T=200$) reach 47.98\% and 47.18\% mIoU, with FPR of 6.02\% and 5.25\%, respectively. SciAdapt uses the fixed preset $(\gamma,\lambda_u,T)=(0.5,0.01,100)$ across all tasks, achieving 45.72\% mIoU at 5.02\% FPR. Each sweep changes one parameter using the first ordering of the fixed five-support pools on all 30 tasks/7,072 queries; FPR uses 22 tasks/972 target-absent queries. Here $\gamma$ weights covariance shrinkage toward $\lambda I$ in Eq.~\eqref{eq:support-covariance}, $\lambda_u$ multiplies $\operatorname{mean}(u^2)$ in Eq.~\eqref{eq:support-objective}, and $T$ counts Adam updates (Figure~\ref{fig:hyperparam-sensitivity}).

\begin{figure}[!htbp]
\centering
\includegraphics[width=\linewidth]{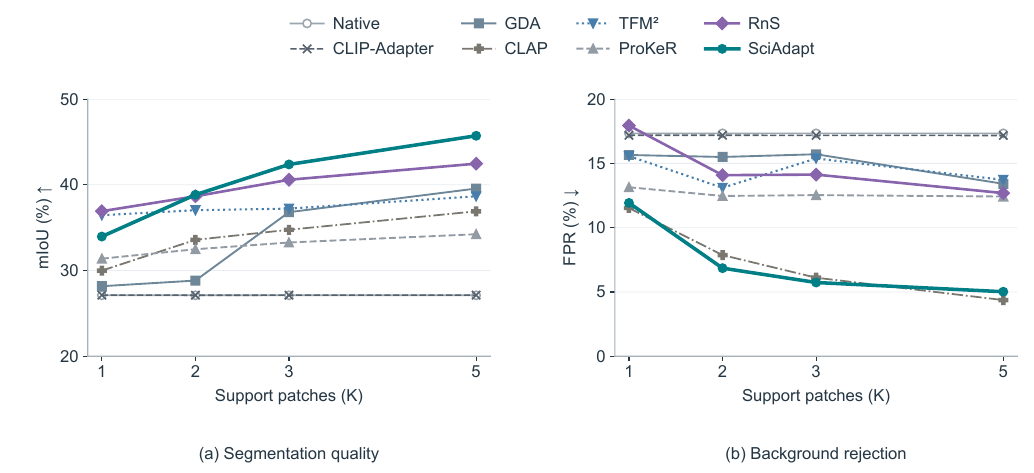}
\caption{Annotation-budget effects on segmentation quality and target-absent FPR. Seven adaptation methods use nested 1/2/3/5-patch supports, with Native as a fixed zero-shot reference. mIoU covers 30 tasks/7,072 queries; FPR covers 22 tasks/972 negative queries. Scores average three base models and, for adapted methods, three orderings of the fixed support pools.}
\label{fig:shots}
\end{figure}

\textbf{Annotation budget and visual selection.} Figure~\ref{fig:shots} uses the same 30 tasks and 7,072 queries for the 1-, 2-, 3- and 5-shot adaptation settings, with Native as a fixed zero-shot reference. Smaller budgets take nested subsets of the fixed five-patch pools, shared by all adaptation methods and base models. Adaptation statistics, normalization, support banks and fitted parameters use the selected $K$ patches. Additional patches improve SciAdapt's mean overlap and reduce negative FPR from 11.93\% with one patch to 5.02\% with five.

\begin{figure}[!htbp]
\centering
\includegraphics[width=\linewidth]{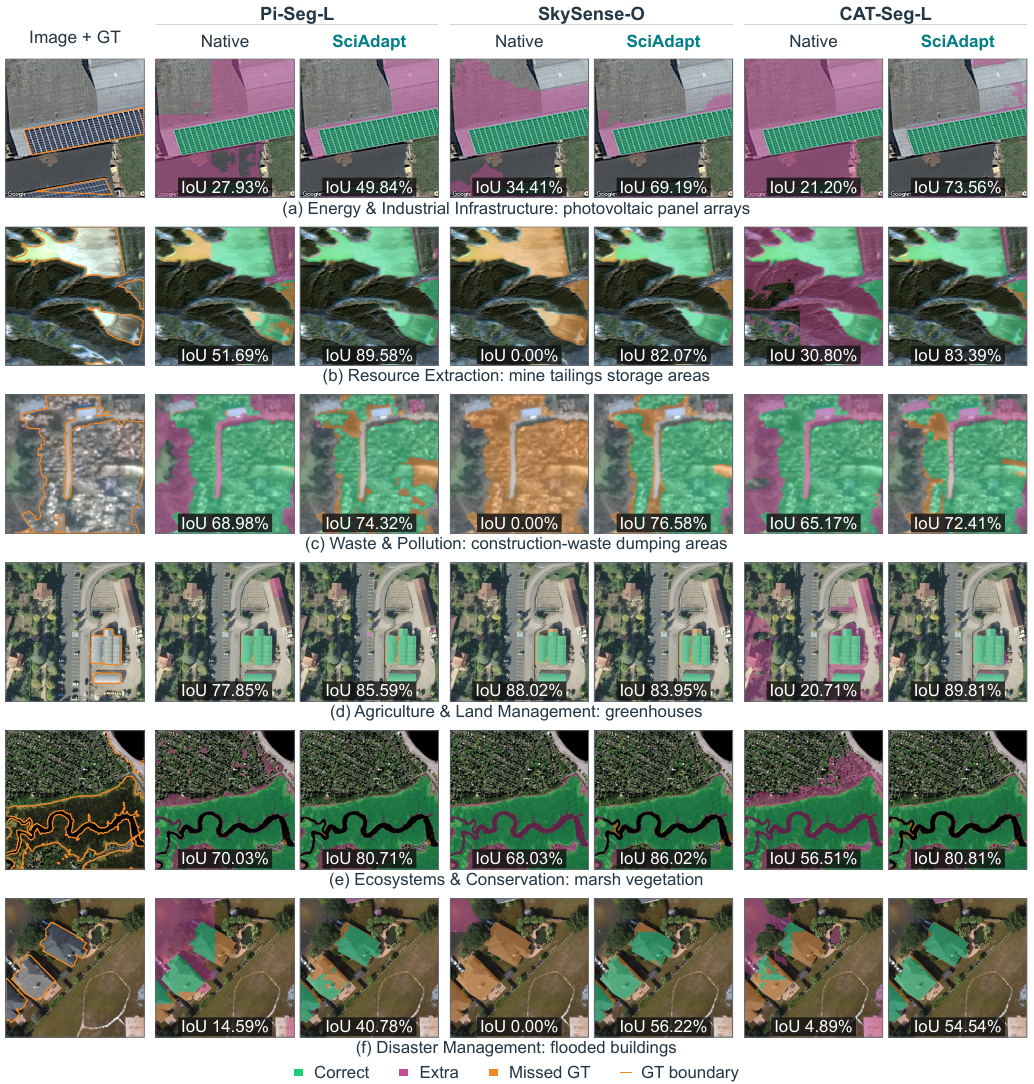}
\caption{Region selection before and after five-shot adaptation across three base models. Each domain uses one matching example with paired Native/SciAdapt predictions. Display crops are shared across methods; IoU uses each complete valid source image.}
\label{fig:fewshot-comparison}
\end{figure}

Figure~\ref{fig:fewshot-comparison} illustrates target recovery and background exclusion on the same six-domain examples across the three base models, including recovery of tailings, waste-dumping and flooded-building targets missed by SkySense-O's Native predictions.

\subsection{Computational Cost and Aggregation Robustness}
\label{sec:app-deployment-resources}
\label{sec:app-task-size}

Table~\ref{tab:deployment-cost} compares four deployments adapted with the same five support patches per task; Table~\ref{tab:deployment-resources} supplies their model sizes and one-time support resources. Quality uses all 7,072 queries and averages the three orderings of the fixed support pools. Query costs use the first support ordering on 66 fixed queries (42 positive/24 negative) covering all 30 tasks and six domains. Each query is timed three times after three warmups; its median is averaged within tasks and then equally across domains. Query memory is the peak over these measured queries. Paired Native-to-SciAdapt latencies on these same 66 queries are 1.82$\rightarrow$1.86 s/query for Pi-Seg-L, 1.30$\rightarrow$1.38 for SkySense-O and 1.69$\rightarrow$1.66 for CAT-Seg-L.

Experiments use accelerators with 64 GB of device memory under the same environment and resource limits. Each run uses one accelerator, eight CPU cores and batch size 1. The implementation uses Ubuntu 22.04 and PyTorch 2.7.1, with float32 for Pi-Seg-L, SkySense-O and CAT-Seg-L and bfloat16 for Sa2VA-4B. Timing runs from in-memory RGB to the original-canvas CPU mask, including native windows and branches. For SciAdapt, support preparation includes five RGB encodings, discriminant/scale estimation and the full modulation fit. For Sa2VA-4B, it includes feature preparation, support-only leave-one-out selection and the final head fit. The per-task three-run median is aggregated over tasks and domains.

\begin{table}[!htbp]
\centering
\par\addvspace{6pt}
\begingroup
\small
\setlength{\tabcolsep}{4pt}
\renewcommand{\arraystretch}{1.15}
\noindent\makebox[\linewidth][c]{%
\begin{minipage}{0.8\linewidth}
\captionsetup{hypcap=false,skip=8pt}
\captionof{table}{Model size and one-time support resources. Preparation time and peak allocated device memory cover computation on five annotated support patches.}\label{tab:deployment-resources}
\centering
\begin{tabularx}{\linewidth}{@{}>{\raggedright\arraybackslash}p{48mm}*{3}{>{\centering\arraybackslash}X}@{}}
\toprule
\TableHeaderRow
\TableHead[l]{Model} & \multicolumn{1}{c}{\TableHead{Loaded\\params (B) $\downarrow$}} & \multicolumn{1}{c}{\TableHead{Preparation\\(s/task) $\downarrow$}} & \TableHead{Support peak\\(GiB) $\downarrow$} \\
\midrule
Pi-Seg-L + SciAdapt & \TableSecondScore{0.44} & 192.02 & 15.01 \\
SkySense-O + SciAdapt & 1.31 & \TableBestScore{48.48} & \TableBestScore{6.10} \\
CAT-Seg-L + SciAdapt & \TableBestScore{0.43} & \TableSecondScore{191.55} & \TableSecondScore{15.00} \\
Sa2VA-4B + head tuning & 5.06 & 1,781.32 & 15.70 \\
\bottomrule
\end{tabularx}
\end{minipage}}\par\medskip
\endgroup

\end{table}

One-time support preparation takes 48.48--192.02 s/task with SciAdapt versus 1,781.32 s/task for Sa2VA-4B head tuning, a 9.3--36.7-fold speed advantage, with a support-memory peak of 6.10 GiB for SkySense-O. The float32 SciAdapt deployments process queries 2.4--3.3 times as fast as bfloat16 Sa2VA-4B and use 5.21--7.76 GiB of query memory versus 15.53 GiB.

The official score weights tasks equally within each domain and the six domains equally, giving long-tail scientific targets a clear role alongside large source datasets with thousands of patches. We compare this aggregation with excluding the six tasks having at most five positive queries and with weighting task IoUs by query count (P+N) within each domain. All three retain equal domain weights. The 24-task subset contains 6,075 positive and 969 negative queries; few-shot results use the same three base models and three orderings of each fixed support pool.

\begin{table}[!htbp]
\centering
\par\addvspace{6pt}
\begingroup
\small
\setlength{\tabcolsep}{4pt}
\renewcommand{\arraystretch}{1.16}
\noindent\makebox[\linewidth][c]{%
\begin{minipage}{0.8\linewidth}
\captionsetup{hypcap=false,skip=8pt}
\captionof{table}{Aggregation robustness of mIoU (\%). All settings weight the six domains equally. Adaptation rows average three base models and three fixed-pool permutations.}\label{tab:task-size-robustness}
\centering
\begin{tabularx}{\linewidth}{@{}>{\raggedright\arraybackslash}p{48mm}*{3}{>{\centering\arraybackslash}X}@{}}
\toprule
\TableHeaderRow
\TableHead[l]{Model or method} & \multicolumn{1}{c}{\TableHead{Official\\30 tasks\,$\uparrow$}} & \multicolumn{1}{c}{\TableHead{P $>$ 5\\24 tasks\,$\uparrow$}} & \TableHead{Query-weighted\\30 tasks\,$\uparrow$} \\
\midrule
Sa2VA-4B~\cite{yuan2026sa2va} (zero-shot) & \score{33.97} & \score{34.17} & \score{31.75} \\
Native (three base models) & \score{27.11} & \score{27.73} & \score{25.31} \\
RnS~\cite{aravanis2026retrieve} & \TableSecondScore{\score{42.47}} & \TableSecondScore{\score{42.21}} & \TableSecondScore{\score{37.31}} \\
\rowcolor{MethodTint}
SciAdapt & \TableBestScore{\score{45.72}} & \TableBestScore{\score{45.39}} & \TableBestScore{\score{38.70}} \\
\bottomrule
\end{tabularx}
\end{minipage}}\par\medskip
\endgroup

\end{table}

Sa2VA-4B ranks first among zero-shot models and SciAdapt first among adaptation methods under all three aggregations (Table~\ref{tab:task-size-robustness}). Excluding the six small tasks gives SciAdapt 45.39\% mIoU versus the official 45.72\%, with an RnS margin of 3.17 versus 3.26 percentage points. Under query weighting, SciAdapt retains the lead at 38.70\% versus 37.31\% for RnS. The top six adaptation methods retain the same order across all three summaries.

\clearpage
\stopcontents[appendix]
{\small\putbib[references]}
\end{bibunit}

\end{document}